\pdfoutput=1
\documentclass[10pt,twocolumn,letterpaper]{article}

\PassOptionsToPackage{table}{xcolor}
\usepackage[pagenumbers]{cvpr}
\usepackage{cuted}
\usepackage{multirow}
\usepackage{array}
\usepackage{pifont}
\usepackage{placeins}
\usepackage{pdflscape}

\input{notation}

\AtEndPreamble{%
  \crefname{figure}{Fig.}{Figs.}\Crefname{figure}{Figure}{Figures}%
  \crefname{equation}{Eq.}{Eqs.}\Crefname{equation}{Equation}{Equations}%
  }

\newcommand{\name}{One-VIO\xspace}

\colorlet{colorMed}{orange!70!black}
\newcommand{\med}[1]{{\color{colorMed}\scriptsize #1}}

\colorlet{colorFst}{Green!25}
\colorlet{colorSnd}{SpringGreen!45}
\colorlet{colorSep}{blue!5}
\newcommand{\fs}{\cellcolor{colorFst}\bfseries}
\newcommand{\ndc}{\cellcolor{colorSnd}}
\newcommand{\nd}[1]{\ndc\underline{#1}}
\newcommand{\marklegend}{Best results are highlighted as \colorbox{colorFst}{\textbf{first}} and
  \colorbox{colorSnd}{\underline{second}}}
\newcommand{\cmark}{\ding{51}}

\newcommand{\twoline}[2]{\begin{tabular}[c]{@{}c@{}}#1\\#2\end{tabular}}
\newcommand{\twolinel}[2]{\begin{tabular}[c]{@{}l@{}}#1\\#2\end{tabular}}

\newcommand{\cam}{\mathbf{K}}
\newcommand{\shape}{\mathbf{k}}
\newcommand{\foc}{\mathbf{f}}
\newcommand{\ctr}{\mathbf{c}}
\newcommand{\pix}{\mathbf{u}}
\newcommand{\ray}{\mathbf{r}}
\newcommand{\pt}{\mathbf{X}}
\newcommand{\res}{\mathbf{e}}
\newcommand{\gprof}{g}
\newcommand{\pxw}{px@640}
\newcommand{\project}{\pi}

\usepackage{stfloats}

\definecolor{cvprblue}{rgb}{0.21,0.49,0.74}
\usepackage[pagebackref,breaklinks,colorlinks,allcolors=cvprblue]{hyperref}

\title{\name: Intrinsics and Extrinsics Calibration-Free Learned Visual-Inertial Odometry for Any Lens}

\author{Luca Di Giammarino \qquad Emanuele Giacomini\\
Sapienza University of Rome}

\begin{document}
\maketitle
\begin{strip}
  \centering
  \includegraphics[width=\textwidth]{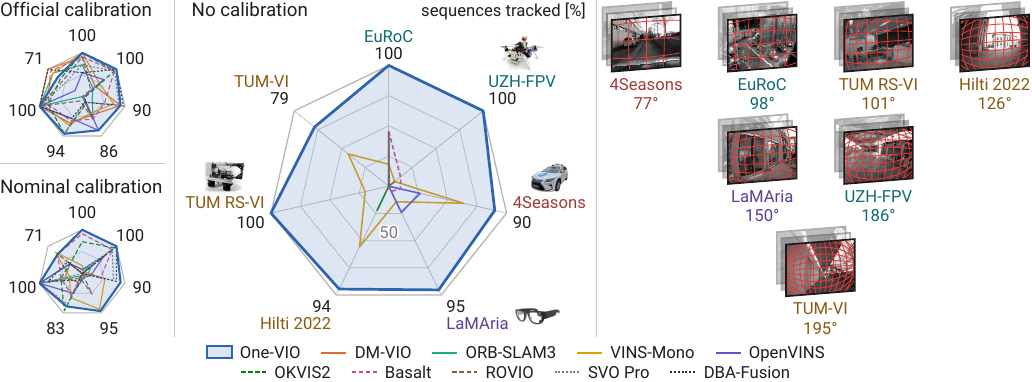}
  \captionof{figure}{
    \textbf{Calibration-free visual-inertial odometry for any lens.}
Without calibration, \name tracks most sequences of every dataset, whereas each of nine
    visual-inertial systems fails on most held-out sequences. Left: tracked sequences with the official and a nominal calibration. Right: straight 3D lines (red) projected through the
    intrinsics that \name estimates without calibration for seven cameras from $77^\circ$ to $195^\circ$. Platform photos
    from~\cite{delmerico2019icra,wenzel2020gcpr,krishnan2025iccv,schubert2018iros}.}
  \label{fig:teaser}
\end{strip}

\begin{abstract}
Visual-inertial odometry requires the camera intrinsics and the extrinsics to an inertial measurement unit (IMU), which are often unknown or outdated.
Learned odometry usually assumes a calibrated pinhole camera, and classical systems need initial values for both.
We present \name, a learned visual-inertial odometry that starts without intrinsics or extrinsics and estimates them online, for any lens.
It tracks the unrectified images through one camera model valid beyond $180^\circ$.
A lens prior learned from over ten thousand real lens calibrations reduces the ambiguity between focal length and distortion.
Since the camera and the IMU rotate by the same angle, the gyroscope constrains the focal length before the camera-IMU rotation is known.
An inertial back-end then estimates the rotation, lever arm, and time offset from identity.
With the official calibration, \name is as accurate as the best visual-inertial systems on most of the seven datasets and fails on fewer sequences than any of them.
Without calibration, it tracks more than twice as many held-out sequences as the best of them and ranks among the most accurate even against systems given the official calibration.
Code, lens prior, training renders, and benchmark will be released at \url{https://rvp-group.github.io/one-vio/}.
\end{abstract}

\section{Introduction}
\label{sec:intro}

Visual-inertial odometry (VIO) estimates the motion of a camera rigidly attached to an inertial measurement unit (IMU).
Every VIO system relies on calibrations: the camera intrinsics, which map pixels to viewing rays, and the camera-IMU calibration, given by a rotation, a lever arm, and a time offset.
Both are usually estimated offline with a target and assumed fixed.
In practice, they are often unavailable or change when a lens is replaced or a device deforms.
An egocentric visual-inertial benchmark~\cite{krishnan2025iccv} for simultaneous localization and mapping (SLAM) names online calibration a key factor for accuracy.

Learned visual odometry~\cite{teed2021neurips,teed2023neurips} has become accurate and robust, but these methods and their visual-inertial extensions~\cite{zhou2024ral} assume a calibrated pinhole camera, so wide-angle images are rectified to a narrower field of view.
Many classical VIO systems~\cite{qin2018tro,geneva2020icra} refine the camera-IMU calibration, and some also the intrinsics, online, but need an initial estimate.
Intrinsic self-calibration is well studied~\cite{sturm1997cvpr,schonberger2016cvpr}, and DroidCalib~\cite{hagemann2023iccv} brings it to learned dense SLAM for pinhole and unified cameras~\cite{geyer2000eccv,mei2007icra}.
To our knowledge, no method starts a learned VIO without these parameters.
One of the main obstacles is the ambiguity between focal length and distortion, which makes self-calibration ill-conditioned and biases the visual rotations from which the camera-IMU rotation is estimated~\cite{qin2018tro}.

We present \name, a learned VIO that starts without calibration and estimates it online, for any lens (\cref{fig:teaser}).
As rectification needs the intrinsics, \name tracks the unrectified images through one camera model valid beyond $180^\circ$, unlike DPVO~\cite{teed2023neurips}, DROID-SLAM~\cite{teed2021neurips}, and DBA-Fusion~\cite{zhou2024ral}.
During start-up, it estimates the intrinsics from every correspondence under a learned lens prior, as a sliding window constrains them too weakly.
Since the camera and the IMU rotate by the same angle, the gyroscope constrains the focal length before the camera-IMU rotation is known.
From identity, an inertial back-end estimates the camera-IMU calibration, which DBA-Fusion takes as given.

As \name has no direct competitor, we evaluate it against 12 established systems on seven public datasets in three settings: the official calibration, a nominal calibration from the camera datasheet, and no calibration.
With the official calibration, \name fails on fewer sequences than every visual-inertial competitor.
With a nominal calibration or without calibration, these competitors fail on more than 40\,\% of the held-out sequences.
Without calibration, \name tracks more than twice as many held-out sequences as the best of them, and about twice as many as VINS-Mono~\cite{qin2018tro} with intrinsics predicted from one image.
It ranks among the most accurate methods even against competitors given the official calibration.

In summary, our contributions are:
\begin{itemize}[nosep]
  \item online self-calibration of the intrinsics of any lens, constrained by the gyroscope and a prior learned from $10{,}892$ real lens calibrations (\cref{sec:camera,sec:prior,sec:selfcalib,sec:exp_calib,sec:exp_ablation}),
  \item a learned VIO that starts without calibration and estimates the camera-IMU calibration (\cref{sec:inertial,sec:exp_nocalib,sec:exp_sota,sec:exp_calib}), and
  \item a benchmark of 12 systems on seven datasets, released with all trajectories and our training renders through lenses up to $195^\circ$ (\cref{sec:data,sec:experiments}).
\end{itemize}

\section{Related Work}
\label{sec:related}

We review what camera self-calibration, learned odometry, and VIO methods assume about the calibration.

\begin{figure*}[t]
  \centering
  \includegraphics[width=\linewidth]{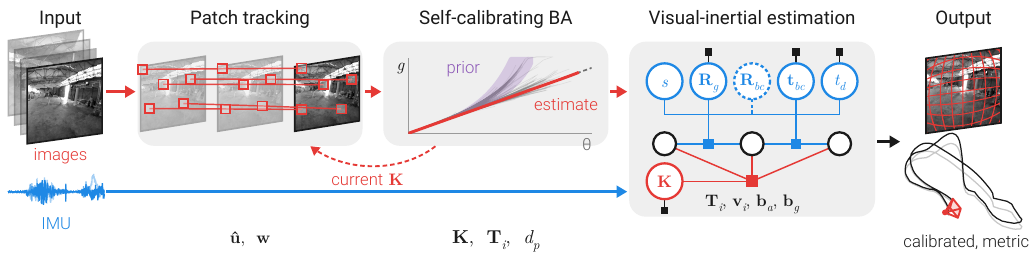}
  \caption{
    \textbf{Overview of \name.} In the factor graph, circles are variables, squares are factors, and black squares are priors.
    The camera-IMU rotation (dashed) stays at its start-up estimate.
    Red: camera, blue: inertial quantities.}
  \label{fig:overview}
\end{figure*}

\paragraph{Self-calibration from video.}
The intrinsics of a moving camera are observable from its images, except under critical motions~\cite{sturm1997cvpr}.
Structure-from-motion~\cite{schonberger2016cvpr} estimates them accurately, but offline from hand-crafted matches.
Self-supervised methods~\cite{fang2022icra} learn per-camera intrinsics jointly with depth and ego-motion networks.
Closest to our work, DroidCalib~\cite{hagemann2023iccv} and MegaSaM~\cite{li2025cvpr} make the dense bundle adjustment of DROID-SLAM~\cite{teed2021neurips} self-calibrating, for pinhole and unified cameras~\cite{mei2007icra} or the focal length alone, and train through it.
In contrast, \name estimates one camera model for any lens and the camera-IMU calibration in a sparse odometry, with a prior learned from real lenses.

\paragraph{Learned odometry.}
DROID-SLAM~\cite{teed2021neurips}, DPVO~\cite{teed2023neurips}, and its SLAM extension~\cite{lipson2024eccv} predict correspondences with a recurrent update operator and estimate poses by bundle adjustment.
Later work fuses an IMU with the dense bundle adjustment~\cite{zhou2024ral} or weights a stereo pose-graph optimization with a learned metrics-aware uncertainty~\cite{qiu2025icra}.
All assume a calibrated pinhole camera, usually after rectification, while 360DVO~\cite{guo2026arxiv} assumes a fixed equirectangular projection.
Dense SLAM on 3D reconstruction networks runs on uncalibrated video.
MASt3R-SLAM~\cite{murai2025cvpr} assumes only a central camera, but its network, trained on pinhole images, degrades with distortion.
VGGT-SLAM~\cite{maggio2025arxiv} aligns submaps up to a projective transformation, and its network fits only about 60 frames on a 24\,GB GPU.
Both are monocular visual systems without metric scale or inertial measurements.

\paragraph{Visual-inertial odometry.}
Optimization-based~\cite{qin2018tro,campos2021tro,usenko2020ral,vonstumberg2022ral,leutenegger2022arxiv} and filtering-based VIO~\cite{bloesch2015iros,geneva2020icra} are accurate with a calibrated rig.
VINS-Mono~\cite{qin2018tro,qin2018iros} and OpenVINS~\cite{geneva2020icra} refine the camera-IMU calibration online, and OpenVINS also the intrinsics~\cite{yang2023tro}.
Both start from a given calibration, although VINS-Mono can initialize the camera-IMU rotation from the motion.
\name instead starts without intrinsics, initializes the rotation, time offset, and lever arm from the motion, and keeps refining the intrinsics in its visual-inertial optimization.
Omnidirectional DSO~\cite{matsuki2018ral} showed that direct tracking benefits from the full fisheye image, and it refines an offline-calibrated unified camera model.

\paragraph{Camera models and single-image calibration.}
Wide-angle lenses are described by the unified~\cite{geyer2000eccv,mei2007icra}, enhanced unified~\cite{khomutenko2016ral}, and double sphere~\cite{usenko2018threedv} models, or by a polynomial in the incidence angle~\cite{kannala2006pami} or the image radius~\cite{scaramuzza2006iros}, which toolboxes such as Kalibr~\cite{maye2013iv,furgale2013iros} fit to a target.
Learned single-image methods predict a focal length and a distortion~\cite{lopez2019cvpr,bogdan2018cvmp,zhuang2019iros}, a perspective field~\cite{jin2023cvpr,veicht2024eccv}, or, in AnyCalib~\cite{tiradogarin2025iccv}, per-pixel viewing rays.
To our knowledge, no other visual-inertial system estimates the intrinsics without an initial value, so we also start VINS-Mono and OpenVINS from the intrinsics that AnyCalib predicts from the first image (\cref{sec:exp_nocalib}).

\section{Method}
\label{sec:method}

\name is a sparse learned visual-inertial odometry (\cref{fig:overview}).
Inspired by DPVO~\cite{teed2023neurips}, we track image patches with a recurrent update operator, trained on renders through lenses up to $195^\circ$ (\cref{sec:data}).
We estimate the camera poses, the inverse distances of the patches, and the intrinsics of one camera model by bundle adjustment, during start-up from every correspondence and the gyroscope (\cref{sec:camera,sec:prior,sec:selfcalib}).
An inertial back-end adds metric scale and the camera-IMU calibration (\cref{sec:inertial}).

\subsection{Problem formulation}
\label{sec:notation}

We consider a monocular video of $N$ frames, captured by one camera with intrinsics $\cam \in \bbR^8$.
The pose $\bT_i \in \mathrm{SE}(3)$ of frame $i$ maps world points into the camera frame, and $\bT_{ij} = \bT_j \bT_i^{-1}$ is the relative pose from $i$ to $j$.
We parameterize a patch $p$, extracted at pixel $\pix_p \in \bbR^2$ of its source frame $i$, by the inverse distance $d_p \in \bbR_{>0}$ of its scene point along the viewing ray, so the point is $\pt_p = \ray(\pix_p; \cam) / d_p$.
For every frame $j$ in which patch $p$ is tracked, the update operator predicts a target pixel $\hat\pix_{pj} \in \bbR^2$ and a confidence weight $\bw_{pj} \in \bbR^2_{\ge 0}$.

\paragraph{Camera model.}
Our camera model expresses the image radius as a polynomial in the incidence angle~\cite{kannala2006pami}.
The intrinsics $\cam = (\foc, \ctr, \shape)$ consist of the focal lengths $\foc = (f_x, f_y)$, the principal point $\ctr = (c_x, c_y)$, and the distortion coefficients $\shape = (k_1, \dots, k_4) \in \bbR^4$.
They define the radial projection function
\begin{equation}
  \gprof(\theta) = \theta \Bigl(1 + \sum_{i=1}^{4} k_i\, \theta^{2i}\Bigr),
  \label{eq:profile}
\end{equation}
which maps the incidence angle $\theta$ to the image radius per unit focal length.
A point $\pt = (x, y, z)^\top$ projects to
\begin{align}
  \project(\pt; \cam) &= \ctr + \foc \odot \gprof(\theta)\, \mathbf{n}, \label{eq:project}\\
  \theta &= \atantwo\bigl(\sqrt{x^2 + y^2},\, z\bigr), \qquad \mathbf{n} = \tfrac{(x, y)}{\sqrt{x^2 + y^2}}, \nonumber
\end{align}
with $\odot$ the element-wise product.
The model contains the equidistant fisheye, $\gprof(\theta) = \theta$, and approximates the pinhole, $\gprof(\theta) = \tan\theta$, by its Taylor series.
The inverse map solves $\gprof(\theta) = r$ for the normalized radius $r = \norm{\bm}$, with $\bm = (\pix - \ctr) \oslash \foc$ and $\oslash$ the element-wise division, and returns the viewing ray
\begin{equation}
  \ray(\pix; \cam) = \bigl(\sin\theta\, \bm / r,\ \cos\theta\bigr).
  \label{eq:ray}
\end{equation}

\paragraph{Objective.}
The bundle adjustment estimates the poses, the inverse distances, and, when they are unknown, the intrinsics by minimizing
\begin{align}
  \res_{pj} &= \hat\pix_{pj} - \project\bigl(\bT_{ij}\, \ray(\pix_p; \cam) / d_p;\ \cam\bigr), \nonumber\\
  E &= \sum_{(p, j)} \norm{\res_{pj}}^2_{\bw_{pj}} + (\shape - \bmu)^\top \bLambda\, (\shape - \bmu),
  \label{eq:objective}
\end{align}
where $\res_{pj} \in \bbR^2$ is the reprojection residual and $\norm{\res}^2_{\bw} = \res^\top \diag(\bw)\, \res$.
The second term is the lens prior of \cref{sec:prior}, a Gaussian on the distortion coefficients with mean $\bmu \in \bbR^4$ and information matrix $\bLambda \in \bbR^{4 \times 4}$.
A robust loss acts on top of the learned weights (\cref{sec:supp_method}).

\paragraph{Mapping error.}
Since the focal length and the distortion coefficients compensate each other, we compare projections, not parameters.
We measure the mapping error~\cite{hagemann2022ijcv} as the root-mean-square distance between a grid of pixels and its reprojection through the reference and the estimated intrinsics, after the rotation that best aligns the viewing rays.
We express it in pixels at an image width of 640 (\pxw{}) and also report the focal-length error (\cref{tab:calibration}).

\begin{figure}[t]
  \centering
  \includegraphics[width=\linewidth]{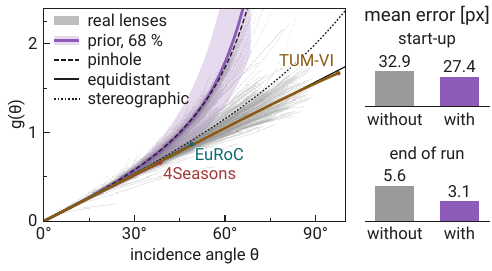}
  \caption{\textbf{Real lenses and the learned prior.}
Left: radial profiles of $10{,}892$ real lens calibrations, the prior fitted to them, reference projections, and three cameras of our experiments.
Right: mapping error at the true focal length and principal point, without and with the prior, at the first solve and at the end of the run, on 40 held-out TartanAir~v2~\cite{wang2020iros} segments of four lens groups with exact intrinsics, camera only, started without calibration.}
  \label{fig:lenses}\label{fig:prior_pairs}
\end{figure}

\subsection{A camera model for any lens}
\label{sec:camera}

\paragraph{Model.}
A learned odometry for arbitrary cameras requires one projection function that covers every lens and has analytic derivatives.
A polynomial in the incidence angle meets both, since it has no singularity at $90^\circ$ and extends beyond $180^\circ$.
DroidCalib~\cite{hagemann2023iccv} and classical VIO instead select a model per lens, which requires knowing the lens beforehand.
Four distortion coefficients are the lowest order that fits every camera we tested.
With two, a $90^\circ$ pinhole leaves a model error of $0.21$~\pxw{}, which increases the trajectory error of the tracker about fourfold.
With four, every camera of our experiments but EuRoC~\cite{burri2016ijrr} fits within $0.01$~\pxw{} (\cref{sec:supp_method}).
The inverse-depth parameterization of DPVO~\cite{teed2023neurips}, DROID-SLAM~\cite{teed2021neurips}, and DroidCalib~\cite{hagemann2023iccv} fails beyond a field of view of $180^\circ$, where a visible point can have zero or negative depth.
The inverse distance $d_p$ instead remains finite for every observable point.

\paragraph{Validity and optimization.} We compute the viewing ray of \cref{eq:ray} by Newton's method on the
monotonic branch of $\gprof$.
Residuals whose pixel or point leaves this branch receive zero weight, so no fold of the projection can produce a finite but wrong residual.
The Jacobians with respect to the intrinsics are analytic.
Each Gauss-Newton step on \cref{eq:objective} eliminates the inverse distances with the Schur complement, solves for the poses and the intrinsics jointly, and back-substitutes the inverse distances.

\subsection{A prior learned from real lenses}
\label{sec:prior}

Self-calibration from video is ill-conditioned, because a longer focal length with different distortion coefficients produces nearly the same image.
Real lenses form a narrow population, so a prior on the distortion coefficients reduces this ambiguity.
To build it, we fit our camera model to $10{,}892$ calibrations of photographic, action, drone, and cinema lenses from Lensfun~\cite{lensfun} and Gyroflow~\cite{gyroflow}.
None of them is a robotics camera or a camera of \cref{sec:experiments}.
We then fit a Gaussian $\shape \sim \cN(\bmu, \bLambda^{-1})$ to their distortion coefficients (\cref{sec:supp_method}).
The fit eliminates the focal length of each lens in closed form, so the prior constrains neither the focal length nor the principal point.
Most of these lenses are close to the pinhole, and so is the prior's mean.
Fisheye lenses leave its 68\,\% band beyond an incidence angle of about $40^\circ$ (\cref{fig:lenses}).
The prior thus only regularizes the distortion, which the data determine wherever they constrain it.
As the learned confidence weights are relative rather than inverse variances, we scale $\bLambda$ before each solve by the residual variance of the previous one.
The prior makes the distortion estimable but not observable (\cref{sec:limitations}).

\begin{figure*}[t]
  \centering
  \includegraphics[width=\linewidth]{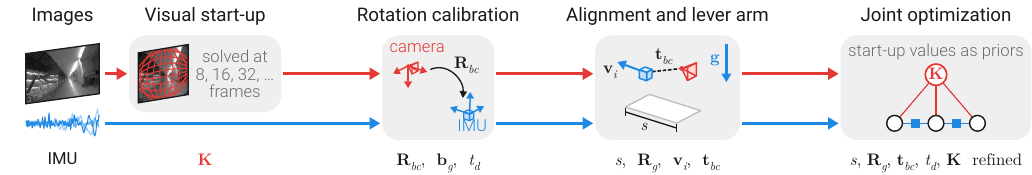}
  \caption{\textbf{Initialization without calibration.}
The images (red) and the IMU (blue) pass through four steps.
}
  \label{fig:init}
\end{figure*}

\subsection{Self-calibration}
\label{sec:selfcalib}

Without calibration, \name starts from the equidistant projection, $\shape = \bzero$, with a focal length of half the image width and the principal point at the image center.
The visual initialization (8 frames, 12 operator updates) runs with these values.
Since a sliding window constrains the intrinsics too weakly, \name estimates them during start-up in a global solve of \cref{eq:objective}, jointly with all poses and inverse distances since initialization.
Unlike DroidCalib~\cite{hagemann2023iccv}, which refines the intrinsics in every sliding-window solve, we repeat this global solve only when the number of frames doubles, at about the cost of a given camera (\cref{tab:ablation}).
With an IMU, each global solve also compares the rotation angle between consecutive keyframes with the one the gyroscope measures (\cref{sec:supp_method}).
The camera sees this angle through the motion of the tracked patches, so a wrong focal length makes it too small or too large, and the gyroscope reveals the error.
Because the camera-IMU rotation changes only the axis of a rotation, not its angle, this comparison works before that rotation is known.

\subsection{Visual-inertial estimation}
\label{sec:inertial}

\paragraph{Joint optimization.} \name fuses the visual estimate with inertial measurements in a sliding-window
optimization implemented in GTSAM~\cite{gtsam}.
It combines the normal equations of the patch bundle adjustment, reduced to the keyframe poses and intrinsics, with IMU factors preintegrated between keyframes~\cite{forster2017tro}.
The state of keyframe $i$ includes its pose $\bT_i$, velocity $\bv_i \in \bbR^3$, and IMU biases $\bb_i = (\bb_a, \bb_g) \in \bbR^6$ of the accelerometer and the gyroscope.
The scale $s$ and the gravity direction $\bR_g \in \mathrm{SO}(3)$ relate the visual frame to the metric one~\cite{vonstumberg2022ral}.
The gravity direction, the time offset $t_d \in \bbR$, the lever arm $\bt_{bc} \in \bbR^3$, and, when estimated, the intrinsics $\cam$ are shared by the whole sequence.
Since the visual scale drifts, $s$ follows a random walk along the distance traveled, whereas DM-VIO~\cite{vonstumberg2022ral} estimates one scale for the whole trajectory.
The lens prior enters every solve.
We marginalize a keyframe that leaves the window into a prior linearized at the current estimate, which keeps its information on the intrinsics.

\paragraph{Initialization without calibration.}
Existing initializers~\cite{qin2018tro,campos2021tro,vonstumberg2022ral} start from a calibrated camera, since the visual rotations they align with the gyroscope require the intrinsics.
Our start-up begins one step earlier, with the camera, as the gyroscope constrains the focal length before the camera-IMU rotation is known (\cref{sec:selfcalib}).
The back-end starts from an identity camera-IMU calibration while the tracker runs visual-only (\cref{fig:init}).
Extending the rotation calibration of VINS-Mono~\cite{qin2018tro}, we align gyroscope and visual relative rotations to estimate the camera-IMU rotation $\bR_{bc} \in \mathrm{SO}(3)$, the gyroscope bias $\bb_g \in \bbR^3$, and $t_d$.
Linear solves then recover the scale, gravity direction, velocities, and lever arm.
The joint optimization takes over once these estimates have a small uncertainty and their linear solves are well conditioned.
If this never happens, the run fails.
Only the camera-IMU rotation then stays fixed.
The start-up estimates of the gravity direction, the lever arm, and the time offset enter as priors, and that of the scale until we re-estimate the IMU noise.

\subsection{Training data}
\label{sec:data}

Training an update operator for arbitrary lenses requires videos from many lenses with exact ground truth, which no real dataset provides.
We thus render TartanAir~v2~\cite{wang2020iros} from its panoramas through a camera sampled per trajectory segment: $35$\,\% pinhole, $10$\,\% mildly distorted, $5$\,\% wide-angle, and $50$\,\% fisheye up to $195^\circ$.
We chose these proportions on $36$ real calibrations, including cameras of widely used benchmarks.
The renders include $1{,}994$ segments of at most $1{,}000$ frames, $1.43$~M frames from $74$ environments at $640 \times 480$ pixels and $10$~Hz.
Each segment stores its intrinsics and depth as ray length.
We hold out seven environments for testing.
Each training sample is a short clip from one segment.
Every geometric step of training uses the lens of the clip: the depth, the clip selection, the augmentation, the any-lens differentiable bundle adjustment, and the loss targets (\cref{tab:supp_training}).
The update operator, loss weights, optimizer, learning-rate schedule, and number of gradient steps (240k) follow~\cite{teed2023neurips}, which is trained on pinhole images only.
We train the network from scratch on the training split.
Our any-lens differentiable bundle adjustment uses the true intrinsics in training, and \name estimates them only at inference.

\section{Experiments}
\label{sec:experiments}

\begin{table}[t]
\caption{\textbf{Tracking and accuracy in the three calibration settings.}
Held-out sequences tracked and area under the error curve (AUC, \cref{sec:exp_setup}). Gray: visual systems, which do not compete for the marks and are not evaluated on TUM-VI. DPVO and DROID-SLAM run in (a) only. +~AnyCalib: intrinsics from AnyCalib~\cite{tiradogarin2025iccv}.
$^*$We skip DROID-SLAM on 11 sequences of LaMAria and 1 of 4Seasons. \marklegend.}
\centering
{\footnotesize
\renewcommand{\arraystretch}{1.1}
\setlength{\tabcolsep}{1.9pt}
\begin{tabular}{@{}lcccccc@{}}
\toprule
\rowcolor{colorSep}
\textbf{Method} & \multicolumn{2}{c}{\textbf{(a) Official}} & \multicolumn{2}{c}{\textbf{(b) Nominal}}
  & \multicolumn{2}{c}{\textbf{(c) None}} \\
\cmidrule(r){1-1}\cmidrule(lr){2-3}\cmidrule(lr){4-5}\cmidrule(l){6-7}
 & Tracked $\uparrow$ & AUC $\uparrow$ & Tracked $\uparrow$ & AUC $\uparrow$ & Tracked $\uparrow$ & AUC $\uparrow$ \\
\midrule
DM-VIO & 79/109 & 0.67 & 19/109 & 0.12 & 0/109 & 0.00 \\
ORB-SLAM3 & 46/109 & 0.37 & 25/109 & 0.16 & 0/109 & 0.00 \\
VINS-Mono & 73/109 & 0.56 & \ndc \underline{61/109} & 0.37 & 41/109 & 0.20 \\
\quad + AnyCalib &  &  &  &  & \ndc \underline{49/109} & \ndc \underline{0.29} \\
OpenVINS & 52/109 & 0.43 & 42/109 & 0.33 & 13/109 & 0.10 \\
\quad + AnyCalib &  &  &  &  & 10/109 & 0.09 \\
OKVIS2 & 55/109 & 0.48 & 43/109 & 0.32 & 4/109 & 0.03 \\
Basalt & 75/109 & 0.57 & 52/109 & 0.33 & 6/109 & 0.03 \\
ROVIO & 36/109 & 0.27 & 38/109 & 0.26 & 1/109 & 0.01 \\
SVO Pro & 78/109 & 0.64 & 60/109 & \ndc \underline{0.42} & 1/109 & 0.00 \\
DBA-Fusion & \ndc \underline{82/109} & \ndc \underline{0.69} & 57/109 & 0.38 & 0/109 & 0.00 \\
\midrule
\textcolor{gray}{DPVO} & 84/95 & 0.72 & – & – & – & – \\
\textcolor{gray}{DROID-SLAM} & 77/83* & 0.75 & – & – & – & – \\
\textcolor{gray}{DroidCalib} & 50/95 & 0.47 & 46/95 & 0.38 & 37/95 & 0.29 \\
\midrule
\name & \fs 98/109 & \fs 0.86 & \fs 98/109 & \fs 0.86 & \fs 101/109 & \fs 0.87 \\
\bottomrule
\end{tabular}
}
\label{tab:robustness}
\end{table}

\begin{table*}[t]
\caption{
  \textbf{Without calibration, \name ranks among the best visual-inertial systems given the
  official calibration.}
Average rank~\cite{demsar2006jmlr} over the sequences of each dataset (1 = best, failed sequences last), number of failed sequences
  in parentheses, and {\color{colorMed}median absolute trajectory error (ATE) [m]} of the tracked sequences. We rank and mark each \name row separately against the nine competitors, and rank DPVO (gray) separately.
  Per-sequence results, means, and standard deviations are in \cref{sec:supp_perseq}.
  \marklegend.}
\centering
{\footnotesize
\renewcommand{\arraystretch}{1.1}
\setlength{\tabcolsep}{2.2pt}
\begin{tabular}{@{}l*{8}{c}@{}}
\toprule
\rowcolor{colorSep}
\textbf{Method} & \multicolumn{2}{c}{\textbf{Development}} & \multicolumn{6}{c}{\textbf{Held out}} \\
\cmidrule(r){1-1}\cmidrule(lr){2-3}\cmidrule(l){4-9}
Rank $\downarrow$ & \twoline{EuRoC}{(11)} & \twoline{TUM-VI rooms,}{corridors, slides (14)}
  & \twoline{TUM-VI magistrale,}{outdoors (14)} & \twoline{UZH-FPV}{(16)}
  & \twoline{4Seasons}{(30)} & \twoline{Hilti 2022}{(18)} & \twoline{LaMAria}{(21)} & \twoline{TUM RS-VI}{(10)} \\
\midrule
DM-VIO & \ndc \underline{3.4} (1) \med{0.08} & 3.4 (0) \med{0.13} & \ndc \underline{3.1} (0) \med{4.36} & 6.2 (10) \med{0.82} & \fs 1.9 (3) \med{5.61} & 5.9 (6) \med{0.65} & 5.8 (11) \med{6.03} & 4.2 (0) \med{0.06} \\
ORB-SLAM3 & 4.0 (3) \med{0.05} & \fs 2.1 (0) \med{0.02} & 4.8 (2) \med{7.46} & 7.6 (11) \med{0.80} & 7.6 (23) \med{180.79} & 8.5 (18) & 4.4 (9) \med{4.35} & \fs 2.6 (0) \med{0.03} \\
VINS-Mono & 5.2 (0) \med{0.13} & 7.2 (0) \med{0.55} & 5.8 (2) \med{12.47} & 6.9 (8) \med{1.17} & 5.5 (8) \med{26.62} & 5.0 (5) \med{0.70} & 7.0 (12) \med{53.26} & 8.6 (1) \med{0.23} \\
OpenVINS & 6.0 (5) \med{0.06} & 6.5 (5) \med{0.09} & 8.6 (11) \med{12.18} & 4.5 (6) \med{0.60} & 8.0 (29) \med{57.15} & 6.6 (8) \med{1.93} & \ndc \underline{3.7} (3) \med{7.07} & 3.4 (0) \med{0.06} \\
OKVIS2 & 5.5 (0) \med{0.15} & 6.1 (0) \med{0.57} & 6.4 (5) \med{4.41} & 5.5 (1) \med{0.83} & 8.0 (28) \med{19.37} & \fs 1.9 (1) \med{0.31} & 6.9 (17) \med{3.62} & 7.5 (2) \med{0.13} \\
Basalt & 5.5 (1) \med{0.15} & 3.6 (0) \med{0.21} & 4.5 (1) \med{8.40} & 5.2 (1) \med{1.30} & 6.5 (14) \med{54.91} & 5.6 (7) \med{0.85} & 5.3 (9) \med{14.21} & 8.4 (2) \med{0.79} \\
ROVIO & 8.0 (1) \med{0.39} & 6.9 (0) \med{0.42} & 7.7 (6) \med{19.63} & 8.6 (12) \med{2.08} & 8.1 (30) & 8.3 (16) \med{1.47} & 5.8 (9) \med{17.62} & 6.8 (0) \med{0.17} \\
SVO Pro & 6.5 (3) \med{0.19} & 9.2 (2) \med{2.37} & 7.5 (7) \med{7.60} & \fs 3.0 (1) \med{0.66} & 3.5 (4) \med{7.65} & 4.2 (1) \med{0.70} & 7.0 (18) \med{1.26} & 4.8 (0) \med{0.08} \\
DBA-Fusion & 8.3 (5) \med{0.21} & 6.6 (0) \med{0.37} & \fs 2.4 (0) \med{4.18} & 4.2 (0) \med{0.71} & \ndc \underline{2.7} (1) \med{8.51} & 6.3 (8) \med{1.39} & 7.0 (18) \med{1.57} & 6.1 (0) \med{0.08} \\
\midrule
\textcolor{gray}{DPVO (Sim3)} & \textcolor{gray}{4.4 (0) \med{0.15}} & \textcolor{gray}{n/a} & \textcolor{gray}{n/a} & \textcolor{gray}{4.9 (0) \med{2.59}} & \textcolor{gray}{4.4 (4) \med{24.76}} & \textcolor{gray}{4.9 (1) \med{1.91}} & \textcolor{gray}{4.2 (6) \med{24.73}} & \textcolor{gray}{5.8 (0) \med{0.08}} \\
\midrule
\name & \fs 2.8 (0) \med{0.10} & \ndc \underline{3.2} (0) \med{0.17} & 4.3 (4) \med{1.80} & \ndc \underline{3.4} (0) \med{0.69} & 3.2 (3) \med{13.87} & \ndc \underline{2.7} (1) \med{0.36} & \fs 2.1 (3) \med{2.46} & \ndc \underline{2.7} (0) \med{0.04} \\
\name, \textbf{no calibration} & \fs 3.3 (0) \med{0.10} & 4.0 (0) \med{0.27} & 4.6 (3) \med{2.69} & \ndc \underline{3.3} (0) \med{0.57} & 3.4 (3) \med{15.08} & \ndc \underline{2.9} (1) \med{0.42} & \fs 1.8 (1) \med{4.26} & 3.9 (0) \med{0.07} \\
\bottomrule
\end{tabular}
}
\label{tab:tier_a}
\end{table*}

\begin{table}[t]
\caption{
  \textbf{Accuracy of the estimated calibration.}
Median errors against the official calibration on the held-out sequences each method passes
  (Seq.). First rows: the given values, kept by methods that do not estimate them. The median absolute focal error of AnyCalib~\cite{tiradogarin2025iccv} is 9.5\,\%. The focal error is signed. \marklegend, by the absolute median.}
\centering
{\fontsize{7.5}{8.5}\selectfont
\renewcommand{\arraystretch}{1.0}
\setlength{\tabcolsep}{2.2pt}
\begin{tabular}{@{}lcrrrrr@{}}
\toprule
\rowcolor{colorSep}
\textbf{Method} & \textbf{Seq.} & \textbf{Rot.} & \textbf{Lever} & \textbf{Offset} & \textbf{Map.} & \textbf{Focal} \\
\cmidrule(r){1-2}\cmidrule(l){3-7}
 & & [deg]\,$\downarrow$ & [mm]\,$\downarrow$ & [ms]\,$\downarrow$ & [\pxw]\,$\downarrow$ & [\%]\,$\downarrow$ \\
\midrule
\multicolumn{7}{@{}l}{\emph{(b) nominal calibration}} \\
given value, kept & 109 & 0.90 & 96 & 0.00 & 23.9 & +1.2 \\
VINS-Mono & 61 & 1.80 & 69 & kept & kept & kept \\
OpenVINS & 42 & \fs 0.34 & \ndc \underline{15} & \fs 0.31 & \ndc \underline{1.6} & \ndc \underline{+0.3} \\
OKVIS2 & 44 & 1.55 & 41 & kept & kept & kept \\
ROVIO & 38 & 1.14 & 90 & kept & kept & kept \\
DroidCalib & 46 & n/a & n/a & n/a & 2.2 & -0.7 \\
\name & 98 & \ndc \underline{0.49} & \fs 14 & \ndc \underline{0.34} & \fs 1.2 & \fs +0.2 \\
\midrule
\multicolumn{7}{@{}l}{\emph{(c) without calibration}} \\
given value, kept & 109 & 150.00 & 96 & 0.00 & 46.0 & +2.5 \\
VINS-Mono & 41 & 2.47 & 651 & kept & kept & kept \\
OpenVINS & 13 & 178.50 & 173 & \ndc \underline{16.97} & 47.2 & -22.0 \\
OKVIS2 & 6 & \ndc \underline{1.89} & 73 & kept & kept & kept \\
ROVIO & 1 & 3.98 & \ndc \underline{51} & kept & kept & kept \\
DroidCalib & 37 & n/a & n/a & n/a & \ndc \underline{2.4} & \ndc \underline{-0.6} \\
AnyCalib & 109 & n/a & n/a & n/a & 14.3 & -1.9 \\
\name & 101 & \fs 0.46 & \fs 13 & \fs 0.34 & \fs 1.1 & \fs +0.2 \\
\bottomrule
\end{tabular}
}
\label{tab:calibration}
\end{table}

\begin{table}[t]
\caption{\textbf{Ablation study on UZH-FPV.}
Mean ATE, gain over the row it modifies, mapping error, and time on indoor\_45\_13.
Rows 2 to 6 each add one component to the row above, row 7 adds the IMU to row 6, and rows 8 to 10 each remove one component from row 7.
Row 6b is row 6 with the official intrinsics.
Rows 1 to 6b run without the IMU (Sim(3), every second image), and rows 7 to 10 with it (SE(3), every image).
  \marklegend in each group.}
\centering
{\fontsize{7.5}{8.5}\selectfont
\renewcommand{\arraystretch}{1.0}
\setlength{\tabcolsep}{2.2pt}
\begin{tabular}{@{}llcccc@{}}
\toprule
\rowcolor{colorSep}
 & \textbf{Configuration} & \multicolumn{3}{c}{\textbf{UZH-FPV}} & \textbf{Time} \\
\cmidrule(lr){3-5}\cmidrule(l){6-6}
 & & ATE [m] $\downarrow$ & Gain $\uparrow$ & Map. [\pxw] $\downarrow$ & [s] $\downarrow$ \\
\midrule
1 & DPVO, rectified & 3.663 & -- & n/a & 21 \\
2 & + camera model & 1.934 & 1.89$\times$ & n/a & 21 \\
3 & + self-calibration & 1.917 & 1.01$\times$ & 0.96 & 108 \\
4 & + lens prior & 1.703 & 1.13$\times$ & 0.99 & 108 \\
5 & + doubling & 1.622 & 1.05$\times$ & 0.89 & 23 \\
6 & + our renders & \nd{1.497} & 1.08$\times$ & 1.04 & 23 \\
\midrule
6b & official intrinsics & \fs1.489 & 1.01$\times$ & n/a & 22 \\
\midrule
7 & + IMU & \fs0.838 & 1.79$\times$ & 1.1 & 67 \\
8 & $-$ lens prior & \nd{0.911} & 0.92$\times$ & 1.0 & n/a \\
9 & $-$ gyroscope term & 1.001 & 0.84$\times$ & 1.2 & n/a \\
10 & $-$ global solves & 1.130 & 0.74$\times$ & 0.8 & n/a \\
\bottomrule
\end{tabular}
}
\label{tab:ablation}
\end{table}

\name has no direct competitor, so several experiments compare its robustness and accuracy with those of state-of-the-art VIO systems.
We evaluate whether \name keeps tracking with a nominal or no calibration (\cref{sec:exp_nocalib}), how accurate it is against visual-inertial systems given the official calibration (\cref{sec:exp_sota}), how accurately it recovers the calibration (\cref{sec:exp_calib}), and what each component contributes (\cref{sec:exp_ablation}).
The supplementary material at the end of this document details the benchmark, the baselines, the implementation, the training, and the lens prior, and reports all results per sequence and setting, the start-up time, the computational cost, and further experiments.

\label{sec:exp_setup}

\begin{figure*}[t]
  \centering
  \includegraphics[width=0.9\linewidth]{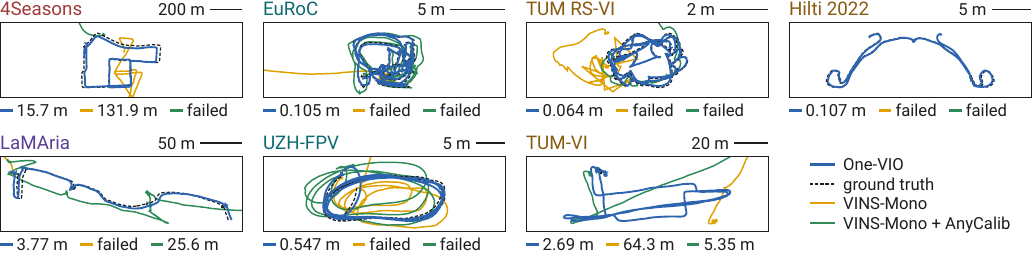}
  \caption{%
    \textbf{Trajectories without calibration.} Top views of one sequence per dataset, at the median error of \name among the tracked held-out sequences with dense ground truth (EuRoC: development data, TUM-VI: ground truth only in the start and end room).
    SE(3) alignment.
    The ATE is given below each panel.}
  \label{fig:nocalib_traj}
\end{figure*}

\begin{figure}[t]
  \centering
  \includegraphics[width=0.9\linewidth]{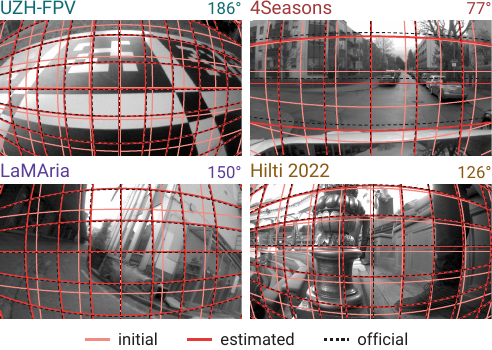}
  \caption{%
    \textbf{Intrinsics estimated without calibration.} Straight 3D lines, $15^\circ$ apart, projected through the initial intrinsics, those that \name estimates without calibration, and the official calibration, on a frame of four sequences of \cref{fig:nocalib_traj}.}
  \label{fig:nocalib_lenses}
\end{figure}

\paragraph{Datasets and settings.}
We use 134 sequences of seven datasets, about 175\,km in total: EuRoC~\cite{burri2016ijrr} (drone), TUM-VI~\cite{schubert2018iros} (handheld), UZH-FPV~\cite{delmerico2019icra} (racing drone), 4Seasons~\cite{wenzel2020gcpr,wenzel2025ijcv} (car), Hilti 2022~\cite{zhang2023ral} (handheld), LaMAria~\cite{krishnan2025iccv} (smart glasses), and TUM RS-VI~\cite{schubert2019iros} (handheld), with lenses from radial-tangential to fisheyes beyond $180^\circ$.
EuRoC and the TUM-VI rooms, corridors, and slides are development data, and the other 109 are held out (\cref{tab:supp_datasets}).
Every method runs with the official (a), a nominal (b), and no calibration (c).
Setting (b) gives the focal length implied by the datasheet field of view (\cref{tab:supp_tierb}), a centered principal point, and the axis-aligned camera-IMU rotation nearest the official one, including the $45^\circ$ mounting stated for some UZH-FPV sequences.
It keeps the official camera model, with zero distortion, lever arm, and time offset.
Setting (c) instead uses the start of \name, half the image width as focal length and an identity rotation.
In (b) and (c), we enable online calibration where available.

\paragraph{Baselines.}
We compare against nine visual-inertial systems, DM-VIO~\cite{vonstumberg2022ral}, ORB-SLAM3~\cite{campos2021tro}, VINS-Mono~\cite{qin2018tro}, OpenVINS~\cite{geneva2020icra}, OKVIS2~\cite{leutenegger2022arxiv}, Basalt~\cite{usenko2020ral}, ROVIO~\cite{bloesch2015iros}, SVO Pro~\cite{forster2017svo,leutenegger2015ijrr}, and DBA-Fusion~\cite{zhou2024ral}, and three learned visual systems, DPVO~\cite{teed2023neurips}, DROID-SLAM~\cite{teed2021neurips}, and DroidCalib~\cite{hagemann2023iccv}.
We exclude the visual-only systems from TUM-VI, whose corridors, slides, and held-out sequences have ground truth only in the room where each recording starts and ends, to which a Sim(3) alignment can shrink a trajectory without metric scale.
We evaluate DPVO and DROID-SLAM, which take the calibration as given, with the official calibration only, since with a nominal or no calibration their trajectories are barely more accurate than a motionless one.
We skip DROID-SLAM on the 12 longest sequences, which do not fit into our GPU memory.
All methods run monocular and without loop closure, in their authors' configuration per dataset where available.
Elsewhere, we adapt their configuration to the image size, rates, and IMU noise of each dataset, never per sequence (\cref{sec:supp_protocol}).
In (c), VINS-Mono and OpenVINS also run with the intrinsics AnyCalib~\cite{tiradogarin2025iccv} predicts from the first image.

\paragraph{Metrics.}
The absolute trajectory error (ATE)~\cite{sturm2012iros} is the root-mean-square position error after SE(3) alignment~\cite{umeyama1991pami}, or Sim(3) for the visual systems.
A run fails on a crash, missing poses, a coverage below 90\,\%, or an error of at least $\tau$, 10\,\% of its dataset's mean trajectory length.
Non-deterministic methods, ours included, run five times per sequence with different seeds.
The error of a sequence is the median over its runs, with a failed run counting as the worst, so a sequence fails when at least half of its runs fail.
The area under the cumulative error curve (AUC), as in the ETH3D SLAM benchmark~\cite{schops2019cvpr}, is the mean of $1 - e/\tau$ over the held-out sequences, with $e$ the ATE and 0 for a failed sequence.
A method's rank on a dataset is its average rank over the sequences, failed ones sharing the last places~\cite{demsar2006jmlr}.

\subsection{Tracking with and without calibration}
\label{sec:exp_nocalib}

Knowing the calibration barely changes how \name performs, whereas it decides whether the competitors track at all.
In the three settings, \name tracks 98 to 101 of the 109 held-out sequences with almost the same AUC, the highest of all methods in every setting (\cref{tab:robustness}).
With a nominal or no calibration, its median error stays within a factor of two of that with the official calibration on every dataset.
Each of the nine visual-inertial competitors, in contrast, fails on more than 40\,\% of the held-out sequences with a nominal calibration and on more than 60\,\% without calibration (\cref{fig:teaser}).

The two settings separate the causes of these failures.
With a nominal calibration, the camera-IMU rotation is close to the official one.
Only the intrinsics, the lever arm, and the time offset are off, with a focal length up to 29\,\% off and no distortion (\cref{tab:supp_tierb}), and the competitors still fail.
Without calibration, the identity rotation adds an error of 89 to 180 degrees (\cref{tab:supp_start}).
The five competitors that keep their calibration fixed cannot correct it, and the four that calibrate online together track only 50 of the held-out sequences, against 101 for \name (\cref{fig:nocalib_traj}).
Better intrinsics alone do not close this gap.
Started from the intrinsics that AnyCalib predicts from the first image, VINS-Mono tracks 49 instead of 41 held-out sequences, and it still starts from the identity rotation.

The failures of \name do not come from the missing calibration.
In every setting, most of them are the three 4Seasons city drives and the first three TUM-VI outdoor sequences, which each of the nine competitors also fails without calibration.
With a nominal calibration, only VINS-Mono and OKVIS2 fail less often than \name, on the held-out TUM-VI sequences and Hilti 2022, and with errors several times larger.
DPVO and DROID-SLAM need no camera-IMU calibration and, with the official calibration, fail less often than the visual-inertial competitors, but they estimate no metric scale.

\subsection{Accuracy with the official calibration}
\label{sec:exp_sota}

Given the official calibration, \name is as accurate as the best visual-inertial systems, and its advantage lies in robustness.
It fails on fewer held-out sequences than every competitor, 11 of 109 against 27 for DBA-Fusion, the most robust of them (\cref{tab:tier_a}).
On the held-out sequences that both track, the median ratio of its error to that of each competitor is below one, from 0.91 for DM-VIO to 0.20 for ROVIO (\cref{sec:supp_accuracy}).
Self-calibration costs \name little of this accuracy.
Without calibration, it still ranks first on LaMAria and second on UZH-FPV and Hilti 2022 against the competitors given the official calibration.
With the official calibration, it ranks first or second on these three datasets and on TUM RS-VI.

\name falls behind mainly on car motion.
On the 4Seasons drives, where near-planar motion leaves the scale weakly determined (\cref{sec:limitations}), DM-VIO is more accurate, likely thanks to its delayed marginalization.
DBA-Fusion and SVO Pro also have lower median errors there, and DBA-Fusion fails less often.
\name also fails 4 of the 14 TUM-VI magistrale and outdoor sequences, all of which DM-VIO and DBA-Fusion track, and ORB-SLAM3 is more accurate on TUM RS-VI.
The median errors of \cref{tab:tier_a} compare methods poorly, since each method tracks different sequences.
A method that tracks only a few sequences can still show a low median, as SVO Pro on LaMAria, which tracks 3 of 21.

\subsection{Accuracy of the estimated calibration}
\label{sec:exp_calib}

\begin{figure}[t]
  \centering
  \includegraphics[width=\linewidth]{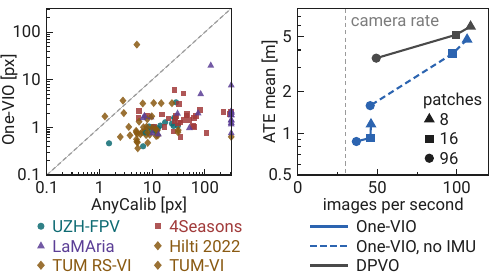}
  \caption{\textbf{Left: \name against a single-image calibration. Right: accuracy against processing rate.} Left:
    mapping error [\pxw] of AnyCalib~\cite{tiradogarin2025iccv} and of \name without calibration, per held-out sequence.
    Right: mean ATE on UZH-FPV from separate runs against the images processed per second, with 8, 16, and 96 patches per frame.}
  \label{fig:anycalib}\label{fig:patches}
\end{figure}

With a nominal or no calibration, \name recovers the camera-IMU rotation, the lever arm, and the intrinsics on the held-out sequences (\cref{tab:calibration}, \cref{fig:nocalib_lenses}, and \cref{sec:supp_calib}).
Its median errors are below $0.5^\circ$, about 1 centimeter, and about 1 pixel of mapping error.
This accuracy comes from accumulating evidence over the sequence.
AnyCalib, which predicts the intrinsics from a single image, has over 10 times this mapping error, and \name is more accurate on 105 of the 108 held-out sequences with an estimate of its own (\cref{fig:anycalib}, left).

Online calibration in the competitors needs a start close to the official calibration.
OpenVINS, the only visual-inertial competitor that estimates the intrinsics, recovers the calibration from a nominal calibration but not without calibration.
On the sequences they pass, VINS-Mono, OKVIS2, and ROVIO estimate the rotation to within a few degrees, but their lever arms remain several centimeters off in (b), and over half a meter for VINS-Mono in (c).
In \cref{tab:calibration}, n/a marks the camera-IMU calibration of DroidCalib and AnyCalib, which estimate only the intrinsics.

\label{sec:exp_convergence}

\subsection{Ablation study, runtime, and limitations}
\label{sec:exp_ablation}

\Cref{tab:ablation} adds the components of \name in turn on UZH-FPV, from tracking on rectified images (row 1) to the full system (row 7), and each one removes a source of error.
Modeling the lens instead of rectifying the images to a pinhole keeps the full field of view and almost halves the error (rows 1 and 2).
Started without calibration, self-calibration under the lens prior estimates the intrinsics to about 1 pixel and is slightly more accurate than the official intrinsics (rows 2 and 4).
The doubling schedule keeps this accuracy and cuts the time of self-calibration 4.7 times, to about that of a given camera (rows 4 and 5).
Training on our renders lowers the mean error through a single sequence the earlier rows track poorly (rows 5 and 6), and the IMU, with every image, lowers it 1.8 times (row 7).
Without the IMU, the official intrinsics then remain slightly more accurate (rows 6 and 6b), whereas with the IMU, self-calibration matches them (\cref{tab:tier_a}).

The gyroscope term and the lens prior matter beyond UZH-FPV.
Removing the gyroscope term or the global solves raises the mean error (rows 9 and 10), and removing the lens prior raises it by 9\,\% (row 8).
On the other held-out datasets, the mapping error of the intrinsics grows on every dataset without the lens prior, and \name loses sequences and accuracy on most of them without the gyroscope term (\cref{sec:supp_prior_gyro}).

The IMU also makes \name efficient.
With 16 instead of 96 patches per frame, \name with the IMU keeps its accuracy at a 1.2 times higher rate, whereas without the IMU its error grows 2.4 times (\cref{fig:patches}, right).
\label{sec:exp_runtime}\name processes every image in about 30\,ms on an NVIDIA RTX~5090 on EuRoC V1\_01 and TUM-VI room1 (\cref{tab:supp_timing}).

\paragraph{Limitations.}
\label{sec:limitations}

Under critical motions~\cite{sturm1997cvpr}, such as planar, purely translational~\cite{zhuang2019iros}, or orbital motion, the images alone leave the intrinsics ambiguous, which the lens prior and the intrinsics estimation cannot resolve.
On the 4Seasons car sequences, even with the official calibration, the scale over 100-m stretches varies by about 3\,\%, against 1\,\% for DM-VIO, and when \name estimates the lever arm, near-planar motion leaves it 8 to 10 centimeters off.
The estimated focal length is biased by a few tenths of a percent, $+0.2$\,\% in median on the held-out sequences (\cref{tab:calibration}).
We do not model rolling shutter.
\name also starts later than most visual-inertial systems, and we score its start-up poses, which receive the scale estimated after the start-up (\cref{sec:supp_startup}).
We recover the time offset only in part.
On UZH-FPV, whose offsets range from 8 to 17\,ms, the median error is about 5\,ms.

\section{Conclusion}
\label{sec:conclusion}

We presented \name, a learned visual-inertial odometry that estimates its calibration online, for any lens, starting without calibration, under a lens prior learned from real lenses.
With the official calibration, \name is as accurate as the best visual-inertial systems on most of the seven public datasets and fails on fewer sequences than any of them.
Without calibration, it tracks more than twice as many held-out sequences as the best of them.

{
    \small
    \bibliographystyle{ieeenat_fullname}
    \bibliography{references}
}

\setcounter{section}{0}
\setcounter{table}{0}
\setcounter{figure}{0}
\setcounter{equation}{0}
\renewcommand{\theHsection}{S\arabic{section}}
\renewcommand{\theHtable}{S\arabic{table}}
\renewcommand{\theHfigure}{S\arabic{figure}}
\renewcommand{\theHequation}{S\arabic{equation}}
\maketitlesupplementary
\renewcommand{\thesection}{S\arabic{section}}
\renewcommand{\thetable}{S\arabic{table}}
\renewcommand{\thefigure}{S\arabic{figure}}
\renewcommand{\theequation}{S\arabic{equation}}
\setcounter{dbltopnumber}{3}
\renewcommand{\dbltopfraction}{0.95}
\renewcommand{\dblfloatpagefraction}{0.6}
\renewcommand{\textfraction}{0.05}
\renewcommand{\floatpagefraction}{0.25}
\makeatletter
\setlength{\@fptop}{0pt}\setlength{\@dblfptop}{0pt}
\makeatother

\section{\texorpdfstring{Overview}{Overview}}
\label{sec:supp_overview}

This supplementary material details the benchmark protocol (\cref{sec:supp_protocol}) and reports all results in the
three calibration settings (\cref{sec:supp_results}). It verifies our installations of the baselines
(\cref{sec:supp_repro}), details the parts of the method that the paper refers to (\cref{sec:supp_method}), and reports
further experiments to validate the methodology presented in the main paper (\cref{sec:supp_more}). Finally, it lists
the error of every method on every sequence (\cref{sec:supp_perseq}) and shows qualitative results
(\cref{sec:supp_qualitative}).

\section{Benchmark protocol}
\label{sec:supp_protocol}

\paragraph{Datasets.} The benchmark includes 134 sequences of seven datasets, about 175\,km in total
(\cref{tab:supp_datasets}). EuRoC and the TUM-VI rooms, corridors, and slides are development data, and the other 109
sequences are held out. The network is trained only on our renders, and no sequence of the benchmark enters its training. Every method uses the first camera of each rig, which on TUM RS-VI is the left camera in
global-shutter mode. On 4Seasons, all methods receive the upper $800 \times 304$ pixels of each image, which exclude
the hood of the car, following DM-VIO~\cite{vonstumberg2022ral}. For LaMAria, every method receives the closest Kannala-Brandt fit~\cite{kannala2006pami} of its official Aria fisheye
model.

\paragraph{Calibration settings.} With the official calibration (a), the official time offset is applied to the image
timestamps, and methods that support only the pinhole model receive images rectified to a centered pinhole with a
$90^\circ$ field of view. The nominal calibration (b) derives the focal length from the field of view $\mathrm{FOV}$
stated in the datasheet (\cref{tab:supp_tierb}). With $\ell$ the image width or diagonal, whichever the datasheet
refers to, $f = (\ell/2)/\tan(\mathrm{FOV}/2)$ for the perspective projection of EuRoC and $f = (\ell/2)/(\mathrm{FOV}/2)$
for the equidistant projection of the other datasets. It centers the principal point, sets the distortion, the lever arm, and the time
offset to zero, and takes the axis-aligned camera-IMU rotation nearest the official one, including the stated
$45^\circ$ mounting of some UZH-FPV sequences. Without calibration (c), the
focal length is half the image width and the camera-IMU rotation is the identity. Both settings keep the camera model
of the official calibration with zero distortion, which on all six held-out datasets is the equidistant projection
from which \name starts. In (b), \name starts its self-calibration from the nominal intrinsics instead. On the held-out datasets, the visual-inertial competitors thus start from the same intrinsics
as \name in (b) and (c), and from the same camera-IMU calibration in (c). In (b) and (c), we enable online calibration as follows: VINS-Mono, OKVIS2, and ROVIO estimate the camera-IMU rotation and lever arm, OpenVINS also the intrinsics and the
time offset, and DroidCalib the intrinsics. VINS-Mono estimates the time offset online in all three settings, in (a) on top of the official offset applied to the timestamps.

\paragraph{Baselines.}
Each method runs with its authors' configuration for a dataset whenever one exists.
For the other datasets, we start from its EuRoC configuration, or from the TUM-VI demonstration for DBA-Fusion, and
tune its parameters to improve its results, per dataset and never per sequence. The IMU noise
model comes from the dataset or the sensor datasheet, and we also fine-tune it where this improves the results. This care matters, because camera-IMU fusion is
sensitive to these parameters, and most visual-inertial systems fail when they are poorly chosen. \name, in contrast, runs with the same configuration on every
dataset, without any tuning. On EuRoC, the
configuration of DM-VIO starts the estimation at a later image than the first one, which removes failures and poor
estimates at the start and improves its results. For a fair comparison, all methods, DM-VIO included, start from the first measurement of each
sequence. Loop closure is disabled for
all of them.
In (c), VINS-Mono and OpenVINS, the two competitors that track the most held-out sequences without calibration, also
run with the intrinsics that AnyCalib~\cite{tiradogarin2025iccv} predicts from the first image of each sequence.

\paragraph{Evaluation.} One script based on evo~\cite{grupp2017evo} scores all methods, with SE(3) alignment for the
visual-inertial systems and Sim(3) alignment for the visual systems. On Hilti 2022, the error is the root-mean-square
error at the control points of the challenge, and on LaMAria it is computed against the pseudo ground truth of 21 of its
23 training sequences. A run fails if it crashes, if its poses are missing or non-finite, if they cover less than
90\,\% of the sequence, or if its error reaches $\tau$ (\cref{tab:supp_datasets}). A run that is still going after five
times the sequence duration, ten times for OKVIS2 and twenty for DroidCalib, is stopped and counts as a crash. Non-deterministic methods, \name included, run five times per sequence with different
seeds. A sequence fails when at least half of its runs fail, and its error is otherwise the median over its runs. As in
DM-VIO~\cite{vonstumberg2022ral}, the visual systems are not evaluated on TUM-VI, whose corridor, slides, magistrale,
and outdoor sequences have ground truth only in the room where each recording starts and ends. DPVO and DROID-SLAM are evaluated with the official
calibration only: with a nominal or no calibration, their median error is close to that of a motionless
trajectory on every dataset. DROID-SLAM is not run on 12 long sequences, eleven of LaMAria and one of 4Seasons,
which exceed the memory of our GPU.

\begin{table*}[!tb]
  \caption{\textbf{The benchmark: 134 sequences of seven datasets, recorded by drones, handheld rigs, a car, and smart
    glasses.} EuRoC and the TUM-VI rooms, corridors, and slides are development data, and all other sequences are held
    out. No sequence of the benchmark enters the training of the network. Length is the mean trajectory length of a dataset, and a run fails when its error reaches $\tau$, 10\,\% of that
    length. For TUM-VI we use the route lengths of~\cite{schubert2018iros}, since its motion capture covers only the room,
    and for Hilti 2022 the median path length of the successful runs with the official calibration, since only three of
    its sequences have a dense ground truth. $^\ddagger$16 recordings; Exp23 is released in three parts, which we
    evaluate as separate sequences.}
  \centering
  {\footnotesize
  \renewcommand{\arraystretch}{1.2}
  \setlength{\tabcolsep}{3pt}
  \begin{tabular}{@{}llcllrr@{}}
    \toprule
    \rowcolor{colorSep}
    \textbf{Dataset} & \textbf{Platform} & \textbf{Sequences} & \textbf{Split} & \textbf{Camera (official model)}
      & \textbf{Length [m]} & $\boldsymbol{\tau}$ \textbf{[m]} \\
    \midrule
    EuRoC~\cite{burri2016ijrr} & drone & 11 & development & $752 \times 480$, radial-tangential & 81.3 & 8.1 \\
    TUM-VI~\cite{schubert2018iros}, rooms, corridors, slides & handheld & 14 & development & $512 \times 512$, Kannala-Brandt & 212 & 21.2 \\
    TUM-VI, magistrale, outdoors & handheld & 14 & held out & $512 \times 512$, Kannala-Brandt & 1188 & 118.8 \\
    UZH-FPV~\cite{delmerico2019icra} & racing drone & 16 & held out & $640 \times 480$, Kannala-Brandt & 204.6 & 20.5 \\
    4Seasons~\cite{wenzel2020gcpr,wenzel2025ijcv} & car & 30 & held out & $800 \times 400$, Kannala-Brandt & 4270 & 427 \\
    Hilti 2022~\cite{zhang2023ral} & handheld & 18$^\ddagger$ & held out & $720 \times 540$, Kannala-Brandt & 158.9 & 15.9 \\
    LaMAria~\cite{krishnan2025iccv} & smart glasses & 21 & held out & $640 \times 480$, Aria fisheye & 951.9 & 95.2 \\
    TUM RS-VI~\cite{schubert2019iros} & handheld & 10 & held out & $1280 \times 1024$, Kannala-Brandt & 44.2 & 4.4 \\
    \bottomrule
  \end{tabular}%
  }%
  \label{tab:supp_datasets}
\end{table*}

\begin{table}[!tb]
  \caption{\textbf{With a nominal calibration (b), every method starts from the focal length implied by the datasheet,
    which can be far from the official one.} Columns: the focal length $f$ computed from the stated field of view, the projection of the official model that selects its formula, the official
    focal length, and their relative difference. $^\dagger$Not stated in the datasheet; read as diagonal.}
  \centering
  {\footnotesize
  \renewcommand{\arraystretch}{1.2}
  \setlength{\tabcolsep}{3pt}
  \begin{tabular}{@{}lllccc@{}}
    \toprule
    \rowcolor{colorSep}
    \textbf{Dataset} & \textbf{Field of view} & \textbf{Projection} & $\boldsymbol{f}$ \textbf{[px]} & \textbf{Official} & \textbf{Error} \\
    \midrule
    EuRoC & $98^\circ$ horizontal & perspective & 326.9 & 458.6 & $-29$\,\% \\
    TUM-VI & $195^\circ$ diagonal & equidistant & 212.8 & 191.0 & $+11$\,\% \\
    UZH-FPV & $186^\circ$ diagonal$^\dagger$ & equidistant & 246.4 & 278.7 & $-12$\,\% \\
    4Seasons & $77^\circ$ horizontal & equidistant & 595.3 & 528.0 & $+13$\,\% \\
    Hilti 2022 & $126^\circ$ horizontal & equidistant & 327.4 & 351.3 & $-7$\,\% \\
    LaMAria & $150^\circ$ horizontal & equidistant & 244.5 & 241.6 & $+1$\,\% \\
    TUM RS-VI & $101^\circ$ horizontal & equidistant & 726.1 & 743.4 & $-2$\,\% \\
    \bottomrule
  \end{tabular}%
  }%
  \label{tab:supp_tierb}
\end{table}

\section{\texorpdfstring{Results in all calibration settings}{Results in all calibration settings}}
\label{sec:supp_results}

\subsection{\texorpdfstring{Accuracy}{Accuracy}}
\label{sec:supp_accuracy}

\begin{figure*}[!tb]
  \centering
  \includegraphics[width=\textwidth]{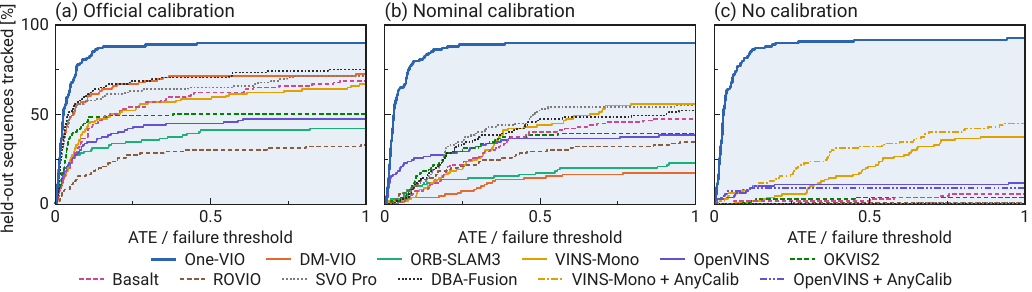}%
  \caption{\textbf{Cumulative error curves of the held-out sequences: \name has the highest curve in all three settings.} The
    share of the held-out sequences tracked with an error below a fraction of $\tau$. The area under each curve is the AUC of
    \cref{tab:robustness}, including the two AnyCalib variants in (c).}
  \label{fig:cumulative}
\end{figure*}

\Cref{tab:supp_full_a,tab:supp_full_b,tab:supp_full_c} report every method in the three settings, and
\cref{fig:cumulative} shows the cumulative error curves of the held-out sequences. The visual systems are aligned with
Sim(3), so they do not compete with the visual-inertial systems. The visual-only rows of \cref{tab:ablation} come from separate runs on every second image, so their errors differ from these tables.
Against each visual-inertial competitor, \name has the lower error on most of the held-out sequences that both
track with the official calibration, with a median error ratio from 0.91 for DM-VIO to 0.20 for ROVIO. When the
failure threshold is lowered, \name still tracks most held-out sequences in every setting, whereas without
calibration the competitors track few of them (\cref{tab:supp_thresholds}).

\newcommand{\fullheader}{%
    \toprule
    \rowcolor{colorSep}
    \textbf{Method} & \textbf{Runs} & \multicolumn{2}{c}{\textbf{Development}} & \multicolumn{6}{c}{\textbf{Held out}} \\
    \cmidrule(r){1-2}\cmidrule(lr){3-4}\cmidrule(l){5-10}
    ATE [m] $\downarrow$ & & \twoline{EuRoC}{(11)} & \twoline{TUM-VI}{(14)} & \twoline{TUM-VI}{(14)} & \twoline{UZH-FPV}{(16)}
      & \twoline{4Seasons}{(30)} & \twoline{Hilti 2022}{(18)} & \twoline{LaMAria}{(21)} & \twoline{TUM RS-VI}{(10)} \\
    \midrule}

\begin{table*}[!tb]
  \caption{\textbf{With the official calibration (a), \name is as accurate as the best visual-inertial systems and fails
    less often than all of them.} Each cell gives the mean / median ATE [m] over the sequences that a method tracks and,
    in parentheses, its failed / evaluated sequences. The marks rank the visual-inertial methods by their average rank
    over the sequences, as in \cref{tab:tier_a}. The visual
    systems are aligned with Sim(3) and do not compete. n/a: not evaluated; --: every sequence failed; $^*$DROID-SLAM is
    not run on 12 long sequences.}
  \centering
  {\footnotesize
  \renewcommand{\arraystretch}{1.1}
  \setlength{\tabcolsep}{2.2pt}
  \begin{tabular}{@{}lc*{8}{c}@{}}
    \fullheader
    DM-VIO & 5 & \ndc \twoline{\underline{0.11 / 0.08}}{(1/11)} & \twoline{0.25 / 0.13}{(0/14)} & \ndc \twoline{\underline{15.74 / 4.36}}{(0/14)} & \twoline{0.83 / 0.82}{(10/16)} & \fs \twoline{20.86 / 5.61}{(3/30)} & \twoline{1.10 / 0.65}{(6/18)} & \twoline{11.43 / 6.03}{(11/21)} & \twoline{0.07 / 0.06}{(0/10)} \\
    ORB-SLAM3 & 5 & \twoline{0.08 / 0.05}{(3/11)} & \fs \twoline{0.24 / 0.02}{(0/14)} & \twoline{11.92 / 7.46}{(2/14)} & \twoline{1.00 / 0.80}{(11/16)} & \twoline{200.14 / 180.79}{(23/30)} & \twoline{--}{(18/18)} & \twoline{4.62 / 4.35}{(9/21)} & \fs \twoline{0.06 / 0.03}{(0/10)} \\
    VINS-Mono & 1 & \twoline{0.15 / 0.13}{(0/11)} & \twoline{0.83 / 0.55}{(0/14)} & \twoline{23.80 / 12.47}{(2/14)} & \twoline{1.15 / 1.17}{(8/16)} & \twoline{66.89 / 26.62}{(8/30)} & \twoline{1.07 / 0.70}{(5/18)} & \twoline{50.20 / 53.26}{(12/21)} & \twoline{0.27 / 0.23}{(1/10)} \\
    OpenVINS & 1 & \twoline{0.09 / 0.06}{(5/11)} & \twoline{0.34 / 0.09}{(5/14)} & \twoline{29.43 / 12.18}{(11/14)} & \twoline{0.81 / 0.60}{(6/16)} & \twoline{57.15 / 57.15}{(29/30)} & \twoline{2.21 / 1.93}{(8/18)} & \ndc \twoline{\underline{14.38 / 7.07}}{(3/21)} & \twoline{0.06 / 0.06}{(0/10)} \\
    OKVIS2 & 5 & \twoline{0.16 / 0.15}{(0/11)} & \twoline{0.74 / 0.57}{(0/14)} & \twoline{9.76 / 4.41}{(5/14)} & \twoline{1.13 / 0.83}{(1/16)} & \twoline{19.37 / 19.37}{(28/30)} & \fs \twoline{0.35 / 0.31}{(1/18)} & \twoline{5.89 / 3.62}{(17/21)} & \twoline{0.16 / 0.13}{(2/10)} \\
    Basalt & 1 & \twoline{0.23 / 0.15}{(1/11)} & \twoline{0.26 / 0.21}{(0/14)} & \twoline{16.60 / 8.40}{(1/14)} & \twoline{1.54 / 1.30}{(1/16)} & \twoline{114.95 / 54.91}{(14/30)} & \twoline{1.91 / 0.85}{(7/18)} & \twoline{14.95 / 14.21}{(9/21)} & \twoline{1.33 / 0.79}{(2/10)} \\
    ROVIO & 1 & \twoline{0.50 / 0.39}{(1/11)} & \twoline{0.96 / 0.42}{(0/14)} & \twoline{29.07 / 19.63}{(6/14)} & \twoline{2.32 / 2.08}{(12/16)} & \twoline{--}{(30/30)} & \twoline{1.47 / 1.47}{(16/18)} & \twoline{26.17 / 17.62}{(9/21)} & \twoline{0.17 / 0.17}{(0/10)} \\
    SVO Pro & 5 & \twoline{0.16 / 0.19}{(3/11)} & \twoline{3.66 / 2.37}{(2/14)} & \twoline{10.03 / 7.60}{(7/14)} & \fs \twoline{0.91 / 0.66}{(1/16)} & \twoline{53.84 / 7.65}{(4/30)} & \twoline{3.34 / 0.70}{(1/18)} & \twoline{1.89 / 1.26}{(18/21)} & \twoline{0.08 / 0.08}{(0/10)} \\
    DBA-Fusion & 1 & \twoline{0.85 / 0.21}{(5/11)} & \twoline{0.61 / 0.37}{(0/14)} & \fs \twoline{6.05 / 4.18}{(0/14)} & \twoline{1.10 / 0.71}{(0/16)} & \ndc \twoline{\underline{44.25 / 8.51}}{(1/30)} & \twoline{3.66 / 1.39}{(8/18)} & \twoline{1.46 / 1.57}{(18/21)} & \twoline{0.12 / 0.08}{(0/10)} \\
    \midrule
    DPVO (Sim3) & 5 & \twoline{0.14 / 0.15}{(0/11)} & n/a & n/a & \twoline{3.49 / 2.59}{(0/16)} & \twoline{53.29 / 24.76}{(4/30)} & \twoline{3.99 / 1.91}{(1/18)} & \twoline{33.01 / 24.73}{(6/21)} & \twoline{0.28 / 0.08}{(0/10)} \\
    DROID-SLAM (Sim3) & 5 & \twoline{0.18 / 0.18}{(0/11)} & n/a & n/a & \twoline{3.81 / 3.95}{(0/16)} & \twoline{85.38 / 42.79}{(5/29*)} & \twoline{3.35 / 1.42}{(1/18)} & \twoline{27.21 / 9.82}{(0/10*)} & \twoline{0.08 / 0.08}{(0/10)} \\
    DroidCalib (Sim3) & 5 & \twoline{0.12 / 0.10}{(0/11)} & n/a & n/a & \twoline{2.04 / 0.81}{(10/16)} & \twoline{45.62 / 17.15}{(12/30)} & \twoline{2.96 / 1.88}{(2/18)} & \twoline{--}{(21/21)} & \twoline{0.06 / 0.05}{(0/10)} \\
    \midrule
    \twolinel{\name}{official calibration} & 5 & \fs \twoline{0.10 / 0.10}{(0/11)} & \ndc \twoline{\underline{0.41 / 0.17}}{(0/14)} & \twoline{4.99 / 1.80}{(4/14)} & \ndc \twoline{\underline{0.87 / 0.69}}{(0/16)} & \twoline{25.71 / 13.87}{(3/30)} & \ndc \twoline{\underline{0.42 / 0.36}}{(1/18)} & \fs \twoline{5.07 / 2.46}{(3/21)} & \ndc \twoline{\underline{0.05 / 0.04}}{(0/10)} \\
    \bottomrule
  \end{tabular}%
  }%
  \label{tab:supp_full_a}
\end{table*}

\begin{table*}[!tb]
  \caption{\textbf{With a nominal calibration (b), the visual-inertial competitors fail on a large share of the held-out
    sequences, and \name keeps tracking.} Each cell gives the mean / median ATE [m] over the sequences that a method
    tracks and, in parentheses, its failed / evaluated sequences. The marks rank the visual-inertial methods by their
    average rank over the sequences. n/a: not evaluated; --: every sequence failed.}
  \centering
  {\footnotesize
  \renewcommand{\arraystretch}{1.1}
  \setlength{\tabcolsep}{2.2pt}
  \begin{tabular}{@{}lc*{8}{c}@{}}
    \fullheader
    DM-VIO & 5 & \twoline{--}{(11/11)} & \twoline{7.54 / 6.31}{(4/14)} & \twoline{57.00 / 61.67}{(9/14)} & \twoline{--}{(16/16)} & \twoline{128.23 / 136.20}{(24/30)} & \twoline{4.76 / 4.41}{(14/18)} & \twoline{--}{(21/21)} & \twoline{0.28 / 0.29}{(6/10)} \\
    ORB-SLAM3 & 5 & \twoline{1.27 / 1.27}{(10/11)} & \twoline{5.93 / 6.48}{(10/14)} & \twoline{51.87 / 66.05}{(9/14)} & \twoline{6.47 / 6.35}{(12/16)} & \twoline{296.16 / 304.55}{(26/30)} & \twoline{1.93 / 1.93}{(17/18)} & \twoline{15.17 / 15.17}{(20/21)} & \twoline{0.26 / 0.27}{(0/10)} \\
    VINS-Mono & 1 & \twoline{5.09 / 5.09}{(9/11)} & \twoline{3.65 / 3.29}{(3/14)} & \ndc \twoline{\underline{34.86 / 27.47}}{(3/14)} & \twoline{1.56 / 1.56}{(15/16)} & \twoline{206.12 / 159.79}{(14/30)} & \twoline{5.60 / 5.11}{(7/18)} & \ndc \twoline{\underline{25.15 / 23.82}}{(2/21)} & \twoline{0.68 / 0.49}{(7/10)} \\
    OpenVINS & 1 & \twoline{0.32 / 0.32}{(10/11)} & \twoline{0.29 / 0.09}{(6/14)} & \twoline{51.30 / 47.34}{(9/14)} & \twoline{0.77 / 0.63}{(6/16)} & \twoline{81.50 / 89.41}{(24/30)} & \twoline{2.82 / 3.11}{(9/18)} & \twoline{18.20 / 18.20}{(19/21)} & \fs \twoline{0.05 / 0.05}{(0/10)} \\
    OKVIS2 & 5 & \twoline{3.56 / 3.19}{(3/11)} & \twoline{1.67 / 0.89}{(8/14)} & \twoline{19.77 / 18.37}{(9/14)} & \twoline{5.23 / 4.06}{(1/16)} & \twoline{--}{(30/30)} & \ndc \twoline{\underline{2.05 / 1.56}}{(1/18)} & \twoline{0.66 / 0.66}{(20/21)} & \twoline{0.66 / 0.41}{(5/10)} \\
    Basalt & 1 & \ndc \twoline{\underline{3.17 / 2.58}}{(1/11)} & \twoline{4.44 / 2.61}{(0/14)} & \twoline{33.68 / 21.59}{(4/14)} & \twoline{6.08 / 4.91}{(2/16)} & \twoline{184.74 / 159.13}{(17/30)} & \twoline{3.78 / 3.09}{(8/18)} & \twoline{--}{(21/21)} & \twoline{0.90 / 0.32}{(5/10)} \\
    ROVIO & 1 & \twoline{--}{(11/11)} & \ndc \twoline{\underline{3.20 / 1.62}}{(0/14)} & \twoline{50.86 / 36.47}{(4/14)} & \twoline{8.88 / 8.38}{(11/16)} & \twoline{--}{(30/30)} & \twoline{2.58 / 2.58}{(16/18)} & \twoline{23.89 / 24.35}{(10/21)} & \twoline{0.29 / 0.28}{(0/10)} \\
    SVO Pro & 5 & \twoline{6.89 / 6.89}{(10/11)} & \twoline{3.17 / 1.61}{(11/14)} & \twoline{--}{(14/14)} & \twoline{6.20 / 4.65}{(2/16)} & \twoline{114.97 / 93.00}{(8/30)} & \twoline{3.64 / 3.15}{(4/18)} & \twoline{--}{(21/21)} & \twoline{0.54 / 0.53}{(0/10)} \\
    DBA-Fusion & 1 & \twoline{--}{(11/11)} & \twoline{4.68 / 5.79}{(9/14)} & \twoline{64.55 / 58.68}{(8/14)} & \ndc \twoline{\underline{3.33 / 2.56}}{(0/16)} & \ndc \twoline{\underline{141.47 / 109.40}}{(6/30)} & \twoline{3.68 / 4.05}{(15/18)} & \twoline{--}{(21/21)} & \twoline{0.41 / 0.35}{(2/10)} \\
    \midrule
    DPVO (Sim3) & 5 & n/a & n/a & n/a & n/a & n/a & n/a & n/a & n/a \\
    DROID-SLAM (Sim3) & 5 & n/a & n/a & n/a & n/a & n/a & n/a & n/a & n/a \\
    DroidCalib (Sim3) & 5 & \twoline{0.47 / 0.14}{(1/11)} & n/a & n/a & \twoline{2.33 / 0.72}{(3/16)} & \twoline{149.60 / 128.60}{(11/30)} & \twoline{4.33 / 4.72}{(14/18)} & \twoline{--}{(21/21)} & \twoline{0.09 / 0.06}{(0/10)} \\
    \midrule
    \name & 5 & \fs \twoline{0.10 / 0.10}{(0/11)} & \fs \twoline{0.41 / 0.23}{(0/14)} & \fs \twoline{5.44 / 2.28}{(4/14)} & \fs \twoline{0.84 / 0.60}{(0/16)} & \fs \twoline{29.62 / 13.68}{(3/30)} & \fs \twoline{0.44 / 0.39}{(3/18)} & \fs \twoline{5.22 / 2.77}{(1/21)} & \ndc \twoline{\underline{0.08 / 0.07}}{(0/10)} \\
    \bottomrule
  \end{tabular}%
  }%
  \label{tab:supp_full_b}
\end{table*}

\begin{table*}[!tb]
  \caption{\textbf{Without calibration (c), every visual-inertial competitor fails on most held-out sequences, whereas
    \name tracks almost all of them.} Each cell gives the mean / median ATE [m] over the sequences that a method tracks
    and, in parentheses, its failed / evaluated sequences. The marks rank the visual-inertial methods by their average
    rank over the sequences. The AnyCalib rows start VINS-Mono and OpenVINS from the intrinsics that AnyCalib predicts
    from the first image. n/a: not evaluated; --: every sequence failed.}
  \centering
  {\footnotesize
  \renewcommand{\arraystretch}{1.1}
  \setlength{\tabcolsep}{2.2pt}
  \begin{tabular}{@{}lc*{8}{c}@{}}
    \fullheader
    DM-VIO & 5 & \twoline{--}{(11/11)} & \twoline{2.88 / 2.88}{(13/14)} & \twoline{--}{(14/14)} & \twoline{--}{(16/16)} & \twoline{--}{(30/30)} & \twoline{--}{(18/18)} & \twoline{--}{(21/21)} & \twoline{--}{(10/10)} \\
    ORB-SLAM3 & 5 & \twoline{--}{(11/11)} & \twoline{--}{(14/14)} & \twoline{--}{(14/14)} & \twoline{--}{(16/16)} & \twoline{--}{(30/30)} & \twoline{--}{(18/18)} & \twoline{--}{(21/21)} & \twoline{--}{(10/10)} \\
    VINS-Mono & 1 & \twoline{2.46 / 2.46}{(9/11)} & \twoline{9.57 / 8.87}{(8/14)} & \twoline{50.83 / 49.89}{(8/14)} & \twoline{2.23 / 2.23}{(15/16)} & \ndc \twoline{\underline{237.20 / 247.00}}{(11/30)} & \twoline{6.77 / 7.47}{(8/18)} & \twoline{21.20 / 14.62}{(18/21)} & \twoline{1.74 / 1.74}{(8/10)} \\
    OpenVINS & 1 & \twoline{0.60 / 0.60}{(10/11)} & \twoline{--}{(14/14)} & \twoline{--}{(14/14)} & \twoline{--}{(16/16)} & \twoline{35.57 / 29.32}{(22/30)} & \twoline{--}{(18/18)} & \twoline{22.53 / 9.81}{(16/21)} & \twoline{--}{(10/10)} \\
    OKVIS2 & 5 & \ndc \twoline{\underline{1.96 / 1.72}}{(6/11)} & \twoline{--}{(14/14)} & \twoline{--}{(14/14)} & \twoline{--}{(16/16)} & \twoline{--}{(30/30)} & \twoline{3.16 / 2.00}{(14/18)} & \twoline{--}{(21/21)} & \twoline{--}{(10/10)} \\
    Basalt & 1 & \twoline{4.57 / 4.27}{(6/11)} & \twoline{8.90 / 7.73}{(8/14)} & \twoline{--}{(14/14)} & \ndc \twoline{\underline{13.65 / 13.65}}{(14/16)} & \twoline{121.15 / 26.85}{(27/30)} & \twoline{--}{(18/18)} & \twoline{47.70 / 47.70}{(20/21)} & \twoline{--}{(10/10)} \\
    ROVIO & 1 & \twoline{--}{(11/11)} & \twoline{--}{(14/14)} & \twoline{--}{(14/14)} & \twoline{5.24 / 5.24}{(15/16)} & \twoline{--}{(30/30)} & \twoline{--}{(18/18)} & \twoline{--}{(21/21)} & \twoline{--}{(10/10)} \\
    SVO Pro & 5 & \twoline{--}{(11/11)} & \twoline{--}{(14/14)} & \twoline{--}{(14/14)} & \twoline{--}{(16/16)} & \twoline{--}{(30/30)} & \twoline{10.36 / 10.36}{(17/18)} & \twoline{--}{(21/21)} & \twoline{--}{(10/10)} \\
    DBA-Fusion & 1 & \twoline{--}{(11/11)} & \twoline{--}{(14/14)} & \twoline{--}{(14/14)} & \twoline{--}{(16/16)} & \twoline{--}{(30/30)} & \twoline{--}{(18/18)} & \twoline{--}{(21/21)} & \twoline{--}{(10/10)} \\
    \midrule
    VINS-Mono + AnyCalib & 1 & \twoline{0.69 / 0.53}{(7/11)} & \ndc \twoline{\underline{1.20 / 1.05}}{(0/14)} & \ndc \twoline{\underline{21.35 / 14.04}}{(3/14)} & \twoline{4.93 / 4.93}{(14/16)} & \twoline{213.05 / 163.00}{(16/30)} & \ndc \twoline{\underline{5.27 / 4.13}}{(8/18)} & \ndc \twoline{\underline{43.99 / 38.81}}{(11/21)} & \ndc \twoline{\underline{0.46 / 0.46}}{(8/10)} \\
    OpenVINS + AnyCalib & 1 & \twoline{0.16 / 0.16}{(9/11)} & \twoline{--}{(14/14)} & \twoline{--}{(14/14)} & \twoline{--}{(16/16)} & \twoline{16.96 / 15.08}{(25/30)} & \twoline{--}{(18/18)} & \twoline{3.91 / 2.15}{(16/21)} & \twoline{--}{(10/10)} \\
    \midrule
    DPVO (Sim3) & 5 & n/a & n/a & n/a & n/a & n/a & n/a & n/a & n/a \\
    DROID-SLAM (Sim3) & 5 & n/a & n/a & n/a & n/a & n/a & n/a & n/a & n/a \\
    DroidCalib (Sim3) & 5 & \twoline{0.12 / 0.14}{(2/11)} & n/a & n/a & \twoline{2.10 / 0.69}{(8/16)} & \twoline{203.80 / 191.26}{(16/30)} & \twoline{5.79 / 5.73}{(13/18)} & \twoline{--}{(21/21)} & \twoline{0.08 / 0.05}{(0/10)} \\
    \midrule
    \name & 5 & \fs \twoline{0.11 / 0.10}{(0/11)} & \fs \twoline{0.43 / 0.27}{(0/14)} & \fs \twoline{14.55 / 2.69}{(3/14)} & \fs \twoline{0.84 / 0.57}{(0/16)} & \fs \twoline{29.49 / 15.08}{(3/30)} & \fs \twoline{0.46 / 0.42}{(1/18)} & \fs \twoline{5.74 / 4.26}{(1/21)} & \fs \twoline{0.07 / 0.07}{(0/10)} \\
    \bottomrule
  \end{tabular}%
  }%
  \label{tab:supp_full_c}
\end{table*}

\begin{table*}[!tb]
  \caption{\textbf{With stricter failure thresholds, \name still tracks most held-out sequences, whereas without calibration the competitors track few of them.} The number of the 109 held-out sequences that each method tracks with an error
    below $\tau$, $\tau/2$, $\tau/5$, and $\tau/10$, in each setting, where $\tau$ is the failure threshold of \cref{tab:supp_datasets}.}
  \centering
  {\footnotesize
  \renewcommand{\arraystretch}{1.1}
  \setlength{\tabcolsep}{4pt}
  \begin{tabular}{@{}l*{12}{c}@{}}
    \toprule
    \rowcolor{colorSep}
    & \multicolumn{4}{c}{\textbf{(a) Official}} & \multicolumn{4}{c}{\textbf{(b) Nominal}} & \multicolumn{4}{c}{\textbf{(c) None}} \\
    \cmidrule(lr){2-5}\cmidrule(lr){6-9}\cmidrule(l){10-13}
    \textbf{Method} & $\tau$ & $\tau/2$ & $\tau/5$ & $\tau/10$ & $\tau$ & $\tau/2$ & $\tau/5$ & $\tau/10$ & $\tau$ & $\tau/2$ & $\tau/5$ & $\tau/10$ \\
    \midrule
    \name & 98 & 98 & 96 & 88 & 98 & 98 & 95 & 87 & 101 & 100 & 98 & 89 \\
    DM-VIO & 79 & 78 & 73 & 63 & 19 & 16 & 6 & 4 & 0 & 0 & 0 & 0 \\
    ORB-SLAM3 & 46 & 45 & 37 & 32 & 25 & 19 & 15 & 11 & 0 & 0 & 0 & 0 \\
    VINS-Mono & 73 & 64 & 55 & 46 & 61 & 48 & 18 & 4 & 41 & 23 & 5 & 1 \\
    OpenVINS & 52 & 49 & 43 & 37 & 42 & 40 & 31 & 28 & 13 & 12 & 12 & 7 \\
    OKVIS2 & 55 & 55 & 54 & 49 & 43 & 42 & 31 & 16 & 4 & 4 & 3 & 1 \\
    Basalt & 75 & 68 & 55 & 41 & 52 & 44 & 20 & 8 & 6 & 2 & 2 & 2 \\
    ROVIO & 36 & 33 & 27 & 18 & 38 & 32 & 21 & 11 & 1 & 1 & 0 & 0 \\
    SVO Pro & 78 & 71 & 67 & 62 & 60 & 57 & 35 & 12 & 1 & 0 & 0 & 0 \\
    DBA-Fusion & 82 & 77 & 73 & 66 & 57 & 51 & 31 & 13 & 0 & 0 & 0 & 0 \\
    \bottomrule
  \end{tabular}%
  }%
  \label{tab:supp_thresholds}
\end{table*}

\subsection{Accuracy of the estimated calibration}
\label{sec:supp_calib}

\begin{figure*}[!tb]
  \centering
  \includegraphics[width=\linewidth]{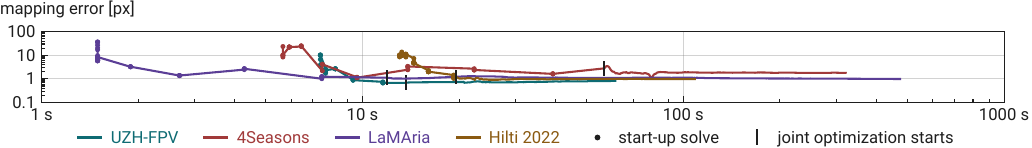}%
  \caption{\textbf{Convergence of the intrinsics without calibration.} The mapping error [\pxw] of the intrinsics that \name
    estimates, over time, for the four runs of \cref{fig:nocalib_lenses}.}
  \label{fig:nocalib_error}
\end{figure*}

\begin{figure*}[!tb]
  \centering
  \includegraphics[width=\textwidth]{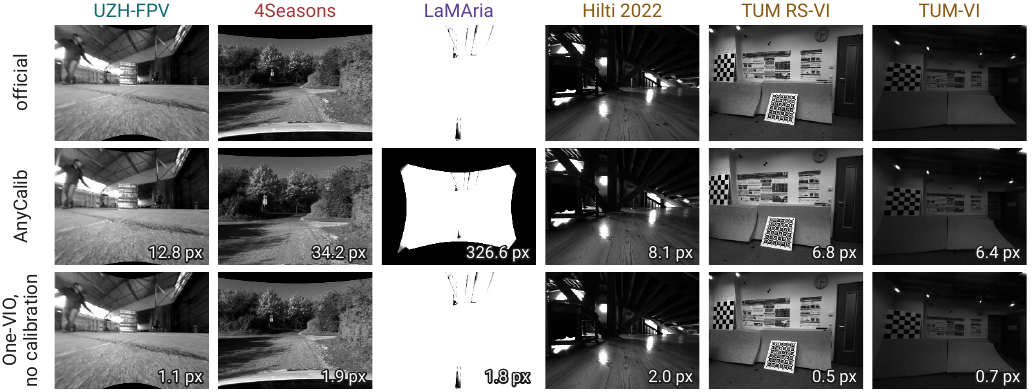}%
  \caption{\textbf{Rectification with the official intrinsics, with those of AnyCalib, and with those of \name without
    calibration.} For each held-out dataset, the first image of the sequence at the median mapping error of AnyCalib,
    on Hilti 2022 among the sequences that \name tracks, with the mapping error [\pxw] of each estimate. Both methods start from the first image of the sequence, which neither chooses: AnyCalib calibrates from this image
    alone, whereas \name accumulates evidence over the whole sequence. On LaMAria, the first image is almost fully
    overexposed, and \name still recovers the intrinsics.}
  \label{fig:supp_anycalib_rect}
\end{figure*}

\Cref{tab:supp_calibration} reports the accuracy of the estimated calibration on the development and the held-out
sequences, as \cref{tab:calibration}. We compare it with the official calibration, except the
camera-IMU rotation and lever arm of EuRoC, which we compare with Kalibr~\cite{furgale2013iros} on its calibration
recording. OKVIS2 and ROVIO do not log their calibration in the benchmark runs, so we take it from one
additional run per sequence, and their sequence counts can differ from those of the accuracy tables. Without calibration, \name starts far from the official calibration on
every dataset and ends close to it (\cref{tab:supp_start,fig:nocalib_error}). \Cref{fig:supp_anycalib_rect}
compares its intrinsics with those that AnyCalib predicts from the first image.

These results reflect the limitations stated in \cref{sec:limitations}. The lever arm is least
accurate on the 4Seasons drives (\cref{tab:supp_lim_calib}), whose near-planar motion leaves it weakly determined. On
UZH-FPV, whose official time offsets have magnitudes from 8 to 17\,ms, the estimated offset is about 5\,ms smaller in
magnitude
(\cref{tab:supp_offset}). We measure the scale of a 100-m stretch as the ratio of the estimated to the
true distance between its ends. On the 4Seasons drives, even with the official calibration, this scale varies by about
3\,\% for \name and 1\,\% for DM-VIO.

\begin{table*}[!tb]
  \caption{\textbf{\name recovers the camera-IMU rotation, the lever arm, and the intrinsics, from a nominal calibration
    (b) and without calibration (c).} Median errors over the development / held-out sequences that each method passes, whose numbers are in the second column, as in \cref{tab:calibration}. The focal-length
    error is signed. Kept: the method keeps the given value. $^\ddagger$VINS-Mono estimates the time offset online in all three settings,
    because it fails without this estimate, but its estimate is not scored. n/a: not estimated. AnyCalib: medians over all sequences,
    with a median absolute focal error of 3.5 / 9.5\,\%. \marklegend, by the absolute held-out median.}
  \centering
  {\footnotesize
  \renewcommand{\arraystretch}{1.1}
  \setlength{\tabcolsep}{4pt}
  \begin{tabular}{@{}lcccccc@{}}
    \toprule
    \rowcolor{colorSep}
    \textbf{Method} & \textbf{Sequences} & \textbf{Rotation} & \textbf{Lever arm} & \textbf{Time offset}
      & \textbf{Mapping error} & \textbf{Focal} \\
    \cmidrule(r){1-2}\cmidrule(l){3-7}
     & & [deg] $\downarrow$ & [mm] $\downarrow$ & [ms] $\downarrow$ & [\pxw] $\downarrow$ & [\%] $\downarrow$ \\
    \midrule
    \multicolumn{7}{@{}l}{\emph{(b) nominal calibration}} \\
    given value, kept & 25 / 109 (all) & 2.64 / 0.90 & 96 / 96 & 0.00 / 0.00 & 31.1 / 23.9 & +11.4 / +1.2 \\
    VINS-Mono & 13 / 61 & 0.75 / 1.80 & 268 / 69 & not scored$^\ddagger$ & kept & kept \\
    OpenVINS & 9 / 42 & \fs 0.16 / 0.34 & \ndc \underline{9 / 15} & \fs 0.07 / 0.31 & \ndc \underline{2.7 / 1.6} & \ndc \underline{+0.6 / +0.3} \\
    OKVIS2 & 14 / 44 & 1.43 / 1.55 & 171 / 41 & kept & kept & kept \\
    ROVIO & 14 / 38 & 0.69 / 1.14 & 280 / 90 & kept & kept & kept \\
    DroidCalib & 10 / 46 & n/a & n/a & n/a & 1.4 / 2.2 & +0.4 / $-$0.7 \\
    \name & 25 / 98 & \ndc \underline{0.47 / 0.49} & \fs 7 / 14 & \ndc \underline{0.20 / 0.34} & \fs 1.0 / 1.2 & \fs +0.4 / +0.2 \\
    \midrule
    \multicolumn{7}{@{}l}{\emph{(c) without calibration}} \\
    given value, kept & 25 / 109 (all) & 179.12 / 150.00 & 96 / 96 & 0.00 / 0.00 & 90.4 / 46.0 & +34.0 / +2.5 \\
    VINS-Mono & 8 / 41 & 1.28 / 2.47 & 729 / 651 & not scored$^\ddagger$ & kept & kept \\
    OpenVINS & 1 / 13 & 89.38 / 178.50 & 75 / 173 & \ndc \underline{13.71 / 16.97} & 18.3 / 47.2 & $-$17.9 / $-$22.0 \\
    OKVIS2 & 5 / 6 & \ndc \underline{7.54 / 1.89} & 71 / 73 & kept & kept & kept \\
    ROVIO & 0 / 1 & -- / 3.98 & \ndc \underline{-- / 51} & kept & kept & kept \\
    DroidCalib & 9 / 37 & n/a & n/a & n/a & \ndc \underline{1.3 / 2.4} & \ndc \underline{+0.3 / $-$0.6} \\
    AnyCalib & 25 / 109 (all) & n/a & n/a & n/a & 7.5 / 14.3 & +2.3 / $-$1.9 \\
    \name & 25 / 101 & \fs 0.41 / 0.46 & \fs 8 / 13 & \fs 0.17 / 0.34 & \fs 1.2 / 1.1 & \fs +0.4 / +0.2 \\
    \bottomrule
  \end{tabular}%
  }%
  \label{tab:supp_calibration}
\end{table*}

\begin{table*}[!tb]
  \caption{\textbf{Without calibration, \name starts far from the official calibration on every dataset and ends close
    to it.} For each dataset, the error of the initial values of (c) and the final error of \name: signed focal length, mapping
    error, camera-IMU rotation, and lever arm. The start is the equidistant projection with a focal length of half the
    image width, the identity rotation, and a zero lever arm, and a range spans the cameras of a dataset.
    Final errors: median over the tracked sequences.}
  \centering
  {\footnotesize
  \renewcommand{\arraystretch}{1.1}
  \setlength{\tabcolsep}{4pt}
  \begin{tabular}{@{}lcccccccc@{}}
    \toprule
    \rowcolor{colorSep}
    & \multicolumn{2}{c}{\textbf{Focal} [\%]} & \multicolumn{2}{c}{\textbf{Mapping error} [\pxw]}
      & \multicolumn{2}{c}{\textbf{Rotation} [deg]} & \multicolumn{2}{c}{\textbf{Lever arm} [mm]} \\
    \cmidrule(lr){2-3}\cmidrule(lr){4-5}\cmidrule(lr){6-7}\cmidrule(l){8-9}
    \textbf{Dataset} & start & \name & start & \name & start & \name & start & \name \\
    \midrule
    EuRoC & $-$18.0 & +0.5 & 40.9 & 1.3 & 89.1 & 0.43 & 71 & 15 \\
    TUM-VI, development & +34.0 & +0.3 & 90.4 & 0.8 & 179.1 & 0.37 & 96 & 6 \\
    TUM-VI, held out & +34.0 & +0.3 & 90.4 & 0.7 & 179.1 & 0.27 & 96 & 6 \\
    UZH-FPV & +14.8--16.2 & +0.1 & 35.2--37.9 & 1.1 & 120.5--150.0 & 0.46 & 22--34 & 20 \\
    4Seasons & $-$24.2 & +0.6 & 46.0 & 1.6 & 179.7 & 0.35 & 185 & 97 \\
    Hilti 2022 & +2.5 & $-$0.1 & 15.5 & 0.8 & 119.5 & 0.39 & 70 & 6 \\
    LaMAria & +32.2--32.5 & $-$0.2 & 72.8--73.3 & 1.8 & 104.6--105.0 & 0.77 & 133--134 & 5 \\
    TUM RS-VI & $-$13.9 & +0.6 & 35.5 & 2.6 & 179.4 & 0.55 & 68 & 28 \\
    \bottomrule
  \end{tabular}%
  }%
  \label{tab:supp_start}
\end{table*}

\begin{table}[!tb]
  \caption{\textbf{The lever arm of \name is least accurate on the 4Seasons drives, and its focal-length error stays
    small on every dataset.} Median lever-arm error and signed focal-length error of \name per dataset, with a nominal
    (b) and no calibration (c). The near-planar motion of the car leaves the lever arm weakly determined.}
  \centering
  {\footnotesize
  \renewcommand{\arraystretch}{1.1}
  \setlength{\tabcolsep}{3pt}
  \begin{tabular}{@{}lcccc@{}}
    \toprule
    \rowcolor{colorSep}
    & \multicolumn{2}{c}{\textbf{(b) Nominal}} & \multicolumn{2}{c}{\textbf{(c) None}} \\
    \cmidrule(lr){2-3}\cmidrule(l){4-5}
    \textbf{Dataset} & Lever [mm] & Focal [\%] & Lever [mm] & Focal [\%] \\
    \midrule
    EuRoC & 13 & +0.6 & 15 & +0.5 \\
    TUM-VI, development & 5 & +0.3 & 6 & +0.3 \\
    TUM-VI, held out & 6 & +0.3 & 6 & +0.3 \\
    UZH-FPV & 19 & +0.1 & 20 & +0.1 \\
    4Seasons & 82 & +0.5 & 97 & +0.6 \\
    Hilti 2022 & 5 & $-$0.1 & 6 & $-$0.1 \\
    LaMAria & 4 & $-$0.2 & 5 & $-$0.2 \\
    TUM RS-VI & 26 & +0.9 & 28 & +0.6 \\
    \midrule
    All held-out & 14 & +0.2 & 13 & +0.2 \\
    \bottomrule
  \end{tabular}%
  }%
  \label{tab:supp_lim_calib}
\end{table}

\subsection{Start-up time}
\label{sec:supp_startup}

\Cref{tab:supp_startup} reports the time from the first image to the first metric pose. For \name, this is the end of
the start-up, when the joint visual-inertial optimization takes over (\cref{sec:inertial}). \name
starts later than most visual-inertial systems, because it waits until the motion constrains the camera-IMU rotation
and the scale, also when the calibration is given. Its start-up still takes less than half a minute on every dataset but 4Seasons,
which is short for a system that also estimates its calibration online. On 4Seasons, the motion of the car does
not excite all six degrees of freedom, and we make no additional assumption about it, since \name treats every motion
alike, with a single configuration. Assumptions specific to car motion are left to future work. \name outputs a trajectory from the
first image, during the start-up as well. This trajectory is not yet metric at first. Once the joint optimization takes
over, \name outputs metric poses, and it rescales the poses of the start-up and aligns them with gravity. We score
them with the rest of the trajectory. ORB-SLAM3 and DBA-Fusion do not log their
initialization, so the first pose of ORB-SLAM3 gives only a lower bound, and DBA-Fusion has no entry.

\newcommand{\startupheader}{%
    \toprule
    \rowcolor{colorSep}
    \textbf{Method} & \textbf{Runs} & \multicolumn{8}{c}{\textbf{Start-up time [s]} $\downarrow$}
      & \multicolumn{2}{c}{\textbf{Sequences} $\downarrow$} \\
    \cmidrule(r){1-2}\cmidrule(lr){3-10}\cmidrule(l){11-12}
    & & EuRoC & \twoline{TUM-VI}{dev.} & \twoline{TUM-VI}{held out} & UZH-FPV & 4Seasons & \twoline{Hilti}{2022}
      & LaMAria & \twoline{TUM}{RS-VI} & \twoline{never}{started} & failed \\
    \midrule}

\begin{table*}[!tb]
  \caption{\textbf{\name starts later than most visual-inertial systems, because it waits until the motion determines
    its calibration and its scale.} The time from the first image to the first metric pose, or the first pose for the visual systems, median over the sequences of
    each dataset, in the three settings, and the sequences in which a method never starts or fails. Never started: no
    metric estimate in at least half of the runs. $\geq$: the first output pose of methods that do not log their
    initialization, a lower bound that does not compete. Not logged: the method records no initialization. --: not evaluated or no run started; $^*$DROID-SLAM is not run
    on 12 long sequences. \marklegend, among the methods with an IMU.}
  \centering
  {\footnotesize
  \renewcommand{\arraystretch}{1.1}
  \setlength{\tabcolsep}{2.6pt}
  \begin{tabular}{@{}lc*{10}{c}@{}}
    \startupheader
    \multicolumn{12}{@{}l}{\emph{(a) official calibration}} \\
    DM-VIO & 5 & 9.8 & 6.5 & 4.0 & 15 & 9.9 & 14 & 4.9 & 2.7 & 12/134 & \ndc \underline{31/134} \\
    ORB-SLAM3 & 5 & $\geq$ 6.7 & $\geq$ 3.9 & $\geq$ 1.6 & $\geq$ 11 & $\geq$ 23 & $\geq$ 40 & $\geq$ 3.1 & $\geq$ 0.6 & 23/134 & 66/134 \\
    VINS-Mono & 1 & 4.3 & 1.5 & 1.1 & 7.9 & 4.8 & 6.1 & 1.6 & 1.4 & \fs 0/134 & 36/134 \\
    OpenVINS & 1 & 5.8 & 4.9 & 4.1 & 6.9 & 9.9 & 6.3 & 2.4 & 2.3 & 4/134 & 67/134 \\
    OKVIS2 & 5 & \fs 0.0 & \fs 0.0 & \ndc \underline{0.1} & \fs 0.0 & \fs 0.0 & \ndc \underline{0.1} & \fs 0.0 & \ndc \underline{0.1} & \fs 0/134 & 54/134 \\
    Basalt & 1 & \fs 0.0 & \fs 0.0 & \fs 0.0 & \fs 0.0 & \fs 0.0 & \fs 0.0 & \fs 0.0 & \fs 0.0 & 13/134 & 35/134 \\
    ROVIO & 1 & 0.1 & 0.1 & \ndc \underline{0.1} & \fs 0.0 & 0.1 & \ndc \underline{0.1} & \fs 0.0 & \ndc \underline{0.1} & \fs 0/134 & 74/134 \\
    SVO Pro & 5 & 0.1 & 0.1 & \ndc \underline{0.1} & \fs 0.0 & \fs 0.0 & \ndc \underline{0.1} & \fs 0.0 & \ndc \underline{0.1} & \fs 0/134 & 36/134 \\
    DBA-Fusion & 1 & not logged & not logged & not logged & not logged & not logged & not logged & not logged & not logged & \fs 0/134 & 32/134 \\
    DPVO (Sim3) & 5 & 0.0 & -- & -- & 0.0 & 0.0 & 0.0 & 0.0 & 0.0 & 0/106 & 11/106 \\
    DROID-SLAM (Sim3) & 5 & 0.0 & -- & -- & 0.0 & 0.0 & 0.0 & 0.0 & 0.0 & 0/94* & 6/94* \\
    DroidCalib (Sim3) & 5 & 0.0 & -- & -- & 0.0 & 0.0 & 0.0 & -- & 0.0 & 42/106 & 45/106 \\
    \midrule
    \name & 5 & 16 & 15 & 19 & 23 & 59 & 14 & 9.6 & 2.7 & 2/134 & \fs 11/134 \\
    \midrule
    \multicolumn{12}{@{}l}{\emph{(b) nominal calibration}} \\
    DM-VIO & 5 & 74 & 6.9 & 4.1 & 21 & 9.0 & 17 & -- & 3.4 & 46/134 & 105/134 \\
    ORB-SLAM3 & 5 & $\geq$ 35 & $\geq$ 4.5 & $\geq$ 0.7 & $\geq$ 10 & $\geq$ 35 & $\geq$ 16 & $\geq$ 190 & $\geq$ 1.0 & 26/134 & 104/134 \\
    VINS-Mono & 1 & 20 & 11 & 13 & 13 & 28 & 15 & 4.8 & 6.3 & \fs 0/134 & 60/134 \\
    OpenVINS & 1 & 5.8 & 4.9 & 4.1 & 6.9 & 9.8 & 6.3 & 2.5 & 2.3 & 4/134 & 83/134 \\
    OKVIS2 & 5 & \fs 0.0 & \fs 0.0 & \ndc \underline{0.1} & \fs 0.0 & \fs 0.0 & \fs 0.0 & \fs 0.0 & \ndc \underline{0.1} & \fs 0/134 & 77/134 \\
    Basalt & 1 & \fs 0.0 & \fs 0.0 & \fs 0.0 & \fs 0.0 & \fs 0.0 & \fs 0.0 & \fs 0.0 & \fs 0.0 & 23/134 & \ndc \underline{58/134} \\
    ROVIO & 1 & 0.1 & 0.1 & \ndc \underline{0.1} & \fs 0.0 & 0.1 & \fs 0.0 & \fs 0.0 & \ndc \underline{0.1} & \fs 0/134 & 82/134 \\
    SVO Pro & 5 & 0.1 & 0.1 & \ndc \underline{0.1} & \fs 0.0 & \fs 0.0 & \fs 0.0 & \fs 0.0 & \ndc \underline{0.1} & 1/134 & 70/134 \\
    DBA-Fusion & 1 & not logged & not logged & not logged & not logged & not logged & not logged & not logged & not logged & \fs 0/134 & 72/134 \\
    DPVO (Sim3) & 5 & -- & -- & -- & -- & -- & -- & -- & -- & -- & -- \\
    DROID-SLAM (Sim3) & 5 & -- & -- & -- & -- & -- & -- & -- & -- & -- & -- \\
    DroidCalib (Sim3) & 5 & 0.0 & -- & -- & 0.0 & 0.0 & 0.0 & -- & 0.0 & 44/106 & 50/106 \\
    \midrule
    \name & 5 & 21 & 14 & 20 & 18 & 44 & 15 & 12 & 3.6 & 3/134 & \fs 11/134 \\
    \midrule
    \multicolumn{12}{@{}l}{\emph{(c) without calibration}} \\
    DM-VIO & 5 & -- & 11 & 13 & -- & 205 & -- & -- & -- & 114/134 & 133/134 \\
    ORB-SLAM3 & 5 & $\geq$ 123 & $\geq$ 143 & $\geq$ 808 & $\geq$ 73 & $\geq$ 257 & $\geq$ 147 & $\geq$ 625 & $\geq$ 41 & 55/134 & 134/134 \\
    VINS-Mono & 1 & 14 & 11 & 12 & 12 & 26 & 16 & 5.4 & 4.6 & \fs 0/134 & \ndc \underline{85/134} \\
    OpenVINS & 1 & 5.8 & 4.9 & 4.1 & 6.9 & 11 & 6.4 & 2.4 & 2.3 & 4/134 & 120/134 \\
    OKVIS2 & 5 & \fs 0.0 & \fs 0.0 & \ndc \underline{0.1} & \fs 0.0 & \fs 0.0 & \fs 0.0 & \fs 0.0 & \ndc \underline{0.1} & \fs 0/134 & 125/134 \\
    Basalt & 1 & \fs 0.0 & \fs 0.0 & \fs 0.0 & \fs 0.0 & \fs 0.0 & \fs 0.0 & \fs 0.0 & \fs 0.0 & 60/134 & 117/134 \\
    ROVIO & 1 & 0.1 & 0.1 & \ndc \underline{0.1} & \fs 0.0 & 0.1 & \fs 0.0 & \fs 0.0 & \ndc \underline{0.1} & \fs 0/134 & 133/134 \\
    SVO Pro & 5 & 0.1 & 0.1 & \ndc \underline{0.1} & \fs 0.0 & \fs 0.0 & \fs 0.0 & \fs 0.0 & \ndc \underline{0.1} & 1/134 & 133/134 \\
    DBA-Fusion & 1 & not logged & not logged & not logged & not logged & not logged & not logged & not logged & not logged & \fs 0/134 & 134/134 \\
    DPVO (Sim3) & 5 & -- & -- & -- & -- & -- & -- & -- & -- & -- & -- \\
    DROID-SLAM (Sim3) & 5 & -- & -- & -- & -- & -- & -- & -- & -- & -- & -- \\
    DroidCalib (Sim3) & 5 & 0.0 & -- & -- & 0.0 & 0.0 & 0.0 & -- & 0.0 & 55/106 & 60/106 \\
    \midrule
    \name & 5 & 22 & 14 & 20 & 20 & 44 & 16 & 14 & 4.1 & 1/134 & \fs 8/134 \\
    \bottomrule
  \end{tabular}%
  }%
  \label{tab:supp_startup}
\end{table*}

\subsection{Computational cost}
\label{sec:supp_compute}

To measure the computational cost, each method runs alone, twice, on EuRoC V1\_01 and TUM-VI room1, on a computer
with an NVIDIA RTX 5090 GPU and an Intel Core i9-14900KF CPU (\cref{tab:supp_timing}). Each method uses the CPU cores of
the benchmark, and \name runs with the official calibration.

\begin{table*}[!tb]
  \caption{\textbf{With the official calibration, \name runs faster than real time and uses less GPU memory than the other learned systems.} Time per
    image, real-time factor ($\times$RT, below one is faster than the camera), and peak memory, on EuRoC V1\_01 and TUM-VI
    room1. Cores: the CPU cores, and the GPU, that each method uses in the benchmark. Time and real-time factor are the
    mean of two runs, and the peak memory the larger of the two. \marklegend, for time, among the methods with an IMU.}
  \centering
  {\footnotesize
  \renewcommand{\arraystretch}{1.2}
  \setlength{\tabcolsep}{3pt}
  \begin{tabular}{@{}ll*{8}{c}@{}}
    \toprule
    \rowcolor{colorSep}
    \textbf{Method} & \textbf{Cores} & \multicolumn{4}{c}{\textbf{EuRoC V1\_01}} & \multicolumn{4}{c}{\textbf{TUM-VI room1}} \\
    \cmidrule(r){1-2}\cmidrule(lr){3-6}\cmidrule(l){7-10}
    & & Time [ms] $\downarrow$ & $\times$RT $\downarrow$ & RAM [GB] & GPU [GB] & Time [ms] $\downarrow$ & $\times$RT $\downarrow$
      & RAM [GB] & GPU [GB] \\
    \midrule
    DM-VIO & 4 cores & 10.4 & 0.21 & 0.17 & n/a & 14.4 & 0.29 & 0.16 & n/a \\
    ORB-SLAM3 & 4 cores & 11.8 & 0.24 & 0.63 & n/a & 15.9 & 0.32 & 0.68 & n/a \\
    VINS-Mono & 4 cores & 9.7 & 0.19 & 0.15 & n/a & 13.3 & 0.27 & 0.14 & n/a \\
    OpenVINS & 4 cores & 16.7 & 0.33 & 0.04 & n/a & 15.5 & 0.31 & 0.03 & n/a \\
    OKVIS2 & 4 cores & 19.5 & 0.39 & 0.19 & n/a & 16.7 & 0.33 & 0.19 & n/a \\
    Basalt & 1 core & \fs 5.0 & \fs 0.10 & 0.05 & n/a & \fs 5.2 & \fs 0.10 & 0.04 & n/a \\
    ROVIO & 4 cores & \fs 5.0 & \fs 0.10 & 0.37 & n/a & \ndc \underline{6.3} & \ndc \underline{0.13} & 0.35 & n/a \\
    SVO Pro & 4 cores & 12.5 & 0.25 & 0.16 & n/a & 10.0 & 0.20 & 0.14 & n/a \\
    DBA-Fusion & GPU + 3 cores & 14.2 & 0.28 & 1.60 & 7.8 & 19.4 & 0.39 & 1.63 & 7.9 \\
    DPVO & GPU + 3 cores & 11.0 & 0.22 & 1.97 & 4.0 & 11.3 & 0.23 & 1.96 & 4.5 \\
    DROID-SLAM & GPU + 3 cores & 17.4 & 0.35 & 1.51 & 9.8 & 52.3 & 1.05 & 1.53 & 9.4 \\
    DroidCalib & GPU + 3 cores & 59.1 & 1.18 & 1.58 & 9.8 & \multicolumn{4}{c}{crash} \\
    \name & GPU + 4 cores & 28.7 & 0.57 & 2.40 & 2.8 & 28.3 & 0.57 & 2.39 & 1.9 \\
    \bottomrule
  \end{tabular}%
  }%
  \label{tab:supp_timing}
\end{table*}

\section{\texorpdfstring{Reproduction of the baselines}{Reproduction of the baselines}}
\label{sec:supp_repro}

To verify our installations, we run OKVIS2, Basalt, and DPVO on EuRoC in their authors' own settings
(\cref{tab:supp_repro}), and compare every run with the official calibration with the published results of the same
method on the same sequences (\cref{tab:supp_published}). DM-VIO reproduces its published TUM-VI results, with 26 of 27
sequences within a factor of two. Most other differences stem from the protocol: OKVIS2 and Basalt were published with
two cameras, ORB-SLAM3 with loop closure, DroidCalib with its final global bundle adjustment, and the LaMAria results
with Sim(3) alignment.

\begin{table}[!tb]
  \caption{\textbf{Our installations reproduce the published EuRoC results of OKVIS2, Basalt, and DPVO in their authors'
    own settings.} The median ratio of our ATE to the published one over the sequences, and the sequences within a
    factor of two.}
  \centering
  {\footnotesize
  \renewcommand{\arraystretch}{1.2}
  \setlength{\tabcolsep}{3pt}
  \begin{tabular}{@{}lp{3.4cm}cc@{}}
    \toprule
    \rowcolor{colorSep}
    \textbf{Method} & \textbf{Setting} & \textbf{Ratio} & \textbf{Within} $\boldsymbol{2\times}$ \\
    \midrule
    OKVIS2 & stereo, authors' EuRoC file, loop closure off & 0.86 & 11 of 11 \\
    Basalt & stereo, authors' calibration and config & 0.94 & 10 of 10 \\
    DPVO & undistorted keeping the official focal, as DPVO's own code & 0.96 & 11 of 11 \\
    \bottomrule
  \end{tabular}%
  }%
  \label{tab:supp_repro}
\end{table}

\begin{table*}[!tb]
  \caption{\textbf{Our runs with the official calibration against every published result of the same method on the same
    sequences.} Published results come from the method's own paper (\cmark) or from another group, and our failure rule
    is applied to both. Columns: common sequences, sequences where neither fails, those within a factor of two, the
    median ratio of our ATE to the published one, and the failed sequences of ours only, of the published runs only, and
    of both. Most differences come from the protocol, such as two cameras or loop closure in the published runs.}
  \centering
  {\footnotesize
  \renewcommand{\arraystretch}{1.15}
  \setlength{\tabcolsep}{3.5pt}
  \begin{tabular}{@{}lllcccccc@{}}
    \toprule
    \rowcolor{colorSep}
    \textbf{Dataset} & \textbf{Method} & \textbf{Published in} & \textbf{Own} & \textbf{Seq.} & \textbf{Both pass}
      & \textbf{Within} $\boldsymbol{2\times}$ & \textbf{Ratio} & \textbf{Failed} \\
    \midrule
    EuRoC & DM-VIO & \cite{vonstumberg2022ral}, Tab.~I & \cmark & 11 & 10 & 9/10 & 1.16 & 1/0/0 \\
    EuRoC & ORB-SLAM3 & \cite{campos2021tro}, Tab.~II & \cmark & 11 & 8 & 6/8 & 1.69 & 3/0/0 \\
    EuRoC & VINS-Mono & \cite{delmerico2018icra}, Tab.~I (laptop) &  & 11 & 11 & 11/11 & 0.94 & 0/0/0 \\
    EuRoC & VINS-Mono & \cite{vonstumberg2022ral}, Tab.~I &  & 11 & 11 & 11/11 & 0.88 & 0/0/0 \\
    EuRoC & VINS-Mono & \cite{campos2021tro}, Tab.~II &  & 11 & 11 & 9/11 & 1.34 & 0/0/0 \\
    EuRoC & OpenVINS & \cite{geneva2020icra}, Tab.~II, ``mono ov slam'' & \cmark & 5 & 5 & 5/5 & 0.92 & 0/0/0 \\
    EuRoC & OKVIS2 & \cite{leutenegger2022arxiv}, Tab.~I, VIO & \cmark & 11 & 11 & 3/11 & 2.33 & 0/0/0 \\
    EuRoC & Basalt & \cite{usenko2020ral}, Tab.~I & \cmark & 10 & 9 & 6/9 & 1.59 & 1/0/0 \\
    EuRoC & ROVIO & \cite{delmerico2018icra}, Tab.~I (laptop) &  & 11 & 10 & 6/10 & 1.85 & 1/0/0 \\
    EuRoC & SVO Pro & \cite{cioffi2020iros}, Tab.~I, VIO only &  & 11 & 8 & 7/8 & 0.91 & 3/0/0 \\
    EuRoC & DBA-Fusion & \cite{zhu2025arxiv}, Tab.~1 &  & 11 & 6 & 4/6 & 1.54 & 5/0/0 \\
    EuRoC & DPVO & \cite{teed2023neurips}, Tab.~3 & \cmark & 11 & 11 & 10/11 & 1.39 & 0/0/0 \\
    EuRoC & DROID-SLAM & \cite{teed2021neurips}, Tab.~3 & \cmark & 11 & 11 & 10/11 & 0.81 & 0/0/0 \\
    EuRoC & DroidCalib & \cite{hagemann2023iccv}, suppl. Tab.~S3 & \cmark & 11 & 11 & 2/11 & 5.93 & 0/0/0 \\
    \midrule
    TUM-VI & DM-VIO & \cite{vonstumberg2022ral}, Tab.~II & \cmark & 28 & 27 & 26/27 & 1.01 & 0/1/0 \\
    TUM-VI & ORB-SLAM3 & \cite{zhou2024ral}, Tab.~I &  & 6 & 6 & 2/6 & 0.49 & 0/0/0 \\
    TUM-VI & ORB-SLAM3 & \cite{campos2021tro}, Tab.~III & \cmark & 28 & 26 & 22/26 & 1.18 & 2/0/0 \\
    TUM-VI & VINS-Mono & \cite{zhang2024arxiv}, Tab.~II &  & 17 & 17 & 11/17 & 1.23 & 0/0/0 \\
    TUM-VI & VINS-Mono & \cite{schubert2018iros}, Tab.~IV &  & 28 & 25 & 15/25 & 1.35 & 0/1/2 \\
    TUM-VI & OKVIS2 & \cite{leutenegger2022arxiv}, Tab.~II, VIO & \cmark & 28 & 23 & 13/23 & 1.74 & 5/0/0 \\
    TUM-VI & Basalt & \cite{schubert2018iros}, arXiv v3, Tab.~IV &  & 28 & 27 & 23/27 & 1.03 & 0/0/1 \\
    TUM-VI & ROVIO & \cite{schubert2018iros}, Tab.~IV &  & 28 & 22 & 15/22 & 0.78 & 3/0/3 \\
    TUM-VI & DBA-Fusion & \cite{zhou2024ral}, Tab.~I & \cmark & 14 & 14 & 14/14 & 1.03 & 0/0/0 \\
    \midrule
    UZH-FPV & VINS-Mono & \cite{vangoor2023tro}, Tab.~6 &  & 10 & 4 & 4/4 & 1.44 & 5/1/0 \\
    UZH-FPV & OpenVINS & \cite{vangoor2023tro}, Tab.~6 &  & 10 & 6 & 3/6 & 2.64 & 4/0/0 \\
    UZH-FPV & ROVIO & \cite{vangoor2023tro}, Tab.~6 &  & 10 & 2 & 1/2 & 1.99 & 4/1/3 \\
    \midrule
    4Seasons & DM-VIO & \cite{vonstumberg2022ral}, results archive & \cmark & 30 & 25 & 24/25 & 0.99 & 3/2/0 \\
    \midrule
    LaMAria & DM-VIO & \cite{krishnan2025iccv}, Tab.~2 &  & 13 & 5 & 2/5 & 0.75 & 1/3/4 \\
    LaMAria & ORB-SLAM3 & \cite{krishnan2025iccv}, Tab.~2 &  & 13 & 7 & 3/7 & 1.64 & 4/2/0 \\
    LaMAria & OpenVINS & \cite{krishnan2025iccv}, Tab.~2 &  & 13 & 13 & 9/13 & 0.62 & 0/0/0 \\
    LaMAria & DPVO & \cite{krishnan2025iccv}, Tab.~2 &  & 13 & 12 & 7/12 & 1.73 & 1/0/0 \\
    \midrule
    TUM RS-VI & ORB-SLAM3 & \cite{lang2022ral}, Tab.~III &  & 10 & 10 & 4/10 & 0.68 & 0/0/0 \\
    TUM RS-VI & VINS-Mono & \cite{lang2022ral}, Tab.~III &  & 10 & 9 & 6/9 & 1.60 & 1/0/0 \\
    \bottomrule
  \end{tabular}%
  }%
  \label{tab:supp_published}
\end{table*}

\section{\texorpdfstring{Method details}{Method details}}
\label{sec:supp_method}

\begin{table*}[!tb]
  \caption{\textbf{Every geometric step of training uses the lens of each clip, whereas DPVO trains on a single
    pinhole camera.} The update operator, the loss weights, and the optimizer are those of DPVO~\cite{teed2023neurips}.}
  \centering
  {\footnotesize
  \renewcommand{\arraystretch}{1.2}
  \begin{tabular}{@{}p{3.1cm}p{5.1cm}p{8.2cm}@{}}
    \toprule
    \rowcolor{colorSep}
    \textbf{Stage} & \textbf{DPVO} & \textbf{\name} \\
    \midrule
    Data & TartanAir~v1, one pinhole camera & the training split of the $1{,}994$ TartanAir~v2 segments, each rendered through its own sampled lens
      up to $195^\circ$, with exact intrinsics \\
    Depth & along the optical axis & along the viewing ray; pixels outside the image area of the lens at infinite distance, so
      that they produce no false targets \\
    Selection of training clips & image motion through a pinhole & image motion through the lens of the segment,
      with depth along the rays \\
    Augmentation & zoom and crop, camera scaled approximately & zoom and crop, camera updated exactly, lens shape
      unchanged \\
    Bundle adjustment in the 18 unrolled iterations & pinhole, inverse depth & our camera model, inverse distance
      along the ray, analytic Jacobians; intrinsics held at the true values \\
    Targets of the loss & reprojection through a pinhole, valid in front of the camera & reprojection through the true
      lens with depth along the rays, valid beyond $180^\circ$; only patches that project validly \\
    Update operator, loss weights, optimizer, schedule, 240k steps & --- & as in DPVO \\
    \bottomrule
  \end{tabular}%
  }%
  \label{tab:supp_training}
\end{table*}

\begin{table*}[!tb]
  \caption{\textbf{A two-stage calibration by AnyCalib and iKalibr takes hours per sequence offline, and even then most
    competitors fail more often than \name, which calibrates online in minutes.} Top, per dataset: the failed sequences without
    calibration (c) and with the two-stage calibration, and for the latter the mean / median ATE over the tracked
    sequences and the median wall time per sequence of the whole pipeline. \name: its own run without calibration. A
    sequence that iKalibr cannot calibrate counts as failed. AnyCalib and iKalibr run on an Intel Core Ultra 9 285K or
    i9-14900KF CPU, two or three runs per computer, and \name in the benchmark, two runs per NVIDIA RTX 5090 GPU.
    $^\dagger$Part of these failures may come from the lens model: AnyCalib predicts a Kannala-Brandt model, whereas the
    official model of EuRoC is radial-tangential. Bottom: the errors of the calibration that the competitors start from
    and of the one that \name estimates.}
  \centering
  {\footnotesize
  \renewcommand{\arraystretch}{1.1}
  \setlength{\tabcolsep}{4pt}
  \begin{tabular}{@{}lcccccccc@{}}
    \toprule
    \rowcolor{colorSep}
    & \multicolumn{4}{c}{\textbf{EuRoC}} & \multicolumn{4}{c}{\textbf{TUM RS-VI}} \\
    \cmidrule(lr){2-5}\cmidrule(l){6-9}
    & (c) & \multicolumn{3}{c}{two-stage} & (c) & \multicolumn{3}{c}{two-stage} \\
    \cmidrule(lr){2-2}\cmidrule(lr){3-5}\cmidrule(lr){6-6}\cmidrule(l){7-9}
    \textbf{Method} & Failed & Failed & ATE [m] $\downarrow$ & Time [s] $\downarrow$ & Failed & Failed & ATE [m] $\downarrow$ & Time [s] $\downarrow$ \\
    \midrule
    OpenVINS & 10/11 & 7/11 & 0.09 / 0.08 & 5115 & 10/10 & 0/10 & 0.06 / 0.06 & 9876 \\
    VINS-Mono & 9/11 & 3/11 & 1.04 / 0.61 & 5145 & 8/10 & 6/10 & 0.73 / 0.22 & 9887 \\
    DM-VIO & 11/11 & 9/11$^\dagger$ & 1.24 / 1.24 & 5142 & 10/10 & 5/10 & 1.03 / 1.04 & 9885 \\
    OKVIS2 & 6/11 & 5/11 & 0.76 / 0.61 & 5162 & 10/10 & 6/10 & 0.18 / 0.14 & 9895 \\
    Basalt & 6/11 & 6/11$^\dagger$ & 1.10 / 1.26 & 5115 & 10/10 & 4/10 & 1.14 / 0.88 & 9879 \\
    DBA-Fusion & 11/11 & 9/11$^\dagger$ & 1.58 / 1.58 & 5138 & 10/10 & 1/10 & 0.29 / 0.22 & 9880 \\
    \midrule
    \name & 0/11 & -- & 0.11 / 0.10 & 117 & 0/10 & -- & 0.07 / 0.07 & 126 \\
    \bottomrule
  \end{tabular}%

  \vspace{2mm}
  \begin{tabular}{@{}lcccccccc@{}}
    \toprule
    \rowcolor{colorSep}
    & \multicolumn{4}{c}{\textbf{EuRoC}} & \multicolumn{4}{c}{\textbf{TUM RS-VI}} \\
    \cmidrule(lr){2-5}\cmidrule(l){6-9}
    \textbf{Calibration} & Failed & Rot. [deg] & Lever [mm] & Focal [\%] & Failed & Rot. [deg] & Lever [mm] & Focal [\%] \\
    \midrule
    AnyCalib + iKalibr & 2/11 & 3.38 & 448 & 6.3 & 0/10 & 0.95 & 28 & 1.9 \\
    \name & 0/11 & 0.43 & 15 & 0.5 & 0/10 & 0.55 & 28 & 0.6 \\
    \bottomrule
  \end{tabular}%
  }%
  \label{tab:supp_twostage}
\end{table*}

\paragraph{Order of the polynomial.} We convert a calibration to our camera model by linear least squares of the
distortion coefficients at every pixel center, keeping its focal length and principal point. On the $90^\circ$
pinhole of TartanAir~v1, whose renders all use this single pinhole camera, two coefficients leave a model error of 0.21~\pxw{}, three leave 0.019~\pxw{}, and four
leave 0.002~\pxw{}. On two validation sequences of TartanAir~v1, the two-coefficient fit raises the median ATE of
the tracker with fixed intrinsics from 0.23 and 0.16\,m to 1.06 and 0.59\,m, about fourfold. Four coefficients fit
each of the 1,994 rendered cameras within 0.01~\pxw{} and contain exactly the Kannala-Brandt calibrations of TUM-VI,
UZH-FPV, 4Seasons, Hilti 2022, and TUM RS-VI, and the Kannala-Brandt fit of LaMAria. Only the radial-tangential calibration of
EuRoC~\cite{burri2016ijrr}, whose tangential distortion a radial model cannot represent, leaves about 0.1~\pxw{}.

\paragraph{Robust loss and weights.} In every solve, a Cauchy loss with a scale of 6 pixels acts on top of the learned
confidence weights. Since these weights are trained without supervision of their own, they are relative weights rather
than inverse variances. Before each solve, we therefore scale the information matrix $\bLambda$ of the lens prior by the
residual variance of the previous solve.

\paragraph{Gyroscope term.} With an IMU, each global solve of the start-up also compares the rotation angle between
consecutive keyframes with the angle that the gyroscope measures. For each pair of consecutive keyframes $(i, i{+}1)$
after the first keyframe, whose pose fixes the gauge, it adds the scalar residual
\begin{equation}
  e_i = \norm{\Log \bR_{i,i+1}} - \norm{\Log \Delta\bR_i(\bb_g)},
  \label{eq:supp_gyro}
\end{equation}
where $\bR_{i,i+1} \in \mathrm{SO}(3)$ is the rotation of the relative pose, and $\Delta\bR_i(\bb_g) \in \mathrm{SO}(3)$
is the gyroscope rotation preintegrated~\cite{forster2017tro} between the two image timestamps and corrected to first
order for the gyroscope bias $\bb_g \in \bbR^3$, a variable of each solve. The residual has the standard deviation
$\sigma_g \sqrt{t_{i+1} - t_i}$, where we measure the white-noise density $\sigma_g$ of the gyroscope from the
high-frequency floor of the power spectral density of its signal, instead of taking it from the dataset. Since the rotation angle is invariant under conjugation,
$\norm{\Log(\bR_{bc}\bR\bR_{bc}^\top)} = \norm{\Log\bR}$, $e_i$ does not depend on the camera-IMU rotation $\bR_{bc}$. It thus constrains the intrinsics before the
start-up has estimated that rotation: a focal length $\hat f$ instead of $f$ scales the rotation angles estimated from
the images by about $f / \hat f$.

\paragraph{Implementation.} \name tracks 96 patches per frame, and its joint optimization runs over a sliding window of keyframes. During the start-up, the global solve runs whenever the number of frames doubles, from 8 frames on. The joint
optimization takes over once the camera-IMU rotation is determined to within a fraction of a degree, the linear
alignment is well conditioned, and the scale is significantly larger than its standard deviation. After the start-up, the IMU factors first use the noise densities provided with the dataset, for an interval as long
as the start-up. Since \name uses one configuration for every dataset, it then estimates the IMU noise from the data:
one variance factor for the accelerometer and one for the gyroscope, estimated from the IMU residuals, rescale all IMU
factors. As consecutive
preintegrated factors have correlated errors, we also inflate their covariance by $(1+\rho)/(1-\rho)$, where $\rho$ is
the lag-one correlation of consecutive residuals. Each keyframe keeps the pose of the last solve of the joint optimization whose window
contains it, so the trajectory is that of a fixed-lag smoother.

\paragraph{Training.} \Cref{tab:supp_training} compares the training of \name with that of DPVO: every geometric step
uses the lens of each clip. We hold out all 195 segments of the seven environments Hospital, Gascola,
ShoreCaves, SoulCity, AbandonedFactory, Office, and JapaneseAlley, and train on 1,670 of the other segments with
1.20\,M frames. The remaining 129 segments fail our consistency check of the source depth, may share a map with a
held-out environment, or lie on the trajectories of our validation and development segments. The horizontal fields of view span $55$--$100^\circ$ for the pinhole cameras,
$55$--$110^\circ$ for the mildly distorted ones, $70$--$150^\circ$ for the wide-angle ones, and $75$--$195^\circ$ for
the fisheyes. The 40 held-out segments of \cref{fig:lenses} are 10 per lens group, evenly spaced among the held-out
segments.

\paragraph{Lens prior.} We fit the prior to the $10{,}892$
calibrations of Lensfun~\cite{lensfun} and Gyroflow~\cite{gyroflow} in our training and validation splits, which
separate lens designs and camera bodies. Each calibration has its principal point inside the image and a diagonal field
of view of at most $180^\circ$. Each lens $i$ contributes incidence angles $\theta_{ij}$ and image radii $r_{ij}$ at a width of 640
pixels, with weights $w_{ij}$ proportional to the image area at each radius. For given distortion coefficients
$\shape_i \in \bbR^4$, the focal length that minimizes $\sum_j w_{ij} (f_i\, \gprof(\theta_{ij}; \shape_i) - r_{ij})^2$
follows in closed form,
\begin{equation}
  f_i(\shape_i) = \frac{\sum_j w_{ij}\, r_{ij}\, \gprof(\theta_{ij}; \shape_i)}{\sum_j w_{ij}\, \gprof(\theta_{ij}; \shape_i)^2},
  \label{eq:supp_prior_focal}
\end{equation}
so that the residuals depend on $\shape_i$ alone. We fit the mean $\bmu$ and the covariance $\bLambda^{-1}$ by
expectation-maximization with a Laplace approximation, alternating the maximum a posteriori estimate of each $\shape_i$
under the current Gaussian with the weighted mean and covariance of these estimates. Each lens design and each camera
body carries a total weight of one, and the likelihood of the residuals follows a calibration-error model measured on
repeated calibrations. \Cref{tab:supp_prior} reports the prior.

\begin{table}[!tb]
  \caption{\textbf{The lens prior: a Gaussian over the four distortion coefficients, learned from $10{,}892$ real lens
    calibrations.} Mean $\bmu$ and covariance $\bLambda^{-1}$, to three significant digits.}
  \centering
  {\footnotesize
  \renewcommand{\arraystretch}{1.2}
  \begin{tabular}{@{}lccccc@{}}
    \toprule
    \rowcolor{colorSep}
     & $\bmu$ & \multicolumn{4}{c}{$\bLambda^{-1}$} \\
    \midrule
    $k_1$ & 0.295 & 0.127 & 0.0452 & 0.0185 & 0.0169 \\
    $k_2$ & 0.164 & 0.0452 & 0.0499 & $-$0.0119 & 0.0292 \\
    $k_3$ & $-$0.00639 & 0.0185 & $-$0.0119 & 0.0280 & $-$0.0168 \\
    $k_4$ & 0.137 & 0.0169 & 0.0292 & $-$0.0168 & 0.0393 \\
    \bottomrule
  \end{tabular}%
  }%
  \label{tab:supp_prior}
\end{table}

\section{\texorpdfstring{Further experiments}{Further experiments}}
\label{sec:supp_more}

\subsection{\texorpdfstring{Lens prior and gyroscope term on the held-out datasets}{Lens prior and gyroscope term on the held-out datasets}}
\label{sec:supp_prior_gyro}

\Cref{tab:ablation} removes the lens prior and the gyroscope term on UZH-FPV.
\Cref{tab:supp_prior_gyro} removes each of them, without calibration, on the other held-out datasets as well.
Without the lens prior, \name tracks at most as many sequences, and the mapping error of its intrinsics grows on
every dataset but UZH-FPV. Its median error grows on every dataset but TUM RS-VI (for UZH-FPV, only the mean is
reported). Without the gyroscope term,
\name loses sequences and estimates less accurate trajectories on most datasets, most of all on the 4Seasons drives,
and its intrinsics are less accurate on every dataset but TUM RS-VI.

\begin{table*}[!tbp]
  \caption{\textbf{Without the lens prior or the gyroscope term, \name tracks fewer held-out sequences and estimates
    less accurate trajectories and intrinsics on most datasets.} \name without calibration (c), in its default
    configuration, without the lens prior, and without the gyroscope term: tracked / evaluated sequences, mean / median
    ATE over the tracked sequences (Hilti 2022: control-point error), and mapping error of the estimated intrinsics.
    UZH-FPV: rows 7 to 9 of \cref{tab:ablation}, which give the mean error only.}
  \centering
  {\footnotesize
  \renewcommand{\arraystretch}{1.1}
  \setlength{\tabcolsep}{3pt}
  \begin{tabular}{@{}lccccccccc@{}}
    \toprule
    \rowcolor{colorSep}
    & \multicolumn{3}{c}{\textbf{Default}} & \multicolumn{3}{c}{\textbf{Without lens prior}}
      & \multicolumn{3}{c}{\textbf{Without gyroscope term}} \\
    \cmidrule(lr){2-4}\cmidrule(lr){5-7}\cmidrule(l){8-10}
    \textbf{Dataset} & Tracked & ATE [m] $\downarrow$ & Map. [\pxw] $\downarrow$ & Tracked & ATE [m] $\downarrow$
      & Map. [\pxw] $\downarrow$ & Tracked & ATE [m] $\downarrow$ & Map. [\pxw] $\downarrow$ \\
    \midrule
    TUM-VI, held out & 11/14 & 14.55 / 2.69 & 0.70 & 10/14 & 11.42 / 3.03 & 0.81 & 10/14 & 14.32 / 3.92 & 1.34 \\
    UZH-FPV & 16/16 & 0.84 / -- & 1.1 & 15/16 & 0.91 / -- & 1.0 & 16/16 & 1.00 / -- & 1.2 \\
    4Seasons & 27/30 & 29.49 / 15.08 & 1.56 & 27/30 & 31.80 / 17.35 & 1.60 & 19/30 & 89.13 / 94.29 & 3.17 \\
    Hilti 2022 & 17/18 & 0.46 / 0.42 & 0.79 & 16/18 & 0.89 / 0.87 & 0.82 & 14/18 & 0.66 / 0.56 & 1.29 \\
    LaMAria & 20/21 & 5.74 / 4.26 & 1.79 & 19/21 & 5.67 / 5.21 & 1.99 & 13/21 & 8.89 / 3.92 & 1.92 \\
    TUM RS-VI & 10/10 & 0.07 / 0.07 & 2.59 & 8/10 & 0.10 / 0.06 & 3.00 & 10/10 & 0.14 / 0.09 & 1.77 \\
    \bottomrule
  \end{tabular}%
  }%
  \label{tab:supp_prior_gyro}
\end{table*}

\subsection{\texorpdfstring{Injected time offsets}{Injected time offsets}}
\label{sec:supp_offset}

To test whether \name recovers a known time offset, we shift the image timestamps of the held-out TUM RS-VI and
UZH-FPV sequences by known amounts and run \name without calibration (\cref{tab:supp_offset}). Its estimate should
then follow the shift.
On TUM RS-VI, \name recovers the shift almost exactly, as long as the shift stays well below the image interval.
A shift of a whole frame makes most runs lose track. On UZH-FPV, every run keeps tracking, but \name recovers only part
of each shift, and it keeps the bias that \cref{sec:limitations} reports.

\begin{table}[!htb]
  \caption{\textbf{\name recovers injected time offsets smaller than one frame almost exactly on TUM RS-VI, and in part on
    UZH-FPV.} The image
    timestamps are shifted by the given amount, and \name runs without calibration: tracked runs, and median signed error
    of the estimated time offset, estimated minus true, and median ATE over them.}
  \centering
  {\footnotesize
  \renewcommand{\arraystretch}{1.0}
  \setlength{\tabcolsep}{2.2pt}
  \begin{tabular}{@{}rcccccc@{}}
    \toprule
    \rowcolor{colorSep}
    & \multicolumn{3}{c}{\textbf{TUM RS-VI}} & \multicolumn{3}{c}{\textbf{UZH-FPV}} \\
    \cmidrule(lr){2-4}\cmidrule(l){5-7}
    \textbf{Shift} [ms] & Tracked & Error [ms] & ATE [m] & Tracked & Error [ms] & ATE [m] \\
    \midrule
    $-$50 & 8/50 & $-$3.5 & 0.72 & 80/80 & $-$10.0 & 0.70 \\
    $-$20 & 47/50 & $-$0.3 & 0.12 & 80/80 & +0.4 & 0.59 \\
    $-$10 & 50/50 & +0.1 & 0.08 & 80/80 & +1.8 & 0.60 \\
    $-$5 & 50/50 & +0.2 & 0.08 & 80/80 & +3.3 & 0.58 \\
    0 & 50/50 & +0.2 & 0.07 & 80/80 & +4.9 & 0.60 \\
    +5 & 50/50 & +0.2 & 0.06 & 80/80 & +7.5 & 0.61 \\
    +10 & 50/50 & +0.2 & 0.08 & 80/80 & +9.0 & 0.62 \\
    +20 & 45/50 & +0.3 & 0.11 & 80/80 & +10.2 & 0.70 \\
    +50 & 12/50 & +3.2 & 0.42 & 80/80 & +23.1 & 0.81 \\
    \bottomrule
  \end{tabular}%
  }%
  \label{tab:supp_offset}
\end{table}

\subsection{\texorpdfstring{Two-stage calibration and tracking}{Two-stage calibration and tracking}}
\label{sec:supp_twostage}

To our knowledge, no other visual-inertial system estimates the intrinsics without an initial value
(\cref{sec:related}). To compare \name quantitatively with the closest
available alternative, we assemble one from four systems. AnyCalib~\cite{tiradogarin2025iccv} predicts the intrinsics
from the first image. iKalibr~\cite{chen2025tro} then estimates the camera-IMU rotation, lever arm, and time offset
without a target, from a structure-from-motion reconstruction by COLMAP~\cite{schonberger2016cvpr}. Finally, six of the nine visual-inertial competitors start from this calibration, which cover both online
refinement and a fixed calibration. OpenVINS~\cite{geneva2020icra} refines it
online, VINS-Mono~\cite{qin2018tro} its camera-IMU rotation, lever arm, and time offset, OKVIS2 its camera-IMU
rotation and lever arm, and DM-VIO, Basalt, and DBA-Fusion keep it fixed. Neither \name nor the two-stage pipeline receives the
intrinsics, the camera-IMU rotation and lever arm, or the time offset.
We run this pipeline on EuRoC and TUM RS-VI, whose low-noise IMUs suit the default settings of iKalibr. On the
held-out datasets other than TUM RS-VI, iKalibr gives no usable calibration: its rotation initialization rejects every 4Seasons
drive, in which the car turns about the vertical axis only, and on a UZH-FPV flight its final optimization leaves the
camera-IMU rotation far off, even with weights matched to the noise of the IMU.
With the two-stage calibration, every competitor fails on more sequences than \name, which tracks all of
them (\cref{tab:supp_twostage}). The only exception is OpenVINS on TUM RS-VI, which also tracks all of them and is
slightly more accurate than \name, but only after an offline calibration of hours per sequence, whereas \name
calibrates online and its whole run takes about two minutes. The calibration of the pipeline is also far less accurate
than that of \name on EuRoC. \name thus tracks every sequence of both datasets as a single online system, with comparable
accuracy, in a fraction of the time.

\section{Per-sequence results}
\label{sec:supp_perseq}

The following tables report the error of \name and of every baseline on every sequence. Each cell gives the median
error over the runs of a method, with failed runs counted as infinite, and the number of failed runs out of all runs.
For the methods that run five times, it also gives the standard deviation over the runs. ``Fail'' marks the sequences in which at
least half of the runs failed. Their last rows reproduce the cells of
\cref{tab:supp_full_a,tab:supp_full_b,tab:supp_full_c}, and in setting (c), the last two columns start
VINS-Mono and OpenVINS from the intrinsics that AnyCalib predicts from the first image. Each method runs as often per sequence as in these three tables, except on EuRoC with the official calibration, where OpenVINS, Basalt, and ROVIO run twice. An asterisk
marks the visual systems, which are scored with Sim(3) alignment, and a dash the sequences on which they are not
evaluated. ``Not run'' marks the sequences that DROID-SLAM does not process.

\onecolumn
\begin{landscape}
\raggedbottom
\begin{center}\scriptsize\renewcommand{\arraystretch}{0.95}\setlength{\tabcolsep}{1.6pt}
\begin{minipage}{\linewidth}\centering
\captionof{table}{\textbf{TUM-VI development sequences, official calibration: ATE [m] on each sequence.} Median over the runs $\pm$ standard deviation, with failed runs / runs in parentheses.}
\begin{tabular}{l c c c c c c c c c c c c c }
\toprule
Sequence & \name & DM-VIO & ORB-SLAM3 & VINS-Mono & OpenVINS & OKVIS2 & Basalt & ROVIO & SVO Pro & DBA-Fusion & DPVO$^*$ & DROID-SLAM$^*$ & DroidCalib$^*$ \\
\midrule
corridor1 & 0.742\,{\tiny$\pm$0.072} & 0.122\,{\tiny$\pm$0.031} & 0.148\,{\tiny$\pm$0.124} & 0.951 & 0.670 & 1.20\,{\tiny$\pm$0.18} (2/5) & 0.533 & 1.91 & 4.71\,{\tiny$\pm$1.37} (2/5) & 0.435 & – & – & – \\
corridor2 & 0.276\,{\tiny$\pm$0.058} & 0.537\,{\tiny$\pm$0.099} (1/5) & 0.014\,{\tiny$\pm$0.030} & 1.65 & 0.617 & 0.742\,{\tiny$\pm$0.309} & 0.482 & 0.985 & 3.45\,{\tiny$\pm$4.40} (1/5) & 0.555 & – & – & – \\
corridor3 & 0.203\,{\tiny$\pm$0.133} & 0.233\,{\tiny$\pm$0.093} & 0.022\,{\tiny$\pm$0.036} & 1.60 & 0.647 & 2.23\,{\tiny$\pm$1.16} & 0.391 & 0.612 & 1.61\,{\tiny$\pm$0.40} & 0.378 & – & – & – \\
corridor4 & 0.151\,{\tiny$\pm$0.022} & 0.100\,{\tiny$\pm$0.005} & 0.120\,{\tiny$\pm$0.053} & 0.201 & fail & 1.15\,{\tiny$\pm$0.44} & 0.168 & 0.220 & fail (4/5) & 0.428 & – & – & – \\
corridor5 & 0.183\,{\tiny$\pm$0.031} & 0.228\,{\tiny$\pm$0.019} & 0.017\,{\tiny$\pm$0.006} & 0.635 & fail & 0.895\,{\tiny$\pm$0.406} & 0.312 & 1.01 & 21.2\,{\tiny$\pm$9.5} (2/5) & 0.360 & – & – & – \\
room1 & 0.019\,{\tiny$\pm$0.000} & 0.033\,{\tiny$\pm$0.002} & 0.018\,{\tiny$\pm$0.010} (1/5) & 0.237 & 0.072 & 0.069\,{\tiny$\pm$0.017} & 0.086 & 0.081 & 0.197\,{\tiny$\pm$0.003} & 0.122 & – & – & – \\
room2 & 0.059\,{\tiny$\pm$0.004} & 0.136\,{\tiny$\pm$0.002} & 0.012\,{\tiny$\pm$0.001} & 0.117 & 0.084 & 0.081\,{\tiny$\pm$0.007} & 0.061 & 0.203 & 0.352\,{\tiny$\pm$0.002} & 0.195 & – & – & – \\
\bottomrule
\end{tabular}
\end{minipage}
\end{center}

\begin{center}\scriptsize\renewcommand{\arraystretch}{0.95}\setlength{\tabcolsep}{1.6pt}
\begin{minipage}{\linewidth}\centering
\captionof{table}{\textbf{TUM-VI held-out sequences, official calibration: ATE [m] on each sequence.} Median over the runs $\pm$ standard deviation, with failed runs / runs in parentheses.}
\begin{tabular}{l c c c c c c c c c c c c c }
\toprule
Sequence & \name & DM-VIO & ORB-SLAM3 & VINS-Mono & OpenVINS & OKVIS2 & Basalt & ROVIO & SVO Pro & DBA-Fusion & DPVO$^*$ & DROID-SLAM$^*$ & DroidCalib$^*$ \\
\midrule
magistrale1 & 2.24\,{\tiny$\pm$0.89} & 2.37\,{\tiny$\pm$0.08} (2/5) & 1.04\,{\tiny$\pm$0.95} & 4.93 & fail & 2.37\,{\tiny$\pm$0.77} & 2.20 & 2.08 & 7.60\,{\tiny$\pm$4.49} & 1.42 & – & – & – \\
magistrale2 & 0.844\,{\tiny$\pm$0.106} & 2.08\,{\tiny$\pm$0.18} & 1.22\,{\tiny$\pm$0.29} & 3.49 & 4.26 & 3.37\,{\tiny$\pm$1.49} & 1.66 & 16.6 & 3.24\,{\tiny$\pm$1.84} & 2.36 & – & – & – \\
magistrale3 & 1.11\,{\tiny$\pm$1.21} & 1.59\,{\tiny$\pm$0.38} & 5.36\,{\tiny$\pm$2.01} & 1.14 & fail & 2.42\,{\tiny$\pm$0.56} & 2.40 & 21.3 & fail (5/5) & 1.28 & – & – & – \\
magistrale4 & 1.36\,{\tiny$\pm$0.52} & 0.763\,{\tiny$\pm$1.036} (1/5) & 0.139\,{\tiny$\pm$0.067} & 1.62 & fail & 4.86\,{\tiny$\pm$2.04} & 0.982 & 27.0 & 2.25\,{\tiny$\pm$0.90} & 0.679 & – & – & – \\
magistrale5 & 1.14\,{\tiny$\pm$0.09} & 0.953\,{\tiny$\pm$0.147} (1/5) & 1.46\,{\tiny$\pm$0.36} & 0.378 & fail & 0.572\,{\tiny$\pm$0.705} & 0.939 & 2.60 & 1.66\,{\tiny$\pm$0.56} & 1.52 & – & – & – \\
magistrale6 & 1.03\,{\tiny$\pm$0.12} & 1.02\,{\tiny$\pm$0.13} & 2.08\,{\tiny$\pm$0.30} & 9.06 & fail & 4.41\,{\tiny$\pm$1.37} & 2.65 & fail & fail (5/5) & 1.06 & – & – & – \\
outdoors1 & fail & 114.9\,{\tiny$\pm$2.0} & fail (3/5) & 59.7 & fail & fail (5/5) & fail & fail & fail (5/5) & 14.3 & – & – & – \\
\bottomrule
\end{tabular}
\end{minipage}
\end{center}

\begin{center}\scriptsize\renewcommand{\arraystretch}{0.95}\setlength{\tabcolsep}{1.6pt}
\begin{minipage}{\linewidth}\centering
\captionof{table}{\textbf{EuRoC, official calibration: ATE [m] on each sequence.} Median over the runs $\pm$ standard deviation, with failed runs / runs in parentheses.}
\begin{tabular}{l c c c c c c c c c c c c c }
\toprule
Sequence & \name & DM-VIO & ORB-SLAM3 & VINS-Mono & OpenVINS & OKVIS2 & Basalt & ROVIO & SVO Pro & DBA-Fusion & DPVO$^*$ & DROID-SLAM$^*$ & DroidCalib$^*$ \\
\midrule
MH\_01\_easy & 0.091\,{\tiny$\pm$0.032} & 0.071\,{\tiny$\pm$0.010} & fail (5/5) & 0.141 & fail (2/2) & 0.268\,{\tiny$\pm$0.051} & 0.071 & 0.368 & 0.186\,{\tiny$\pm$0.278} & 4.17 & 0.158\,{\tiny$\pm$0.030} & 0.250\,{\tiny$\pm$0.025} & 0.112\,{\tiny$\pm$0.011} \\
MH\_02\_easy & 0.098\,{\tiny$\pm$0.006} & 0.055\,{\tiny$\pm$0.010} & fail (5/5) & 0.131 & fail (2/2) & 0.177\,{\tiny$\pm$0.032} & 0.088 & 0.578 & 0.101\,{\tiny$\pm$0.042} & fail & 0.072\,{\tiny$\pm$0.005} & 0.179\,{\tiny$\pm$0.019} & 0.102\,{\tiny$\pm$0.013} \\
MH\_03\_medium & 0.107\,{\tiny$\pm$0.009} & 0.116\,{\tiny$\pm$0.028} (1/5) & 0.258\,{\tiny$\pm$0.124} (2/5) & 0.195 & fail (2/2) & 0.153\,{\tiny$\pm$0.024} & 0.351 & 0.407 & fail (5/5) & fail & 0.242\,{\tiny$\pm$0.022} & 0.191\,{\tiny$\pm$0.021} & 0.118\,{\tiny$\pm$0.006} \\
MH\_04\_difficult & 0.161\,{\tiny$\pm$0.019} & 0.385\,{\tiny$\pm$0.797} (1/5) & 0.137\,{\tiny$\pm$0.025} (1/5) & 0.189 & fail (2/2) & 0.236\,{\tiny$\pm$0.018} & 0.207 & 0.950 & fail (5/5) & fail & 0.196\,{\tiny$\pm$0.032} & 0.311\,{\tiny$\pm$0.052} & 0.228\,{\tiny$\pm$0.068} \\
MH\_05\_difficult & 0.146\,{\tiny$\pm$0.020} & 0.097\,{\tiny$\pm$0.017} & fail (5/5) & 0.297 & fail (2/2) & 0.292\,{\tiny$\pm$0.070} & 0.230 & 1.39 & 0.207\,{\tiny$\pm$0.049} & fail & 0.159\,{\tiny$\pm$0.027} & 0.329\,{\tiny$\pm$0.052} & 0.243\,{\tiny$\pm$0.018} \\
V1\_01\_easy & 0.050\,{\tiny$\pm$0.002} & 0.055\,{\tiny$\pm$0.008} & 0.035\,{\tiny$\pm$0.002} & 0.074 & 0.052 & 0.085\,{\tiny$\pm$0.009} & 0.063 & 0.120 & 0.059\,{\tiny$\pm$0.004} & 0.155 & 0.070\,{\tiny$\pm$0.003} & 0.084\,{\tiny$\pm$0.004} & 0.057\,{\tiny$\pm$0.002} \\
\bottomrule
\end{tabular}
\end{minipage}
\end{center}

\begin{center}\scriptsize\renewcommand{\arraystretch}{0.95}\setlength{\tabcolsep}{1.6pt}
\begin{minipage}{\linewidth}\centering
\captionof{table}{\textbf{4Seasons, official calibration: ATE [m] on each sequence.} Median over the runs $\pm$ standard deviation, with failed runs / runs in parentheses.}
\begin{tabular}{l c c c c c c c c c c c c c }
\toprule
Sequence & \name & DM-VIO & ORB-SLAM3 & VINS-Mono & OpenVINS & OKVIS2 & Basalt & ROVIO & SVO Pro & DBA-Fusion & DPVO$^*$ & DROID-SLAM$^*$ & DroidCalib$^*$ \\
\midrule
business\_2020-10-08\_09-30-57 & 15.4\,{\tiny$\pm$5.4} & 5.61\,{\tiny$\pm$3.43} (1/5) & 180.8\,{\tiny$\pm$36.5} (1/5) & 27.0 & fail & fail (5/5) & fail & fail & 6.84\,{\tiny$\pm$0.91} & 6.59 & 21.2\,{\tiny$\pm$3.3} & 35.2\,{\tiny$\pm$4.6} & 20.0\,{\tiny$\pm$5.8} \\
business\_2021-01-07\_13-12-23 & 18.1\,{\tiny$\pm$7.0} & 3.46\,{\tiny$\pm$0.26} & 175.0\,{\tiny$\pm$87.6} & 23.3 & fail & fail (5/5) & fail & fail & 4.56\,{\tiny$\pm$3.83} & 6.37 & 17.8\,{\tiny$\pm$3.1} & 8.13\,{\tiny$\pm$1.83} & 13.6\,{\tiny$\pm$1.2} \\
business\_2021-02-25\_14-16-43 & 9.67\,{\tiny$\pm$4.81} & 3.21\,{\tiny$\pm$0.18} & 197.6\,{\tiny$\pm$36.7} (1/5) & 28.9 & fail & fail (5/5) & 45.4 & fail & 6.18\,{\tiny$\pm$2.50} & 6.29 & 18.9\,{\tiny$\pm$2.5} & 17.7\,{\tiny$\pm$3.3} & 69.0\,{\tiny$\pm$19.6} \\
city\_2020-12-22\_11-33-15 & fail & fail (5/5) & fail (5/5) & fail & fail & fail (5/5) & fail & fail & fail (5/5) & 243.6 & fail (5/5) & fail & fail \\
city\_2021-01-07\_14-36-17 & fail & 147.7\,{\tiny$\pm$3.5} & fail (5/5) & 417.9 & fail & fail (5/5) & fail & fail & 296.2\,{\tiny$\pm$1.0} (2/5) & 243.0 & fail (5/5) & fail & fail \\
city\_2021-02-25\_11-09-49 & fail & fail (3/5) & fail (5/5) & fail & fail & fail (5/5) & fail & fail & fail (4/5) & 238.9 & fail (4/5) & not run & fail \\
country\_2020-04-07\_11-33-45 & 65.9\,{\tiny$\pm$27.9} & 60.1\,{\tiny$\pm$5.3} (1/5) & fail (5/5) & fail & fail & fail (5/5) & fail & fail & 243.2\,{\tiny$\pm$27.0} & 143.2 & 164.3\,{\tiny$\pm$86.5} & fail & fail \\
\bottomrule
\end{tabular}
\end{minipage}
\end{center}

\begin{center}\scriptsize\renewcommand{\arraystretch}{0.95}\setlength{\tabcolsep}{1.6pt}
\begin{minipage}{\linewidth}\centering
\captionof{table}{\textbf{UZH-FPV, official calibration: ATE [m] on each sequence.} Median over the runs $\pm$ standard deviation, with failed runs / runs in parentheses.}
\begin{tabular}{l c c c c c c c c c c c c c }
\toprule
Sequence & \name & DM-VIO & ORB-SLAM3 & VINS-Mono & OpenVINS & OKVIS2 & Basalt & ROVIO & SVO Pro & DBA-Fusion & DPVO$^*$ & DROID-SLAM$^*$ & DroidCalib$^*$ \\
\midrule
indoor\_45\_2 & 0.549\,{\tiny$\pm$0.050} & fail (5/5) & fail (5/5) & 0.958 & 0.503 & 0.879\,{\tiny$\pm$0.088} & 0.698 & fail & 0.662\,{\tiny$\pm$0.162} & 1.75 & 6.64\,{\tiny$\pm$0.67} & 5.32\,{\tiny$\pm$0.61} & fail \\
indoor\_45\_4 & 0.470\,{\tiny$\pm$0.048} & fail (5/5) & fail (5/5) & fail & fail & 0.714\,{\tiny$\pm$0.035} & 0.808 & fail & 0.457\,{\tiny$\pm$0.090} & 0.530 & 3.82\,{\tiny$\pm$1.60} & 4.69\,{\tiny$\pm$1.36} & 6.32\,{\tiny$\pm$1.65} \\
indoor\_45\_9 & 0.909\,{\tiny$\pm$0.032} & fail (5/5) & fail (5/5) & fail & 0.442 & fail (5/5) & 1.77 & fail & fail (3/5) & 0.547 & 6.79\,{\tiny$\pm$0.13} & 6.40\,{\tiny$\pm$0.14} & fail \\
indoor\_45\_12 & 0.657\,{\tiny$\pm$0.002} & fail (5/5) & fail (5/5) & fail & fail & 1.16\,{\tiny$\pm$0.19} & 2.48 & fail & 0.645\,{\tiny$\pm$0.009} & 1.56 & 0.961\,{\tiny$\pm$2.341} & 5.90\,{\tiny$\pm$1.73} & fail \\
indoor\_45\_13 & 0.759\,{\tiny$\pm$0.011} & fail (5/5) & fail (5/5) & fail & fail & 0.819\,{\tiny$\pm$0.046} & 0.771 & fail & 0.924\,{\tiny$\pm$0.166} & 0.641 & 4.65\,{\tiny$\pm$0.16} & 3.21\,{\tiny$\pm$0.13} & fail \\
indoor\_45\_14 & 2.06\,{\tiny$\pm$0.06} & fail (5/5) & fail (5/5) & 2.16 & 1.74 & 1.86\,{\tiny$\pm$0.05} & 2.15 & fail & 3.11\,{\tiny$\pm$4.00} & 2.01 & 7.14\,{\tiny$\pm$0.21} & 7.10\,{\tiny$\pm$0.38} & fail \\
indoor\_forward\_3 & 0.555\,{\tiny$\pm$0.022} & 0.540\,{\tiny$\pm$0.005} & fail (5/5) & fail & fail & 0.737\,{\tiny$\pm$0.016} & 0.601 & 1.08 & 0.547\,{\tiny$\pm$0.018} & 0.716 & 0.604\,{\tiny$\pm$0.053} & 1.32\,{\tiny$\pm$0.16} & 0.897\,{\tiny$\pm$0.049} \\
\bottomrule
\end{tabular}
\end{minipage}
\end{center}

\begin{center}\scriptsize\renewcommand{\arraystretch}{0.95}\setlength{\tabcolsep}{1.6pt}
\begin{minipage}{\linewidth}\centering
\captionof{table}{\textbf{Hilti 2022, official calibration: ATE [m] on each sequence.} Median over the runs $\pm$ standard deviation, with failed runs / runs in parentheses.}
\begin{tabular}{l c c c c c c c c c c c c c }
\toprule
Sequence & \name & DM-VIO & ORB-SLAM3 & VINS-Mono & OpenVINS & OKVIS2 & Basalt & ROVIO & SVO Pro & DBA-Fusion & DPVO$^*$ & DROID-SLAM$^*$ & DroidCalib$^*$ \\
\midrule
exp01\_construction\_ground\_level & 0.357\,{\tiny$\pm$0.075} & 0.569\,{\tiny$\pm$0.073} & fail (5/5) & 1.37 & 3.70 & 0.336\,{\tiny$\pm$0.052} (1/5) & 0.410 & fail & 0.680\,{\tiny$\pm$0.178} & fail & 1.88\,{\tiny$\pm$0.16} & 2.30\,{\tiny$\pm$0.20} & 1.84\,{\tiny$\pm$0.32} \\
exp02\_construction\_multilevel & 0.382\,{\tiny$\pm$0.025} & 0.637\,{\tiny$\pm$0.036} & fail (5/5) & 0.416 & fail & 0.864\,{\tiny$\pm$0.093} (2/5) & 0.343 & fail & 0.336\,{\tiny$\pm$0.102} & fail & 2.74\,{\tiny$\pm$0.39} & 1.05\,{\tiny$\pm$0.24} & 4.66\,{\tiny$\pm$0.49} \\
exp03\_construction\_stairs & fail & fail (4/5) & fail (5/5) & 2.87 & fail & fail (4/5) & fail & fail & fail (5/5) & fail & 12.4\,{\tiny$\pm$0.3} & 12.3\,{\tiny$\pm$0.9} & 11.0\,{\tiny$\pm$1.2} \\
exp04\_construction\_upper\_level & 0.209\,{\tiny$\pm$0.038} & 0.401\,{\tiny$\pm$0.031} (1/5) & fail (5/5) & 0.136 & fail & 0.129\,{\tiny$\pm$0.270} & 1.38 & fail & 4.43\,{\tiny$\pm$2.71} (1/5) & fail & 0.158\,{\tiny$\pm$0.058} & 0.293\,{\tiny$\pm$0.069} & 0.472\,{\tiny$\pm$0.090} \\
exp05\_construction\_upper\_level\_2 & 0.818\,{\tiny$\pm$0.676} & 0.324\,{\tiny$\pm$0.048} & fail (3/5) & 0.168 & 1.21 & 0.158\,{\tiny$\pm$0.015} & 13.1 & 1.92 & 0.160\,{\tiny$\pm$0.086} & fail & 0.164\,{\tiny$\pm$0.076} & 0.368\,{\tiny$\pm$0.079} & 0.352\,{\tiny$\pm$0.095} \\
exp06\_construction\_upper\_level\_3 & 0.261\,{\tiny$\pm$0.063} & 0.668\,{\tiny$\pm$0.095} (2/5) & fail (5/5) & 0.271 & 0.649 & 0.187\,{\tiny$\pm$0.017} & 0.206 & fail & 0.188\,{\tiny$\pm$0.051} & 2.60 & 0.429\,{\tiny$\pm$1.132} & 0.399\,{\tiny$\pm$0.094} & 1.90\,{\tiny$\pm$0.56} \\
\bottomrule
\end{tabular}
\end{minipage}
\end{center}

\begin{center}\scriptsize\renewcommand{\arraystretch}{0.95}\setlength{\tabcolsep}{1.6pt}
\begin{minipage}{\linewidth}\centering
\captionof{table}{\textbf{LaMAria, official calibration: ATE [m] on each sequence.} Median over the runs $\pm$ standard deviation, with failed runs / runs in parentheses.}
\begin{tabular}{l c c c c c c c c c c c c c }
\toprule
Sequence & \name & DM-VIO & ORB-SLAM3 & VINS-Mono & OpenVINS & OKVIS2 & Basalt & ROVIO & SVO Pro & DBA-Fusion & DPVO$^*$ & DROID-SLAM$^*$ & DroidCalib$^*$ \\
\midrule
R\_01\_easy & 0.214\,{\tiny$\pm$0.084} & 0.550\,{\tiny$\pm$0.092} & 0.060\,{\tiny$\pm$0.018} & 70.1 & 0.463 & 0.387\,{\tiny$\pm$0.078} & 0.234 & 2.13 & 0.324\,{\tiny$\pm$0.045} & fail & 1.31\,{\tiny$\pm$1.16} & 0.599\,{\tiny$\pm$0.175} & fail \\
R\_02\_easy & 1.23\,{\tiny$\pm$0.28} & 3.61\,{\tiny$\pm$0.65} & 3.50\,{\tiny$\pm$0.81} & 28.4 & 5.04 & 3.05\,{\tiny$\pm$1.07} & 0.569 & 15.9 & 1.26\,{\tiny$\pm$0.24} & 0.867 & 0.351\,{\tiny$\pm$0.080} & 1.81\,{\tiny$\pm$0.42} & fail \\
R\_03\_easy & 0.143\,{\tiny$\pm$0.062} & 0.195\,{\tiny$\pm$0.068} & 0.304\,{\tiny$\pm$0.038} & 12.2 & 0.395 & fail (3/5) & fail & 0.511 & fail (5/5) & 1.57 & 0.449\,{\tiny$\pm$0.123} & 0.785\,{\tiny$\pm$0.098} & fail \\
R\_04\_medium & 0.505\,{\tiny$\pm$0.048} & 4.97\,{\tiny$\pm$0.29} (2/5) & fail (3/5) & 25.9 & 2.43 & 4.19\,{\tiny$\pm$0.57} (1/5) & 7.79 & 21.9 & 4.09\,{\tiny$\pm$0.74} & 1.94 & 1.79\,{\tiny$\pm$0.79} & 7.76\,{\tiny$\pm$1.70} & fail \\
R\_05\_medium & 0.933\,{\tiny$\pm$0.096} & 5.96\,{\tiny$\pm$0.18} (1/5) & 2.47\,{\tiny$\pm$0.20} (1/5) & 36.9 & 2.24 & fail (5/5) & 13.1 & fail & fail (5/5) & fail & 4.36\,{\tiny$\pm$8.49} (1/5) & 4.74\,{\tiny$\pm$1.41} & fail \\
R\_06\_medium & 1.64\,{\tiny$\pm$0.32} & fail (5/5) & 6.02\,{\tiny$\pm$0.35} & 58.7 & 6.72 & fail (5/5) & 19.3 & 26.0 & fail (5/5) & fail & 5.47\,{\tiny$\pm$7.78} & 79.1\,{\tiny$\pm$21.2} & fail \\
R\_07\_medium & 4.41\,{\tiny$\pm$1.59} & 7.77\,{\tiny$\pm$4.11} (1/5) & 5.22\,{\tiny$\pm$0.48} & 53.3 & 5.24 & fail (5/5) & 9.23 & 33.3 & fail (5/5) & fail & 5.42\,{\tiny$\pm$1.53} & 30.2\,{\tiny$\pm$8.8} & fail \\
\bottomrule
\end{tabular}
\end{minipage}
\end{center}

\begin{center}\scriptsize\renewcommand{\arraystretch}{0.95}\setlength{\tabcolsep}{1.6pt}
\begin{minipage}{\linewidth}\centering
\captionof{table}{\textbf{TUM RS-VI, official calibration: ATE [m] on each sequence.} Median over the runs $\pm$ standard deviation, with failed runs / runs in parentheses.}
\begin{tabular}{l c c c c c c c c c c c c c }
\toprule
Sequence & \name & DM-VIO & ORB-SLAM3 & VINS-Mono & OpenVINS & OKVIS2 & Basalt & ROVIO & SVO Pro & DBA-Fusion & DPVO$^*$ & DROID-SLAM$^*$ & DroidCalib$^*$ \\
\midrule
seq1 & 0.028\,{\tiny$\pm$0.001} & 0.035\,{\tiny$\pm$0.004} & 0.009\,{\tiny$\pm$0.001} & 0.330 & 0.060 & 0.134\,{\tiny$\pm$0.035} (2/5) & fail & 0.206 & 0.029\,{\tiny$\pm$0.003} & 0.075 & 0.034\,{\tiny$\pm$0.003} & 0.029\,{\tiny$\pm$0.005} & 0.031\,{\tiny$\pm$0.006} \\
seq2 & 0.023\,{\tiny$\pm$0.002} & 0.041\,{\tiny$\pm$0.001} (1/5) & 0.007\,{\tiny$\pm$0.000} & 0.206 & 0.059 & 0.031\,{\tiny$\pm$0.008} & fail & 0.212 & 0.050\,{\tiny$\pm$0.021} & 0.118 & 0.019\,{\tiny$\pm$0.005} & 0.009\,{\tiny$\pm$0.002} & 0.016\,{\tiny$\pm$0.003} \\
seq3 & 0.034\,{\tiny$\pm$0.001} & 0.041\,{\tiny$\pm$0.003} & 0.023\,{\tiny$\pm$0.004} & fail & 0.048 & fail (3/5) & 0.963 & 0.251 & 0.111\,{\tiny$\pm$0.012} & 0.163 & 0.065\,{\tiny$\pm$0.009} & 0.069\,{\tiny$\pm$0.014} & 0.050\,{\tiny$\pm$0.007} \\
seq4 & 0.037\,{\tiny$\pm$0.002} & 0.073\,{\tiny$\pm$0.005} & 0.036\,{\tiny$\pm$0.005} & 0.496 & 0.031 & 0.116\,{\tiny$\pm$0.023} & 0.049 & 0.051 & 0.029\,{\tiny$\pm$0.001} & 0.075 & 0.138\,{\tiny$\pm$0.004} & 0.144\,{\tiny$\pm$0.006} & 0.146\,{\tiny$\pm$0.015} \\
seq5 & 0.068\,{\tiny$\pm$0.004} & 0.081\,{\tiny$\pm$0.002} & 0.011\,{\tiny$\pm$0.000} & 0.103 & 0.065 & 0.372\,{\tiny$\pm$0.060} (2/5) & 0.051 & 0.064 & 0.097\,{\tiny$\pm$0.008} & 0.085 & 0.177\,{\tiny$\pm$0.009} & 0.130\,{\tiny$\pm$0.014} & 0.072\,{\tiny$\pm$0.006} \\
seq6 & 0.024\,{\tiny$\pm$0.001} & 0.017\,{\tiny$\pm$0.001} & 0.013\,{\tiny$\pm$0.000} & 0.091 & 0.027 & 0.020\,{\tiny$\pm$0.002} & 0.616 & 0.117 & 0.022\,{\tiny$\pm$0.002} & 0.066 & 0.029\,{\tiny$\pm$0.003} & 0.027\,{\tiny$\pm$0.006} & 0.044\,{\tiny$\pm$0.009} \\
\bottomrule
\end{tabular}
\end{minipage}
\end{center}

\begin{center}\scriptsize\renewcommand{\arraystretch}{0.95}\setlength{\tabcolsep}{1.6pt}
\begin{minipage}{\linewidth}\centering
\captionof{table}{\textbf{TUM-VI development sequences, nominal calibration: ATE [m] on each sequence.} Median over the runs $\pm$ standard deviation, with failed runs / runs in parentheses.}
\begin{tabular}{l c c c c c c c c c c c c c }
\toprule
Sequence & \name & DM-VIO & ORB-SLAM3 & VINS-Mono & OpenVINS & OKVIS2 & Basalt & ROVIO & SVO Pro & DBA-Fusion & DPVO$^*$ & DROID-SLAM$^*$ & DroidCalib$^*$ \\
\midrule
corridor1 & 0.710\,{\tiny$\pm$0.152} & 17.3\,{\tiny$\pm$1.5} (2/5) & 8.64\,{\tiny$\pm$5.67} (1/5) & 4.99 & 0.747 & 2.74\,{\tiny$\pm$1.81} & 4.01 & 4.25 & fail (5/5) & fail & – & – & – \\
corridor2 & 0.300\,{\tiny$\pm$0.185} & 6.74\,{\tiny$\pm$1.23} & fail (3/5) & fail & 0.330 & 4.43\,{\tiny$\pm$0.56} (2/5) & 2.12 & 1.63 & fail (5/5) & fail & – & – & – \\
corridor3 & 0.551\,{\tiny$\pm$0.465} & 4.46\,{\tiny$\pm$1.71} & fail (5/5) & 11.4 & 0.917 & fail (3/5) & 12.7 & 3.32 & fail (5/5) & fail & – & – & – \\
corridor4 & 0.157\,{\tiny$\pm$0.039} & 10.1\,{\tiny$\pm$5.0} (1/5) & fail (4/5) & 3.29 & fail & fail (5/5) & 5.00 & 0.802 & fail (5/5) & 4.63 & – & – & – \\
corridor5 & 0.297\,{\tiny$\pm$0.114} & 6.15\,{\tiny$\pm$0.68} (1/5) & 2.13\,{\tiny$\pm$0.62} & 5.04 & fail & fail (4/5) & 5.20 & 4.56 & fail (5/5) & fail & – & – & – \\
room1 & 0.037\,{\tiny$\pm$0.017} & 1.81\,{\tiny$\pm$1.30} & fail (5/5) & 0.806 & 0.063 & fail (4/5) & 1.15 & 0.716 & fail (5/5) & fail & – & – & – \\
room2 & 0.150\,{\tiny$\pm$0.022} & 6.46\,{\tiny$\pm$0.55} & fail (4/5) & 1.14 & 0.098 & 0.782\,{\tiny$\pm$0.012} (2/5) & 2.31 & 1.41 & 1.61\,{\tiny$\pm$0.23} & 5.79 & – & – & – \\
\bottomrule
\end{tabular}
\end{minipage}
\end{center}

\begin{center}\scriptsize\renewcommand{\arraystretch}{0.95}\setlength{\tabcolsep}{1.6pt}
\begin{minipage}{\linewidth}\centering
\captionof{table}{\textbf{TUM-VI held-out sequences, nominal calibration: ATE [m] on each sequence.} Median over the runs $\pm$ standard deviation, with failed runs / runs in parentheses.}
\begin{tabular}{l c c c c c c c c c c c c c }
\toprule
Sequence & \name & DM-VIO & ORB-SLAM3 & VINS-Mono & OpenVINS & OKVIS2 & Basalt & ROVIO & SVO Pro & DBA-Fusion & DPVO$^*$ & DROID-SLAM$^*$ & DroidCalib$^*$ \\
\midrule
magistrale1 & 1.56\,{\tiny$\pm$1.11} & fail (5/5) & 9.94\,{\tiny$\pm$2.39} & 17.6 & fail & 18.4\,{\tiny$\pm$1.7} & 4.96 & 20.5 & fail (5/5) & fail & – & – & – \\
magistrale2 & 2.74\,{\tiny$\pm$0.81} & fail (5/5) & fail (3/5) & 21.7 & 5.89 & 18.4\,{\tiny$\pm$6.1} & 40.1 & 28.1 & fail (5/5) & fail & – & – & – \\
magistrale3 & 1.16\,{\tiny$\pm$0.58} & 67.9\,{\tiny$\pm$18.7} (2/5) & 8.53\,{\tiny$\pm$0.48} (2/5) & 12.2 & fail & fail (4/5) & 11.5 & 18.6 & fail (5/5) & fail & – & – & – \\
magistrale4 & 1.71\,{\tiny$\pm$0.45} & 29.2\,{\tiny$\pm$14.5} & fail (5/5) & 27.5 & fail & 9.64\,{\tiny$\pm$1.95} & 19.2 & 19.9 & fail (5/5) & fail & – & – & – \\
magistrale5 & 0.286\,{\tiny$\pm$0.244} & fail (4/5) & fail (5/5) & 12.3 & fail & 8.35\,{\tiny$\pm$1.61} & 11.0 & 12.7 & fail (4/5) & 13.8 & – & – & – \\
magistrale6 & 1.82\,{\tiny$\pm$0.98} & 35.0\,{\tiny$\pm$12.2} (2/5) & fail (5/5) & 45.1 & fail & fail (5/5) & 24.0 & 71.9 & fail (5/5) & fail & – & – & – \\
outdoors1 & fail & fail (5/5) & 107.8\,{\tiny$\pm$7.5} (1/5) & fail & 104.8 & fail (5/5) & fail & 112.8 & fail (5/5) & 107.6 & – & – & – \\
\bottomrule
\end{tabular}
\end{minipage}
\end{center}

\begin{center}\scriptsize\renewcommand{\arraystretch}{0.95}\setlength{\tabcolsep}{1.6pt}
\begin{minipage}{\linewidth}\centering
\captionof{table}{\textbf{EuRoC, nominal calibration: ATE [m] on each sequence.} Median over the runs $\pm$ standard deviation, with failed runs / runs in parentheses.}
\begin{tabular}{l c c c c c c c c c c c c c }
\toprule
Sequence & \name & DM-VIO & ORB-SLAM3 & VINS-Mono & OpenVINS & OKVIS2 & Basalt & ROVIO & SVO Pro & DBA-Fusion & DPVO$^*$ & DROID-SLAM$^*$ & DroidCalib$^*$ \\
\midrule
MH\_01\_easy & 0.101\,{\tiny$\pm$0.022} & fail (5/5) & fail (5/5) & 7.98 & fail & 2.30\,{\tiny$\pm$0.61} & 3.05 & fail & fail (3/5) & fail & – & – & 0.051\,{\tiny$\pm$0.013} \\
MH\_02\_easy & 0.098\,{\tiny$\pm$0.013} & fail (5/5) & fail (5/5) & 2.21 & fail & 2.46\,{\tiny$\pm$0.26} & 4.08 & fail & fail (4/5) & fail & – & – & 0.182\,{\tiny$\pm$0.021} \\
MH\_03\_medium & 0.127\,{\tiny$\pm$0.034} & fail (5/5) & fail (4/5) & fail & fail & 3.62\,{\tiny$\pm$0.59} & 3.27 & fail & fail (5/5) & fail & – & – & 3.54\,{\tiny$\pm$0.21} \\
MH\_04\_difficult & 0.208\,{\tiny$\pm$0.072} & fail (5/5) & fail (3/5) & fail & fail & 4.73\,{\tiny$\pm$0.46} & 6.59 & fail & fail (5/5) & fail & – & – & 0.165\,{\tiny$\pm$0.046} \\
MH\_05\_difficult & 0.153\,{\tiny$\pm$0.029} & fail (5/5) & fail (5/5) & fail & fail & 4.59\,{\tiny$\pm$1.60} & 5.99 & fail & fail (3/5) & fail & – & – & 0.136\,{\tiny$\pm$0.034} \\
V1\_01\_easy & 0.071\,{\tiny$\pm$0.011} & fail (5/5) & fail (5/5) & fail & fail & 1.32\,{\tiny$\pm$0.45} & 1.58 & fail & fail (5/5) & fail & – & – & fail \\
V1\_02\_medium & 0.099\,{\tiny$\pm$0.144} & fail (5/5) & fail (5/5) & fail & fail & fail (5/5) & 2.07 & fail & fail (5/5) & fail & – & – & 0.067\,{\tiny$\pm$0.005} \\
\bottomrule
\end{tabular}
\end{minipage}
\end{center}

\begin{center}\scriptsize\renewcommand{\arraystretch}{0.95}\setlength{\tabcolsep}{1.6pt}
\begin{minipage}{\linewidth}\centering
\captionof{table}{\textbf{4Seasons, nominal calibration: ATE [m] on each sequence.} Median over the runs $\pm$ standard deviation, with failed runs / runs in parentheses.}
\begin{tabular}{l c c c c c c c c c c c c c }
\toprule
Sequence & \name & DM-VIO & ORB-SLAM3 & VINS-Mono & OpenVINS & OKVIS2 & Basalt & ROVIO & SVO Pro & DBA-Fusion & DPVO$^*$ & DROID-SLAM$^*$ & DroidCalib$^*$ \\
\midrule
business\_2020-10-08\_09-30-57 & 13.7\,{\tiny$\pm$4.1} & fail (5/5) & fail (4/5) & 155.9 & fail & fail (5/5) & 159.1 & fail & 90.3\,{\tiny$\pm$2.7} & 91.8 & – & – & 117.7\,{\tiny$\pm$29.6} \\
business\_2021-01-07\_13-12-23 & 30.9\,{\tiny$\pm$12.0} & fail (5/5) & 184.9\,{\tiny$\pm$39.4} (1/5) & 151.5 & fail & fail (5/5) & 368.9 & fail & 100.0\,{\tiny$\pm$1.1} & 95.7 & – & – & 122.7\,{\tiny$\pm$27.7} \\
business\_2021-02-25\_14-16-43 & 12.7\,{\tiny$\pm$5.9} & fail (5/5) & 234.2\,{\tiny$\pm$45.5} (1/5) & 157.3 & 117.1 & fail (5/5) & fail & fail & 95.7\,{\tiny$\pm$2.8} & 98.1 & – & – & 112.6\,{\tiny$\pm$12.1} \\
city\_2020-12-22\_11-33-15 & fail & fail (5/5) & fail (5/5) & fail & fail & fail (5/5) & fail & fail & fail (5/5) & fail & – & – & fail \\
city\_2021-01-07\_14-36-17 & fail & fail (5/5) & fail (5/5) & fail & fail & fail (5/5) & fail & fail & fail (5/5) & fail & – & – & fail \\
city\_2021-02-25\_11-09-49 & fail & fail (5/5) & fail (5/5) & fail & fail & fail (5/5) & fail & fail & fail (5/5) & fail & – & – & fail \\
country\_2020-04-07\_11-33-45 & 86.5\,{\tiny$\pm$19.5} & fail (3/5) & fail (5/5) & fail & fail & fail (5/5) & fail & fail & fail (5/5) & 339.3 & – & – & fail \\
\bottomrule
\end{tabular}
\end{minipage}
\end{center}

\begin{center}\scriptsize\renewcommand{\arraystretch}{0.95}\setlength{\tabcolsep}{1.6pt}
\begin{minipage}{\linewidth}\centering
\captionof{table}{\textbf{UZH-FPV, nominal calibration: ATE [m] on each sequence.} Median over the runs $\pm$ standard deviation, with failed runs / runs in parentheses.}
\begin{tabular}{l c c c c c c c c c c c c c }
\toprule
Sequence & \name & DM-VIO & ORB-SLAM3 & VINS-Mono & OpenVINS & OKVIS2 & Basalt & ROVIO & SVO Pro & DBA-Fusion & DPVO$^*$ & DROID-SLAM$^*$ & DroidCalib$^*$ \\
\midrule
indoor\_45\_2 & 0.620\,{\tiny$\pm$0.151} & fail (5/5) & fail (5/5) & fail & 0.342 & 6.17\,{\tiny$\pm$0.05} (2/5) & 5.53 & fail & 5.30\,{\tiny$\pm$0.83} & 8.71 & – & – & fail \\
indoor\_45\_4 & 0.356\,{\tiny$\pm$0.046} & fail (5/5) & fail (5/5) & fail & fail & 5.16\,{\tiny$\pm$0.03} (1/5) & 4.12 & fail & 3.99\,{\tiny$\pm$0.16} (2/5) & 1.95 & – & – & 0.549\,{\tiny$\pm$0.150} \\
indoor\_45\_9 & 0.519\,{\tiny$\pm$0.065} & fail (5/5) & fail (5/5) & fail & 0.368 & fail (5/5) & 4.28 & fail & fail (5/5) & 1.59 & – & – & 6.44\,{\tiny$\pm$0.25} \\
indoor\_45\_12 & 0.580\,{\tiny$\pm$0.012} & fail (5/5) & fail (5/5) & fail & fail & 3.96\,{\tiny$\pm$0.06} (1/5) & 3.98 & fail & 3.17\,{\tiny$\pm$0.28} & 2.28 & – & – & 0.723\,{\tiny$\pm$0.202} \\
indoor\_45\_13 & 0.575\,{\tiny$\pm$0.063} & fail (5/5) & fail (5/5) & fail & fail & 4.06\,{\tiny$\pm$0.15} & 8.21 & 17.7 & 5.68\,{\tiny$\pm$1.29} & 1.05 & – & – & 3.07\,{\tiny$\pm$0.18} \\
indoor\_45\_14 & 1.83\,{\tiny$\pm$0.02} & fail (5/5) & fail (5/5) & fail & 1.75 & 6.35\,{\tiny$\pm$0.19} & 6.46 & fail & 19.1\,{\tiny$\pm$6.3} (2/5) & 3.26 & – & – & 6.69\,{\tiny$\pm$0.21} \\
indoor\_forward\_3 & 0.702\,{\tiny$\pm$0.094} & fail (5/5) & fail (5/5) & fail & fail & 6.36\,{\tiny$\pm$0.20} & 6.45 & 8.38 & 6.83\,{\tiny$\pm$0.11} & 1.85 & – & – & 0.572\,{\tiny$\pm$0.078} \\
\bottomrule
\end{tabular}
\end{minipage}
\end{center}

\begin{center}\scriptsize\renewcommand{\arraystretch}{0.95}\setlength{\tabcolsep}{1.6pt}
\begin{minipage}{\linewidth}\centering
\captionof{table}{\textbf{Hilti 2022, nominal calibration: ATE [m] on each sequence.} Median over the runs $\pm$ standard deviation, with failed runs / runs in parentheses.}
\begin{tabular}{l c c c c c c c c c c c c c }
\toprule
Sequence & \name & DM-VIO & ORB-SLAM3 & VINS-Mono & OpenVINS & OKVIS2 & Basalt & ROVIO & SVO Pro & DBA-Fusion & DPVO$^*$ & DROID-SLAM$^*$ & DroidCalib$^*$ \\
\midrule
exp01\_construction\_ground\_level & 0.331\,{\tiny$\pm$0.021} & 5.10\,{\tiny$\pm$4.43} & fail (5/5) & 9.67 & 3.11 & 2.24\,{\tiny$\pm$0.21} & 6.11 & fail & 3.16\,{\tiny$\pm$0.32} & fail & – & – & 1.72\,{\tiny$\pm$0.21} \\
exp02\_construction\_multilevel & 0.483\,{\tiny$\pm$0.079} & fail (3/5) & fail (5/5) & 9.13 & 4.63 & 3.09\,{\tiny$\pm$0.21} & 6.44 & fail & 4.60\,{\tiny$\pm$0.46} (1/5) & fail & – & – & fail \\
exp03\_construction\_stairs & fail & fail (5/5) & fail (5/5) & 6.03 & fail & fail (3/5) & fail & fail & fail (5/5) & fail & – & – & fail \\
exp04\_construction\_upper\_level & 0.266\,{\tiny$\pm$0.183} & fail (4/5) & fail (5/5) & fail & fail & 1.53\,{\tiny$\pm$0.16} & 2.88 & fail & 1.55\,{\tiny$\pm$0.25} (1/5) & fail & – & – & fail \\
exp05\_construction\_upper\_level\_2 & 0.283\,{\tiny$\pm$0.029} & 3.09\,{\tiny$\pm$0.63} (1/5) & fail (3/5) & fail & 0.840 & 1.39\,{\tiny$\pm$0.07} & fail & 1.78 & 1.15\,{\tiny$\pm$0.10} & fail & – & – & fail \\
exp06\_construction\_upper\_level\_3 & 0.288\,{\tiny$\pm$0.053} & fail (4/5) & fail (5/5) & 2.19 & 0.767 & 1.06\,{\tiny$\pm$0.02} & 2.82 & fail & 2.54\,{\tiny$\pm$0.19} & fail & – & – & fail \\
exp07\_long\_corridor & 0.392\,{\tiny$\pm$0.135} & fail (5/5) & fail (5/5) & 4.03 & 4.93 & 3.97\,{\tiny$\pm$0.18} & 4.03 & 3.38 & 7.81\,{\tiny$\pm$2.08} & fail & – & – & fail \\
\bottomrule
\end{tabular}
\end{minipage}
\end{center}

\begin{center}\scriptsize\renewcommand{\arraystretch}{0.95}\setlength{\tabcolsep}{1.6pt}
\begin{minipage}{\linewidth}\centering
\captionof{table}{\textbf{LaMAria, nominal calibration: ATE [m] on each sequence.} Median over the runs $\pm$ standard deviation, with failed runs / runs in parentheses.}
\begin{tabular}{l c c c c c c c c c c c c c }
\toprule
Sequence & \name & DM-VIO & ORB-SLAM3 & VINS-Mono & OpenVINS & OKVIS2 & Basalt & ROVIO & SVO Pro & DBA-Fusion & DPVO$^*$ & DROID-SLAM$^*$ & DroidCalib$^*$ \\
\midrule
R\_01\_easy & 0.339\,{\tiny$\pm$6.034} & fail (5/5) & fail (5/5) & 1.26 & fail & 0.664\,{\tiny$\pm$0.259} & fail & 3.98 & fail (5/5) & fail & – & – & fail \\
R\_02\_easy & 0.991\,{\tiny$\pm$0.278} & fail (5/5) & 15.2\,{\tiny$\pm$14.2} (1/5) & 10.0 & fail & fail (4/5) & fail & 13.1 & fail (5/5) & fail & – & – & fail \\
R\_03\_easy & 0.193\,{\tiny$\pm$0.085} & fail (5/5) & fail (5/5) & 1.40 & fail & fail (3/5) & fail & 0.431 & fail (5/5) & fail & – & – & fail \\
R\_04\_medium & 1.38\,{\tiny$\pm$0.17} & fail (5/5) & fail (5/5) & 19.5 & fail & fail (4/5) & fail & 24.4 & fail (5/5) & fail & – & – & fail \\
R\_05\_medium & 2.59\,{\tiny$\pm$31.15} & fail (5/5) & fail (5/5) & 12.1 & fail & fail (5/5) & fail & fail & fail (5/5) & fail & – & – & fail \\
R\_06\_medium & 1.30\,{\tiny$\pm$0.44} & fail (5/5) & fail (5/5) & 25.0 & fail & fail (5/5) & fail & 49.7 & fail (5/5) & fail & – & – & fail \\
R\_07\_medium & 2.22\,{\tiny$\pm$1.17} & fail (5/5) & fail (5/5) & 13.9 & fail & fail (4/5) & fail & 28.8 & fail (5/5) & fail & – & – & fail \\
\bottomrule
\end{tabular}
\end{minipage}
\end{center}

\begin{center}\scriptsize\renewcommand{\arraystretch}{0.95}\setlength{\tabcolsep}{1.6pt}
\begin{minipage}{\linewidth}\centering
\captionof{table}{\textbf{TUM RS-VI, nominal calibration: ATE [m] on each sequence.} Median over the runs $\pm$ standard deviation, with failed runs / runs in parentheses.}
\begin{tabular}{l c c c c c c c c c c c c c }
\toprule
Sequence & \name & DM-VIO & ORB-SLAM3 & VINS-Mono & OpenVINS & OKVIS2 & Basalt & ROVIO & SVO Pro & DBA-Fusion & DPVO$^*$ & DROID-SLAM$^*$ & DroidCalib$^*$ \\
\midrule
seq1 & 0.027\,{\tiny$\pm$0.006} & 0.307\,{\tiny$\pm$0.015} & 0.066\,{\tiny$\pm$0.001} & fail & 0.060 & 2.03\,{\tiny$\pm$1.31} (1/5) & fail & 0.123 & 0.348\,{\tiny$\pm$0.112} & 0.124 & – & – & 0.040\,{\tiny$\pm$0.004} \\
seq2 & 0.047\,{\tiny$\pm$0.012} & fail (5/5) & 0.033\,{\tiny$\pm$0.001} & fail & 0.057 & fail (5/5) & fail & 0.177 & 0.665\,{\tiny$\pm$1.517} & 0.155 & – & – & 0.019\,{\tiny$\pm$0.003} \\
seq3 & 0.052\,{\tiny$\pm$0.012} & 0.271\,{\tiny$\pm$0.030} & 0.238\,{\tiny$\pm$0.005} & fail & 0.033 & fail (3/5) & 1.26 & 0.420 & 0.637\,{\tiny$\pm$0.234} & 0.345 & – & – & 0.072\,{\tiny$\pm$0.010} \\
seq4 & 0.090\,{\tiny$\pm$0.036} & fail (5/5) & 0.276\,{\tiny$\pm$0.004} & fail & 0.044 & 0.324\,{\tiny$\pm$0.463} & 0.249 & 0.294 & 0.371\,{\tiny$\pm$0.032} & 0.303 & – & – & 0.055\,{\tiny$\pm$0.003} \\
seq5 & 0.066\,{\tiny$\pm$0.047} & 0.359\,{\tiny$\pm$0.020} & 0.273\,{\tiny$\pm$0.010} & 0.493 & 0.068 & fail (4/5) & 0.235 & 0.371 & 0.444\,{\tiny$\pm$0.028} & 0.346 & – & – & 0.224\,{\tiny$\pm$0.006} \\
seq6 & 0.074\,{\tiny$\pm$0.004} & 0.182\,{\tiny$\pm$0.021} & 0.081\,{\tiny$\pm$0.003} & 0.382 & 0.031 & 0.093\,{\tiny$\pm$0.016} & 0.324 & 0.159 & 0.406\,{\tiny$\pm$0.057} & fail & – & – & 0.031\,{\tiny$\pm$0.002} \\
seq7 & 0.092\,{\tiny$\pm$0.033} & fail (3/5) & 0.309\,{\tiny$\pm$0.084} & fail & 0.055 & 0.449\,{\tiny$\pm$0.189} & fail & 0.512 & 0.610\,{\tiny$\pm$0.164} & 0.789 & – & – & 0.066\,{\tiny$\pm$0.008} \\
\bottomrule
\end{tabular}
\end{minipage}
\end{center}

\begin{center}\scriptsize\renewcommand{\arraystretch}{0.95}\setlength{\tabcolsep}{1.0pt}
\begin{minipage}{\linewidth}\centering
\captionof{table}{\textbf{TUM-VI development sequences, without calibration: ATE [m] on each sequence.} Median over the runs $\pm$ standard deviation, with failed runs / runs in parentheses.}
\begin{tabular}{l c c c c c c c c c c c c c c c }
\toprule
Sequence & \name & DM-VIO & ORB-SLAM3 & VINS-Mono & OpenVINS & OKVIS2 & Basalt & ROVIO & SVO Pro & DBA-Fusion & DPVO$^*$ & DROID-SLAM$^*$ & DroidCalib$^*$ & \twoline{VINS-Mono +}{AnyCalib (1)} & \twoline{OpenVINS +}{AnyCalib (1)} \\
\midrule
corridor1 & 0.579\,{\tiny$\pm$0.352} & fail (5/5) & fail (5/5) & 4.27 & fail & fail (5/5) & fail & fail & fail (5/5) & fail & – & – & – & 2.95 & fail \\
corridor2 & 0.425\,{\tiny$\pm$0.289} & fail (4/5) & fail (5/5) & fail & fail & fail (5/5) & fail & fail & fail (5/5) & fail & – & – & – & 1.41 & fail \\
corridor3 & 0.639\,{\tiny$\pm$0.025} & fail (4/5) & fail (5/5) & 10.6 & fail & fail (5/5) & fail & fail & fail (5/5) & fail & – & – & – & 3.02 & fail \\
corridor4 & 0.168\,{\tiny$\pm$0.029} & fail (5/5) & fail (5/5) & fail & fail & fail (5/5) & 14.4 & fail & fail (5/5) & fail & – & – & – & 0.913 & fail \\
corridor5 & 0.726\,{\tiny$\pm$0.528} & fail (5/5) & fail (5/5) & fail & fail & fail (5/5) & 7.52 & fail & fail (5/5) & fail & – & – & – & 2.29 & fail \\
room1 & 0.047\,{\tiny$\pm$0.004} & fail (5/5) & fail (5/5) & fail & fail & fail (5/5) & 7.95 & fail & fail (5/5) & fail & – & – & – & 0.329 & fail \\
room2 & 0.152\,{\tiny$\pm$0.020} & fail (4/5) & fail (5/5) & 3.53 & fail & fail (5/5) & 19.8 & fail & fail (5/5) & fail & – & – & – & 0.256 & fail \\
\bottomrule
\end{tabular}
\end{minipage}
\end{center}

\begin{center}\scriptsize\renewcommand{\arraystretch}{0.95}\setlength{\tabcolsep}{1.0pt}
\begin{minipage}{\linewidth}\centering
\captionof{table}{\textbf{TUM-VI held-out sequences, without calibration: ATE [m] on each sequence.} Median over the runs $\pm$ standard deviation, with failed runs / runs in parentheses.}
\begin{tabular}{l c c c c c c c c c c c c c c c }
\toprule
Sequence & \name & DM-VIO & ORB-SLAM3 & VINS-Mono & OpenVINS & OKVIS2 & Basalt & ROVIO & SVO Pro & DBA-Fusion & DPVO$^*$ & DROID-SLAM$^*$ & DroidCalib$^*$ & \twoline{VINS-Mono +}{AnyCalib (1)} & \twoline{OpenVINS +}{AnyCalib (1)} \\
\midrule
magistrale1 & 2.45\,{\tiny$\pm$0.44} & fail (5/5) & fail (5/5) & 35.5 & fail & fail (5/5) & fail & fail & fail (5/5) & fail & – & – & – & 5.62 & fail \\
magistrale2 & 2.69\,{\tiny$\pm$0.78} & fail (3/5) & fail (5/5) & 64.3 & fail & fail (5/5) & fail & fail & fail (5/5) & fail & – & – & – & 5.35 & fail \\
magistrale3 & 1.24\,{\tiny$\pm$0.78} & fail (4/5) & fail (5/5) & 20.3 & fail & fail (5/5) & fail & fail & fail (5/5) & fail & – & – & – & 2.18 & fail \\
magistrale4 & 1.63\,{\tiny$\pm$0.49} & fail (5/5) & fail (5/5) & 35.0 & fail & fail (5/5) & fail & fail & fail (5/5) & fail & – & – & – & 5.22 & fail \\
magistrale5 & 0.774\,{\tiny$\pm$0.250} & fail (5/5) & fail (5/5) & 75.5 & fail & fail (5/5) & fail & fail & fail (5/5) & fail & – & – & – & 5.56 & fail \\
magistrale6 & 0.616\,{\tiny$\pm$0.837} & fail (5/5) & fail (5/5) & fail & fail & fail (5/5) & fail & fail & fail (5/5) & fail & – & – & – & 23.6 & fail \\
outdoors1 & fail & fail (5/5) & fail (5/5) & fail & fail & fail (5/5) & fail & fail & fail (5/5) & fail & – & – & – & 94.8 & fail \\
\bottomrule
\end{tabular}
\end{minipage}
\end{center}

\begin{center}\scriptsize\renewcommand{\arraystretch}{0.95}\setlength{\tabcolsep}{1.0pt}
\begin{minipage}{\linewidth}\centering
\captionof{table}{\textbf{EuRoC, without calibration: ATE [m] on each sequence.} Median over the runs $\pm$ standard deviation, with failed runs / runs in parentheses.}
\begin{tabular}{l c c c c c c c c c c c c c c c }
\toprule
Sequence & \name & DM-VIO & ORB-SLAM3 & VINS-Mono & OpenVINS & OKVIS2 & Basalt & ROVIO & SVO Pro & DBA-Fusion & DPVO$^*$ & DROID-SLAM$^*$ & DroidCalib$^*$ & \twoline{VINS-Mono +}{AnyCalib (1)} & \twoline{OpenVINS +}{AnyCalib (1)} \\
\midrule
MH\_01\_easy & 0.105\,{\tiny$\pm$0.030} & fail (5/5) & fail (5/5) & 2.50 & fail & fail (5/5) & 4.27 & fail & fail (5/5) & fail & – & – & 0.059\,{\tiny$\pm$0.010} & 0.564 & fail \\
MH\_02\_easy & 0.107\,{\tiny$\pm$0.030} & fail (5/5) & fail (5/5) & 2.42 & fail & 2.33\,{\tiny$\pm$0.50} (1/5) & fail & fail & fail (5/5) & fail & – & – & 0.138\,{\tiny$\pm$0.010} & 0.294 & fail \\
MH\_03\_medium & 0.130\,{\tiny$\pm$0.037} & fail (5/5) & fail (5/5) & fail & fail & 1.72\,{\tiny$\pm$0.22} & 3.45 & fail & fail (5/5) & fail & – & – & 0.076\,{\tiny$\pm$0.013} & 1.43 & fail \\
MH\_04\_difficult & 0.235\,{\tiny$\pm$0.067} & fail (5/5) & fail (5/5) & fail & fail & fail (4/5) & 6.66 & fail & fail (5/5) & fail & – & – & 0.177\,{\tiny$\pm$0.036} & fail & 0.108 \\
MH\_05\_difficult & 0.173\,{\tiny$\pm$0.091} & fail (5/5) & fail (5/5) & fail & fail & fail (4/5) & 6.68 & fail & fail (5/5) & fail & – & – & 0.157\,{\tiny$\pm$0.036} & fail & fail \\
V1\_01\_easy & 0.049\,{\tiny$\pm$0.015} & fail (5/5) & fail (5/5) & fail & 0.604 & 1.15\,{\tiny$\pm$0.34} & 1.80 & fail & fail (5/5) & fail & – & – & fail & fail & fail \\
V1\_02\_medium & 0.098\,{\tiny$\pm$0.041} & fail (5/5) & fail (5/5) & fail & fail & 3.75\,{\tiny$\pm$0.61} & fail & fail & fail (5/5) & fail & – & – & fail & fail & fail \\
\bottomrule
\end{tabular}
\end{minipage}
\end{center}

\begin{center}\scriptsize\renewcommand{\arraystretch}{0.95}\setlength{\tabcolsep}{1.0pt}
\begin{minipage}{\linewidth}\centering
\captionof{table}{\textbf{4Seasons, without calibration: ATE [m] on each sequence.} Median over the runs $\pm$ standard deviation, with failed runs / runs in parentheses.}
\begin{tabular}{l c c c c c c c c c c c c c c c }
\toprule
Sequence & \name & DM-VIO & ORB-SLAM3 & VINS-Mono & OpenVINS & OKVIS2 & Basalt & ROVIO & SVO Pro & DBA-Fusion & DPVO$^*$ & DROID-SLAM$^*$ & DroidCalib$^*$ & \twoline{VINS-Mono +}{AnyCalib (1)} & \twoline{OpenVINS +}{AnyCalib (1)} \\
\midrule
business\_2020-10-08\_09-30-57 & 11.2\,{\tiny$\pm$3.6} & fail (5/5) & fail (5/5) & 211.7 & fail & fail (5/5) & fail & fail & fail (5/5) & fail & – & – & 105.1\,{\tiny$\pm$30.0} & 156.4 & fail \\
business\_2021-01-07\_13-12-23 & 25.3\,{\tiny$\pm$4.5} & fail (5/5) & fail (5/5) & 221.4 & fail & fail (5/5) & fail & fail & fail (5/5) & fail & – & – & 124.2\,{\tiny$\pm$21.5} & 152.7 & fail \\
business\_2021-02-25\_14-16-43 & 15.1\,{\tiny$\pm$2.4} & fail (5/5) & fail (5/5) & 225.6 & 16.8 & fail (5/5) & fail & fail & fail (5/5) & fail & – & – & 127.4\,{\tiny$\pm$10.7} & 158.6 & fail \\
city\_2020-12-22\_11-33-15 & fail & fail (5/5) & fail (5/5) & fail & fail & fail (5/5) & fail & fail & fail (5/5) & fail & – & – & fail & fail & fail \\
city\_2021-01-07\_14-36-17 & fail & fail (5/5) & fail (5/5) & fail & fail & fail (5/5) & fail & fail & fail (5/5) & fail & – & – & fail & fail & fail \\
city\_2021-02-25\_11-09-49 & fail & fail (5/5) & fail (5/5) & fail & fail & fail (5/5) & fail & fail & fail (5/5) & fail & – & – & fail & fail & fail \\
country\_2020-04-07\_11-33-45 & 84.4\,{\tiny$\pm$18.7} & fail (5/5) & fail (5/5) & fail & fail & fail (5/5) & fail & fail & fail (5/5) & fail & – & – & fail & fail & fail \\
\bottomrule
\end{tabular}
\end{minipage}
\end{center}

\begin{center}\scriptsize\renewcommand{\arraystretch}{0.95}\setlength{\tabcolsep}{1.0pt}
\begin{minipage}{\linewidth}\centering
\captionof{table}{\textbf{UZH-FPV, without calibration: ATE [m] on each sequence.} Median over the runs $\pm$ standard deviation, with failed runs / runs in parentheses.}
\begin{tabular}{l c c c c c c c c c c c c c c c }
\toprule
Sequence & \name & DM-VIO & ORB-SLAM3 & VINS-Mono & OpenVINS & OKVIS2 & Basalt & ROVIO & SVO Pro & DBA-Fusion & DPVO$^*$ & DROID-SLAM$^*$ & DroidCalib$^*$ & \twoline{VINS-Mono +}{AnyCalib (1)} & \twoline{OpenVINS +}{AnyCalib (1)} \\
\midrule
indoor\_45\_2 & 0.565\,{\tiny$\pm$0.114} & fail (5/5) & fail (5/5) & fail & fail & fail (5/5) & fail & fail & fail (5/5) & fail & – & – & fail & fail & fail \\
indoor\_45\_4 & 0.360\,{\tiny$\pm$0.050} & fail (5/5) & fail (5/5) & fail & fail & fail (5/5) & fail & fail & fail (5/5) & fail & – & – & 6.45\,{\tiny$\pm$1.54} & fail & fail \\
indoor\_45\_9 & 0.502\,{\tiny$\pm$0.099} & fail (5/5) & fail (5/5) & fail & fail & fail (5/5) & fail & fail & fail (5/5) & fail & – & – & fail & fail & fail \\
indoor\_45\_12 & 0.582\,{\tiny$\pm$0.012} & fail (5/5) & fail (5/5) & fail & fail & fail (5/5) & 15.4 & fail & fail (4/5) & fail & – & – & 0.723\,{\tiny$\pm$0.211} & fail & fail \\
indoor\_45\_13 & 0.547\,{\tiny$\pm$0.075} & fail (5/5) & fail (5/5) & fail & fail & fail (5/5) & fail & fail & fail (5/5) & fail & – & – & fail & fail & fail \\
indoor\_45\_14 & 1.83\,{\tiny$\pm$0.01} & fail (5/5) & fail (5/5) & fail & fail & fail (5/5) & fail & fail & fail (5/5) & fail & – & – & fail & fail & fail \\
indoor\_forward\_3 & 0.619\,{\tiny$\pm$0.125} & fail (5/5) & fail (5/5) & fail & fail & fail (5/5) & fail & fail & fail (5/5) & fail & – & – & fail & fail & fail \\
\bottomrule
\end{tabular}
\end{minipage}
\end{center}

\begin{center}\scriptsize\renewcommand{\arraystretch}{0.95}\setlength{\tabcolsep}{1.0pt}
\begin{minipage}{\linewidth}\centering
\captionof{table}{\textbf{Hilti 2022, without calibration: ATE [m] on each sequence.} Median over the runs $\pm$ standard deviation, with failed runs / runs in parentheses.}
\begin{tabular}{l c c c c c c c c c c c c c c c }
\toprule
Sequence & \name & DM-VIO & ORB-SLAM3 & VINS-Mono & OpenVINS & OKVIS2 & Basalt & ROVIO & SVO Pro & DBA-Fusion & DPVO$^*$ & DROID-SLAM$^*$ & DroidCalib$^*$ & \twoline{VINS-Mono +}{AnyCalib (1)} & \twoline{OpenVINS +}{AnyCalib (1)} \\
\midrule
exp01\_construction\_ground\_level & 0.327\,{\tiny$\pm$0.040} & fail (5/5) & fail (5/5) & 6.23 & fail & fail (4/5) & fail & fail & fail (5/5) & fail & – & – & fail & 10.2 & fail \\
exp02\_construction\_multilevel & 0.418\,{\tiny$\pm$0.107} & fail (5/5) & fail (5/5) & 5.64 & fail & fail (5/5) & fail & fail & fail (5/5) & fail & – & – & 4.41\,{\tiny$\pm$1.13} & 5.77 & fail \\
exp03\_construction\_stairs & fail & fail (5/5) & fail (5/5) & 8.63 & fail & fail (5/5) & fail & fail & fail (5/5) & fail & – & – & fail & 7.41 & fail \\
exp04\_construction\_upper\_level & 0.241\,{\tiny$\pm$0.060} & fail (5/5) & fail (5/5) & fail & fail & 2.13\,{\tiny$\pm$0.25} (2/5) & fail & fail & fail (5/5) & fail & – & – & fail & fail & fail \\
exp05\_construction\_upper\_level\_2 & 0.332\,{\tiny$\pm$0.176} & fail (5/5) & fail (5/5) & fail & fail & fail (3/5) & fail & fail & 10.4\,{\tiny$\pm$1.2} (1/5) & fail & – & – & fail & fail & fail \\
exp06\_construction\_upper\_level\_3 & 0.299\,{\tiny$\pm$0.107} & fail (5/5) & fail (5/5) & 3.08 & fail & fail (5/5) & fail & fail & fail (5/5) & fail & – & – & fail & 4.02 & fail \\
exp07\_long\_corridor & 0.448\,{\tiny$\pm$0.137} & fail (5/5) & fail (5/5) & 3.47 & fail & fail (5/5) & fail & fail & fail (5/5) & fail & – & – & fail & 2.84 & fail \\
\bottomrule
\end{tabular}
\end{minipage}
\end{center}

\begin{center}\scriptsize\renewcommand{\arraystretch}{0.95}\setlength{\tabcolsep}{1.0pt}
\begin{minipage}{\linewidth}\centering
\captionof{table}{\textbf{LaMAria, without calibration: ATE [m] on each sequence.} Median over the runs $\pm$ standard deviation, with failed runs / runs in parentheses.}
\begin{tabular}{l c c c c c c c c c c c c c c c }
\toprule
Sequence & \name & DM-VIO & ORB-SLAM3 & VINS-Mono & OpenVINS & OKVIS2 & Basalt & ROVIO & SVO Pro & DBA-Fusion & DPVO$^*$ & DROID-SLAM$^*$ & DroidCalib$^*$ & \twoline{VINS-Mono +}{AnyCalib (1)} & \twoline{OpenVINS +}{AnyCalib (1)} \\
\midrule
R\_01\_easy & 0.274\,{\tiny$\pm$5.459} & fail (5/5) & fail (5/5) & 6.42 & fail & fail (5/5) & fail & fail & fail (5/5) & fail & – & – & fail & 13.7 & fail \\
R\_02\_easy & 0.751\,{\tiny$\pm$0.390} & fail (5/5) & fail (5/5) & 14.6 & 0.616 & fail (5/5) & fail & fail & fail (5/5) & fail & – & – & fail & 1.11 & fail \\
R\_03\_easy & 0.254\,{\tiny$\pm$0.078} & fail (5/5) & fail (5/5) & fail & fail & fail (5/5) & fail & fail & fail (5/5) & fail & – & – & fail & 3.18 & fail \\
R\_04\_medium & 1.69\,{\tiny$\pm$0.19} & fail (5/5) & fail (5/5) & 42.5 & fail & fail (5/5) & 47.7 & fail & fail (5/5) & fail & – & – & fail & 20.0 & fail \\
R\_05\_medium & 1.15\,{\tiny$\pm$0.34} & fail (5/5) & fail (5/5) & fail & fail & fail (5/5) & fail & fail & fail (5/5) & fail & – & – & fail & 52.0 & fail \\
R\_06\_medium & 2.53\,{\tiny$\pm$1.65} & fail (5/5) & fail (5/5) & fail & fail & fail (5/5) & fail & fail & fail (5/5) & fail & – & – & fail & fail & fail \\
R\_07\_medium & 3.34\,{\tiny$\pm$3.96} & fail (5/5) & fail (5/5) & fail & 9.81 & fail (5/5) & fail & fail & fail (5/5) & fail & – & – & fail & fail & 3.87 \\
\bottomrule
\end{tabular}
\end{minipage}
\end{center}

\begin{center}\scriptsize\renewcommand{\arraystretch}{0.95}\setlength{\tabcolsep}{1.0pt}
\begin{minipage}{\linewidth}\centering
\captionof{table}{\textbf{TUM RS-VI, without calibration: ATE [m] on each sequence.} Median over the runs $\pm$ standard deviation, with failed runs / runs in parentheses.}
\begin{tabular}{l c c c c c c c c c c c c c c c }
\toprule
Sequence & \name & DM-VIO & ORB-SLAM3 & VINS-Mono & OpenVINS & OKVIS2 & Basalt & ROVIO & SVO Pro & DBA-Fusion & DPVO$^*$ & DROID-SLAM$^*$ & DroidCalib$^*$ & \twoline{VINS-Mono +}{AnyCalib (1)} & \twoline{OpenVINS +}{AnyCalib (1)} \\
\midrule
seq1 & 0.035\,{\tiny$\pm$0.012} & fail (5/5) & fail (5/5) & fail & fail & fail (5/5) & fail & fail & fail (5/5) & fail & – & – & 0.037\,{\tiny$\pm$0.004} & fail & fail \\
seq2 & 0.037\,{\tiny$\pm$0.077} & fail (5/5) & fail (5/5) & fail & fail & fail (5/5) & fail & fail & fail (5/5) & fail & – & – & 0.020\,{\tiny$\pm$0.004} & fail & fail \\
seq3 & 0.064\,{\tiny$\pm$0.008} & fail (5/5) & fail (5/5) & fail & fail & fail (5/5) & fail & fail & fail (5/5) & fail & – & – & 0.044\,{\tiny$\pm$0.012} & fail & fail \\
seq4 & 0.072\,{\tiny$\pm$0.040} & fail (5/5) & fail (5/5) & fail & fail & fail (5/5) & fail & fail & fail (5/5) & fail & – & – & 0.053\,{\tiny$\pm$0.003} & fail & fail \\
seq5 & 0.069\,{\tiny$\pm$0.026} & fail (5/5) & fail (5/5) & 2.15 & fail & fail (5/5) & fail & fail & fail (5/5) & fail & – & – & 0.234\,{\tiny$\pm$0.021} & 0.372 & fail \\
seq6 & 0.092\,{\tiny$\pm$0.028} & fail (5/5) & fail (5/5) & fail & fail & fail (5/5) & fail & fail & fail (5/5) & fail & – & – & 0.032\,{\tiny$\pm$0.003} & 0.557 & fail \\
seq7 & 0.066\,{\tiny$\pm$0.083} & fail (5/5) & fail (5/5) & fail & fail & fail (5/5) & fail & fail & fail (5/5) & fail & – & – & 0.065\,{\tiny$\pm$0.007} & fail & fail \\
\bottomrule
\end{tabular}
\end{minipage}
\end{center}

\end{landscape}

\section{\texorpdfstring{Qualitative results}{Qualitative results}}
\label{sec:supp_qualitative}

\begin{figure*}[!hb]
  \centering
  \includegraphics[width=\textwidth]{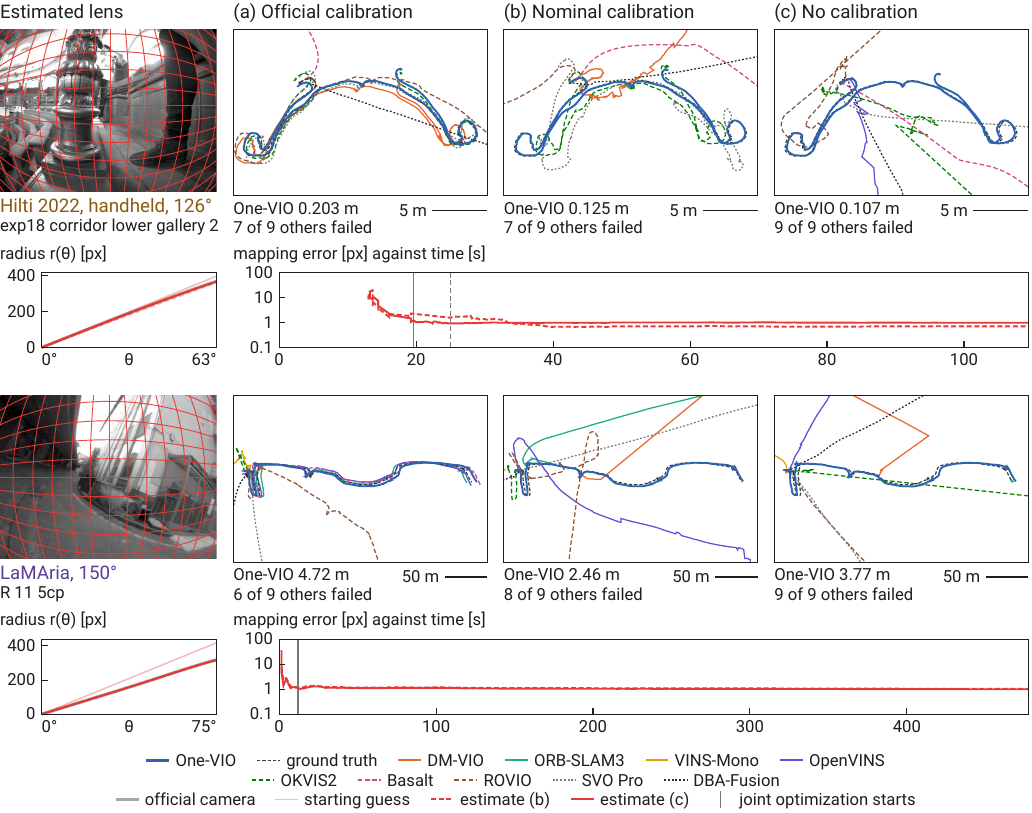}%
  \caption{\textbf{Qualitative results: Hilti 2022 and LaMAria.} Left: a frame with the
    lens that \name estimates without calibration (red grid), and the image radius
    $\tfrac{1}{2}(f_x + f_y)\,\gprof(\theta)$ of the official camera, of the starts of (b) and (c), and of the final
    estimates. Right: the trajectories of \name, the ground truth, and the nine visual-inertial systems in (a), (b),
    and (c), in top view and aligned as in the tables, with the median error of \name over its runs and the number of other
    systems that fail. Bottom: the mapping error of the estimated intrinsics over time in (b) and (c). Vertical lines
    mark where the joint visual-inertial optimization takes over.}
  \label{fig:supp_qualitative_2}
\end{figure*}

\begin{figure*}[p]
  \centering
  \includegraphics[width=\textwidth]{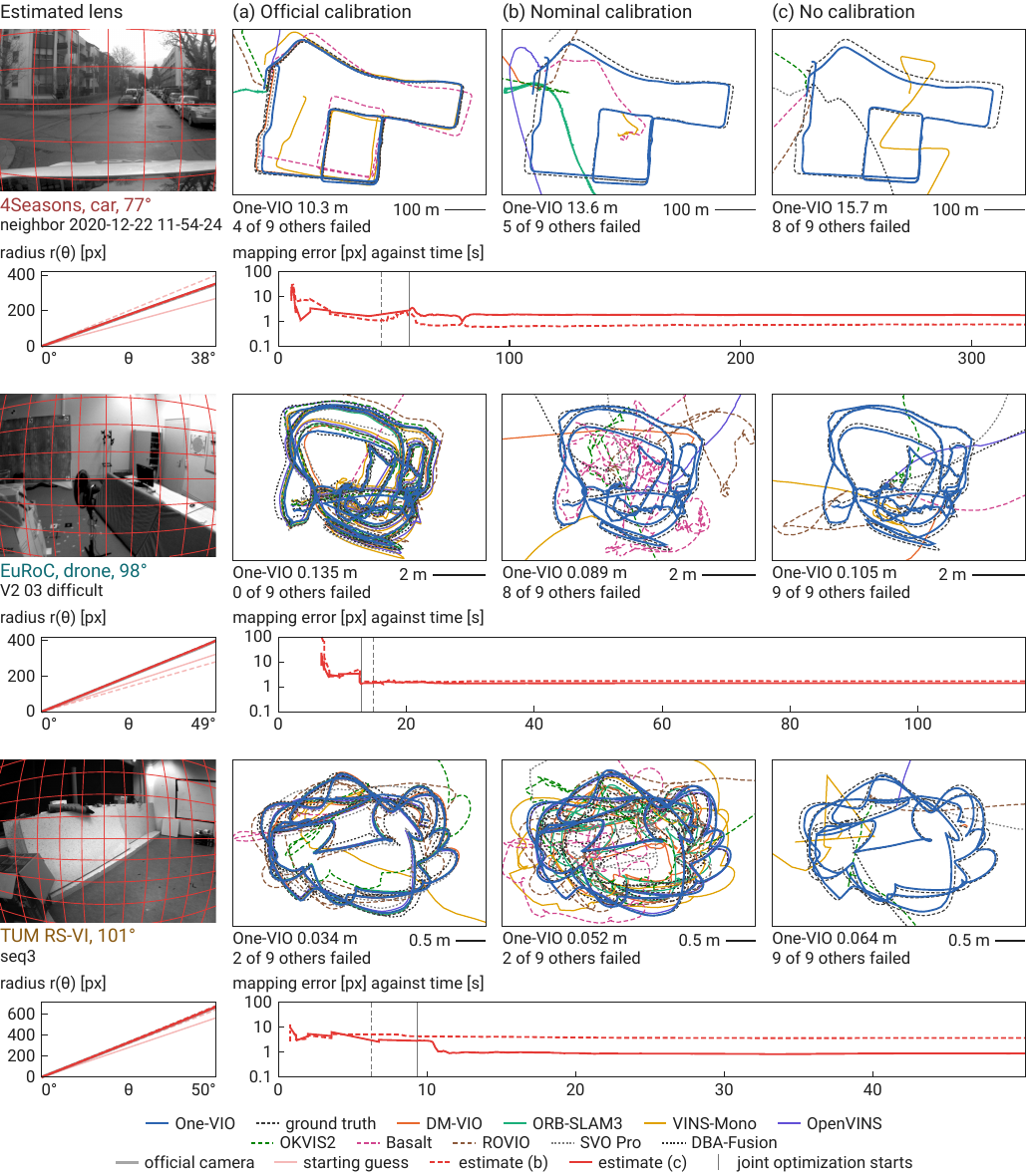}%
  \caption{\textbf{Qualitative results: 4Seasons, EuRoC (development data), and TUM RS-VI}, as in
    \cref{fig:supp_qualitative_2}.}
  \label{fig:supp_qualitative_1}
\end{figure*}

\begin{figure*}[!t]
  \centering
  \includegraphics[width=\textwidth]{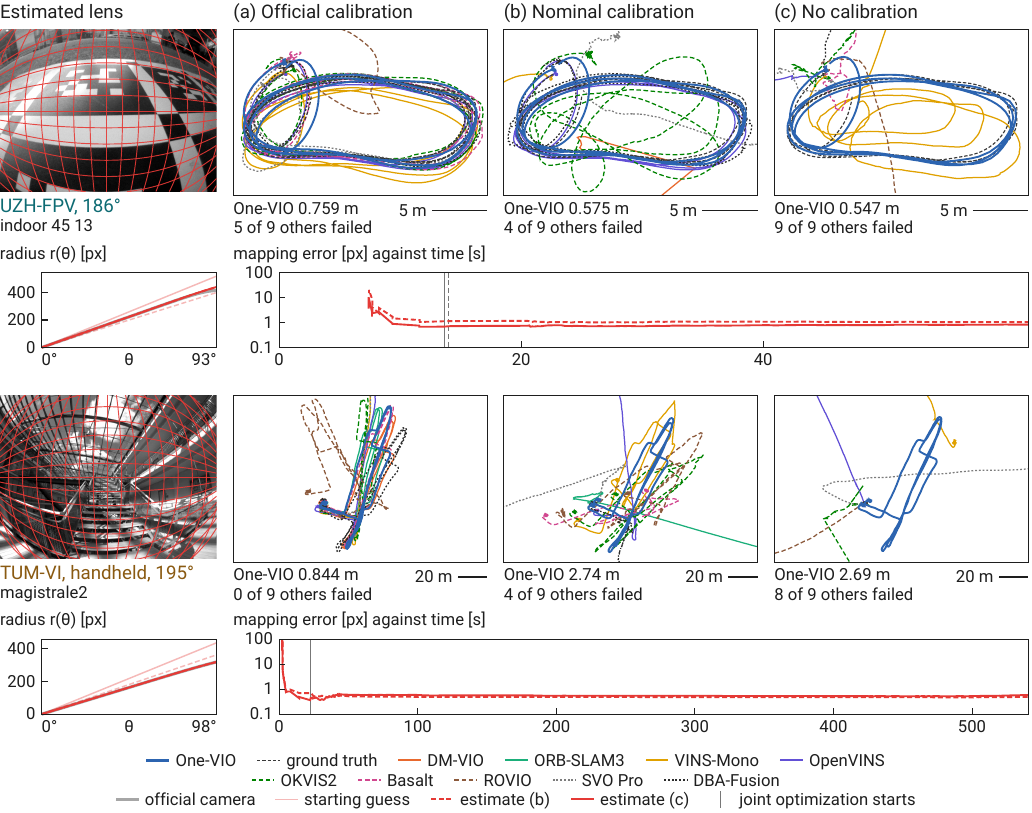}%
  \caption{\textbf{Qualitative results: UZH-FPV and TUM-VI}, as in \cref{fig:supp_qualitative_2}. On TUM-VI with the official calibration, the trajectory of \name is that of one of its runs, not of the median run.}
  \label{fig:supp_qualitative_3}
\end{figure*}

\Cref{fig:supp_qualitative_2,fig:supp_qualitative_1,fig:supp_qualitative_3} show one sequence per dataset, with the
trajectories of all visual-inertial systems in the three settings and the convergence of the intrinsics, as
\cref{fig:nocalib_traj}. Each is a sequence near the median error of \name without calibration among
its tracked held-out sequences with dense ground truth, except on EuRoC, which has only development data, and on
TUM-VI, whose held-out ground truth covers only the start and end room.

\newpage

\end{document}